\documentclass{article}

\usepackage[main, final]{neurips_2026}
\usepackage{comment}

\usepackage[utf8]{inputenc} %
\usepackage[T1]{fontenc}    %
\usepackage{hyperref}       %
\usepackage{url}            %
\usepackage{booktabs}       %
\usepackage{amsfonts}       %
\usepackage{nicefrac}       %
\usepackage{microtype}      %
\usepackage{xcolor}         %

\usepackage{graphicx}
\usepackage{wrapfig}
\usepackage{siunitx}
\usepackage{amsmath,amssymb}
\usepackage{mathtools}
\usepackage{enumitem}
\usepackage{algorithm}
\usepackage{algorithmic}
\usepackage{multirow}
\usepackage{caption}
\usepackage{colortbl}
\usepackage{pifont}
\usepackage{float}

\graphicspath{{figures/}}

\newcommand{\R}{\mathbb{R}}
\newcommand{\E}{\mathbb{E}}

\newcommand{\clip}{\operatorname*{clip}}

\newcommand{\Var}{\mathrm{Var}}
\newcommand{\stopgrad}{\mathrm{sg}}

\newcommand{\cmark}{{\color{green!70!black}\ding{51}}}
\newcommand{\xmark}{{\color{red!70!black}\ding{55}}}

\title{Imagine, Don't Narrate: The Generative Bottleneck in World Models of Interaction Dynamics}

\author{%
  Daniel Platnick \\
  Flybits Labs, Creative AI Hub \\
  Toronto Metropolitan University \\
  \texttt{daniel.platnick@flybits.com} \\
  \And
  Marjan Alirezaie \\
  Flybits Labs, Creative AI Hub \\
  Toronto Metropolitan University \\
  \texttt{marjan.alirezaie@flybits.com} \\
  \And
  Hossein Rahnama \\
  Flybits Labs, Creative AI Hub \\
  Toronto Metropolitan University \\
  MIT Media Lab \\
  \texttt{rahnama@mit.edu} \\
}

\begin{document}

\maketitle

\begin{abstract}
\looseness=-1 Modern AI agents can plan, reflect, reason, and act over long-horizon digital tasks.\linebreak
Even so, they cannot plan to steer a social interaction in real time.
Doing so requires anticipating how latent factors like trust and resistance will evolve under the agent's actions, fast enough to plan within a conversational turn.
Generative world models approach this by narrating possible futures, but autoregressive text generation is both too slow for real-time planning and fundamentally lossy.
Representation-predictive methods can be superior, but are underexplored for interaction.
We build LID-Bench, the first controlled testbed with oracle latent states for interaction dynamics, enabling systematic comparison of generative and representation-predictive world models against known dynamics.
A bottleneck decomposition on three generative models spanning 124M--350M parameters reveals that all learn interaction dynamics internally, with text-rendering signal losses of 89--100\% observed by horizon $k{=}5$.
Our representation-predictive model (Social-JEPA, 125M params, 500K trainable) bypasses text entirely, forecasting latent dynamics $2.8$--$3.9\times$ more accurately ($R^2 = 0.128$ vs.\ $0.033$--$0.045$) while performing rollouts $1{,}059$--$2{,}314\times$ faster---making real-time planning within conversational turn-taking latencies feasible.
\end{abstract}

\section{Introduction}
\label{sec:introduction}

\begin{wrapfigure}[12]{r}{0.4\textwidth}\vspace{-14pt}
\centering
\includegraphics[width=\linewidth]{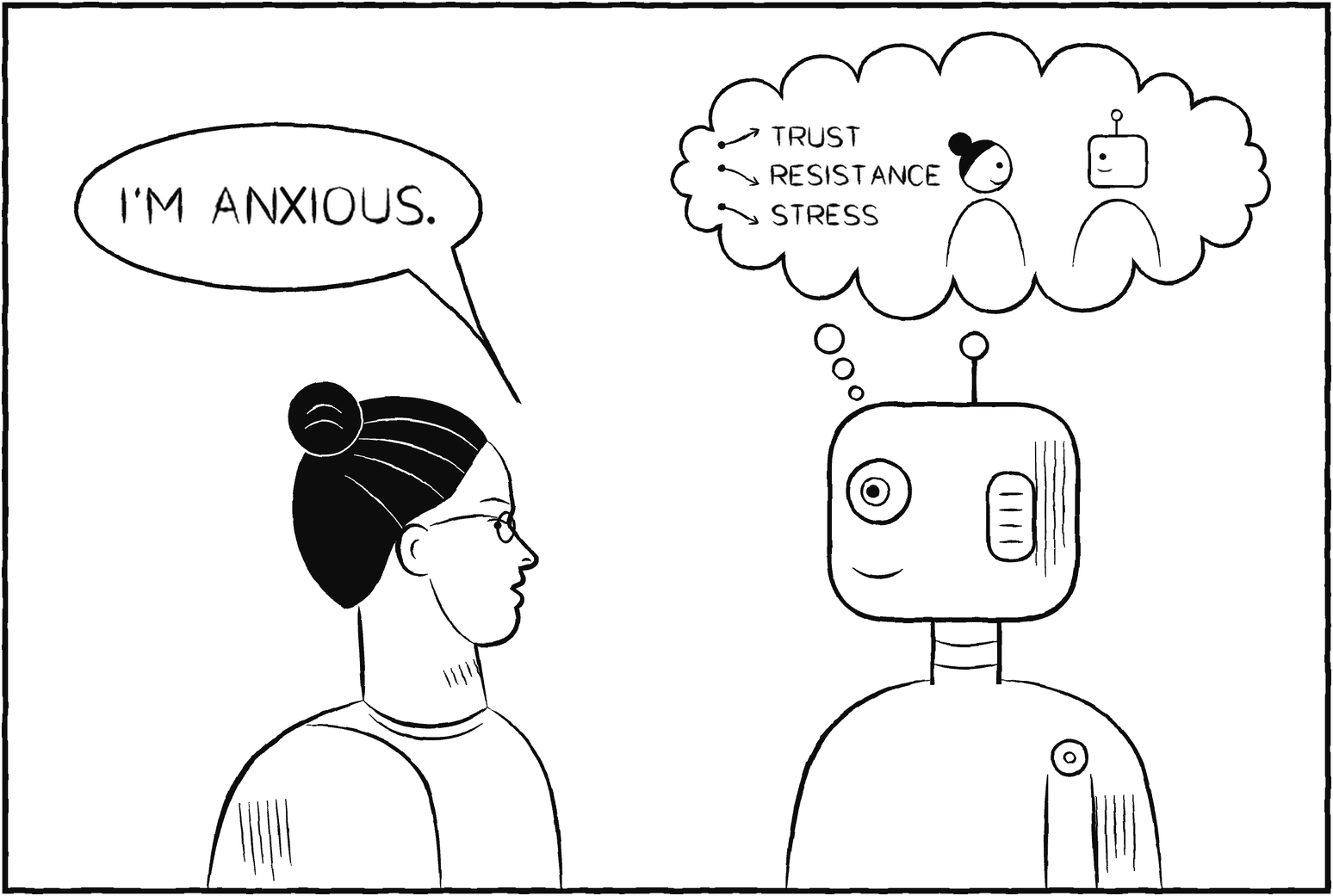}
\vspace{-14pt}
\caption{\textbf{Interaction world models.} The agent imagines how its actions would shift the person's hidden state.}
\label{fig:overview}
\vspace{-12pt}
\end{wrapfigure}

When AI agents interact over multiple turns---tutoring a struggling student, negotiating a contract, de-escalating a crisis---they must reason about the \emph{partially observable, internal states} of their interlocutors.
Trust, resistance, and cognitive load do not evolve monotonically: an intervention that reduces confusion under low resistance may trigger a defensive ``backfire effect'' when resistance is high.
Planning under such state-dependent dynamics requires a world model of the interlocutor (Figure~\ref{fig:overview}).

\begin{figure}[t]
\centering
\includegraphics{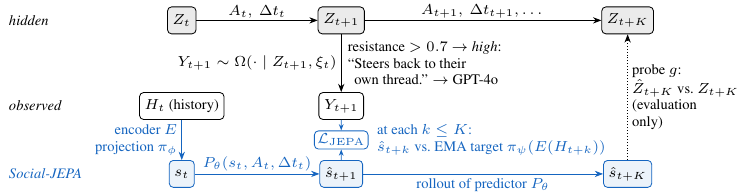}
\caption{\textbf{One LID-Bench trajectory and the Social-JEPA components.} The hidden state evolves under each action and time gap (Eq.~\ref{eq:lid_dynamics}). 
Descriptors of $Z_{t+1}$ condition GPT-4o's rendering of $Y_{t+1}$. 
Social-JEPA never trains on $Z$; a linear probe $g$ reads $Z$ out for evaluation only.}
\label{fig:schematic}
\end{figure}

How should such a model represent the future?
One approach is to \emph{narrate}: generate the interlocutor's next response in text, then re-encode it to estimate how the latent state has changed.
An alternative is to \emph{imagine}: predict future interaction states directly in a learned representation space, bypassing text entirely.
For continuous visual control, latent world models already dominate observation-space approaches---both in predictive accuracy and in computational efficiency, replacing pixel-level rendering with lightweight dynamics passes~\citep{hafner2019dreamer,schrittwieser2020muzero}.
Whether this advantage transfers to dialogue---where the observation channel is natural language, rich in surface confounds that tempt shortcut solutions---is an open empirical question.

Just as MuJoCo~\citep{todorov2012mujoco} and DMControl~\citep{tassa2018dmcontrol} were prerequisites for progress in model-based RL, evaluating interaction world models requires a controlled testbed with known dynamics.
We build \textbf{LID-Bench} (Latent Interaction Dynamics; Figure~\ref{fig:schematic}) to fill this role: a benchmark with oracle latent states, five controlled distribution shifts, and three evaluation tasks spanning state forecasting, counterfactual reasoning, and planning.
We instantiate the representation-predictive approach as \textbf{Social-JEPA}---a JEPA-style predictor (500K trainable parameters) atop a 125M frozen encoder---and find that the bottleneck is structural: three generative models spanning 124M--350M parameters all learn interaction dynamics internally, yet text rendering destroys the majority of signal over multi-step rollouts, and scaling $2.8\times$ in parameters does not close the gap.
This paper provides the first empirical quantification of how much interaction-dynamics signal is lost through text, and shows that a representation-predictive model recovers most of it.

Our contributions:
\begin{itemize}[leftmargin=*,itemsep=2pt]
    \item \textbf{Finding: the observation-space bottleneck.} The first controlled comparison of representation-predictive, generative, and reconstruction-based world models for interaction dynamics. A bottleneck decomposition on three generative models spanning 124M--350M parameters reveals that all learn dynamics internally but lose the majority of signal through text rendering.
    A reconstruction baseline with the \emph{same} encoder and predictor achieves the best encoding fidelity yet catastrophic dynamics, indicating that observation-space coupling---at inference or training time---is a binding failure mode.

    \item \textbf{Infrastructure: LID-Bench.} A controlled benchmark with oracle latent states, that, for the first time, enables the systematic comparison of world models for interaction dynamics.
    It provides five controlled OOD shifts, leakage controls ensuring shortcut resistance (verified by quality gates), and three evaluation tasks spanning state forecasting, counterfactual reasoning, and planning. We release the code\footnote{\url{https://github.com/flybits/social-jepa}} and benchmark\footnote{\url{https://huggingface.co/datasets/flybits/LID-Bench}}.

    \item \textbf{Method: Social-JEPA.} A joint-embedding predictive architecture for dialogue that learns latent interaction structure from text via self-supervision---without text decoding---using EMA targets and multi-step rollout training.
    Our tests reveal it can forecast latent dynamics $2.8$--$3.9\times$ more accurately ($R^2 = 0.128$ vs.\ $0.033$--$0.045$) while performing rollouts $1{,}059$--$2{,}314\times$ faster than fairly matched generative world models. Interestingly, we also find that the same frozen dynamics model plans under both cooperative and adversarial objectives.
\end{itemize}

\section{Related Work}
\label{sec:related}

\paragraph{RL benchmarks and latent world models.}
Standardized environments---MuJoCo~\citep{todorov2012mujoco}, Atari~\citep{bellemare2013ale}, DMControl~\citep{tassa2018dmcontrol}---enabled systematic progress in model-based RL by providing controlled testbeds with known dynamics.
Modern latent world models learn from high-dimensional observations for multi-step rollouts and planning~\citep{ha2018worldmodels,hafner2019dreamer,hafner2023dreamerv3,schrittwieser2020muzero}.
No analogous testbed exists for dialogue interaction dynamics---where observations are natural language rather than pixels, and latent state labels that reflect an interlocutor's evolving internal conditions are available for evaluation.
Table~\ref{tab:desiderata} compares the four closest settings (ChangeMyView, user simulation, KODIS, and social deduction); none provides per-turn oracle latent states.

\paragraph{Joint-embedding predictive architectures.}
JEPAs predict future or missing content in representation space rather than reconstructing observations~\citep{lecun2022path}.
Self-distillation methods (BYOL~\citep{grill2020byol}, SimSiam~\citep{chen2021simsiam}, DINO~\citep{caron2021dino}, VICReg~\citep{bardes2021vicreg}) and JEPA-style masked prediction in vision~\citep{assran2023ijepa} and language~\citep{huang2025llmjepa} achieve competitive downstream performance without reconstruction.
These results establish the advantage of latent prediction for continuous visual observations; whether it extends to interaction dialogue---a discrete, autoregressive channel with surface confounds---has not been tested with oracle latent-state evaluation.
Concurrent work~\citep{shah2025learning} applies JEPA to social-deduction gameplay, optimizing strategic utility rather than diagnosing representational fidelity.

\paragraph{Dialogue as a POMDP.}
Spoken dialogue systems have been formulated as POMDPs with belief-state tracking over user goals~\citep{williams2007pomdp,young2013pomdp}, operating over abstract dialogue acts that separate strategy selection from utterance generation.
Neural dialogue models extend this with latent variables trained via reconstruction objectives~\citep{serban2017vhred}, but dynamics learning in these systems remains coupled to observation-space either through generation at inference or reconstruction during training.
Our extended literature review is in Appendix~\ref{app:extended_related}.

\section{Problem Formulation}
\label{sec:formulation}

We model latent interaction dynamics as a POMDP~\citep{kaelbling1998pomdp}.
At each step~$t$, the agent selects an intervention $A_t$, time $\Delta t_t$ elapses while the latent state transitions, and the interlocutor produces an observable text response $Y_{t+1}$.
We define:
\begin{align}
    Z_t &\in \R^d, \quad A_t \in \mathcal{A}, \quad \Delta t_t \in \R_+, \quad Y_{t+1} \in \mathcal{Y}, \quad H_t := (Y_{1:t}, U_{0:t-1}),
    \label{eq:pomdp_vars}
\end{align}
where $Z_t$ is the interlocutor's hidden internal state ($d{=}9$ in LID-Bench), $A_t$ is the agent's intervention strategy, $Y_{t+1}$ is the observed response, and $H_t$ is the observable history including the agent's own utterances $U_{0:t-1}$.
Dynamics and observations follow:
\begin{align}
    Z_{t+1} &\sim T(\cdot \mid Z_t, A_t, \Delta t_t), \label{eq:dynamics} \\
    Y_{t+1} &\sim \Omega(\cdot \mid Z_{t+1}, \xi_t), \label{eq:observation}
\end{align}
where $T$ is the state transition (non-monotonic and state-dependent---the sign of an action's effect may depend on $Z_t$), conditioned on the agent's abstract strategy $A_t$ (e.g., \textsc{Validate}, \textsc{Reframe}) rather than its specific utterance $U_t$---a standard action-abstraction in dialogue POMDPs~\citep{williams2007pomdp} that LID-Bench enforces by construction.
$\Omega$ is the observation function: how hidden states produce observable text, where $\xi_t$ captures exogenous nuisance variation (surface style, formatting) independent of $Z_t$.
The history $H_t = (Y_{1:t}, U_{0:t-1})$ comprises observed interlocutor responses $Y_{1:t}$ and the agent's own past utterances $U_{0:t-1}$ (the text realizations of $A_{0:t-1}$), from which the world model must infer~$Z_t$.
In LID-Bench, $\Omega$ is instantiated as a controlled text generator (Section~\ref{sec:rendering_pipeline}), enabling oracle latent-state evaluation.
The key challenge relative to physical-state POMDPs is this observation channel: natural language is systematically lossy and rich in surface cues that tempt shortcut solutions---making it difficult to isolate dynamics learning from surface-pattern memorisation.
The goal in world-modeling is to learn a representation $s_t \in \R^{d_s}$ and predictor $P_\theta$ such that rollouts $\hat{s}_{t+k}$ remain predictive of $Z_{t+k}$ over horizon $K$, given only observed histories $H_t$ and action/time traces---never oracle $Z_t$.
LID-Bench instantiates $Z_t$ as three stable traits (openness, patience, expertise) and six dynamic coordinates (trust, resistance, arousal, cognitive load, confusion, stress); these are generator-defined control variables, not psychological claims.

\section{LID Benchmark Suite}
\label{sec:benchmark}

\subsection{Desiderata and Design Philosophy}

Evaluating interaction world models requires properties absent from existing dialogue benchmarks.
Table~\ref{tab:desiderata} identifies six desiderata and compares LID-Bench against representative prior settings.

The three most consequential properties are oracle latent states (enabling latent-state evaluation impossible with outcome-only metrics), shortcut resistance via leakage controls verified by quality gates (Section~\ref{sec:quality_gates}), and five systematic OOD shifts (Section~\ref{sec:ood_eval}).
Oracle states are used exclusively for evaluation; models observe only text histories and actions during training.

\subsection{Latent State and Dynamics}

LID-Bench generates trajectories via a controlled transition family:
\begin{equation}
Z_{t+1} = \clip\!\Big(Z_t + f(Z_t, A_t)\,\Delta t_t + \varepsilon_t\Big),
\qquad \varepsilon_t \sim \mathcal{N}(0, \Sigma(Z_t)),
\label{eq:lid_dynamics}
\end{equation}
where the drift $f(Z_t, A_t)$ combines action-driven effects, cross-coordinate coupling (e.g., resistance modulates stress), and mean-reversion toward domain-specific equilibria.
Noise is state-dependent (e.g., $\Sigma(Z_t)$ scales with arousal).
The key nonlinearity is the \emph{backfire gate}: in regions of high arousal and resistance, interventions reverse sign:
\begin{equation}
\gamma_{\mathrm{bf}} = \sigma\!\big(w_{\mathrm{ga}} \cdot z^{\mathrm{arousal}}_t + w_{\mathrm{gr}} \cdot z^{\mathrm{resistance}}_t - b_{\mathrm{bf}}\big),
\label{eq:backfire}
\end{equation}
with default parameters $w_{\mathrm{ga}}{=}3.0$, $w_{\mathrm{gr}}{=}4.0$, $b_{\mathrm{bf}}{=}3.5$.
When $\gamma_{\mathrm{bf}} > 0.5$, actions that normally increase trust instead decrease it, and vice versa.

Episodes span five balanced domains (\textsc{Tutoring}, \textsc{MedTriage}, \textsc{CustomerService}, \textsc{CareerMentoring}, \textsc{Persuasion}), each with domain-specific mean-reversion equilibria that place trajectories at different points along a cooperative--adversarial spectrum.
Per-episode jitter ($\pm 15\%$) on the action and coupling coefficients ensures robustness to their exact values.
Time gaps $\Delta t_t$ between turns are sampled from a log-normal mixture (short and long components), modelling variable response latency.
Full dynamics equations and coefficient tables are in Appendix~\ref{app:dynamics}.

\begin{table}[t]
  \centering
  \caption{\textbf{Desiderata for interaction dynamics evaluation.}
  Among existing evaluation settings for modelling interaction dynamics, LID-Bench is the first to jointly satisfy all six desiderata.
  This table includes four representative settings and is not an exhaustive list.}
  \label{tab:desiderata}
  \footnotesize
  \setlength{\tabcolsep}{4pt}
  \begin{tabular}{lcccccc}
  \toprule
  Benchmark & Oracle states & Ctrl.\ dyn. & Shortcut res. & Syst.\ OOD & Multi-task & Action-cond. \\
  \midrule
  ChangeMyView       & \xmark & \xmark & \xmark & \xmark & \xmark & (\cmark) {\scriptsize reply only} \\
  User simulation    & \xmark & (\cmark) {\scriptsize rule-based} & \xmark & \xmark & \xmark & \cmark \\
  KODIS              & (\cmark) {\scriptsize post-hoc} & \xmark & \xmark & \xmark & \xmark & \cmark \\
  Social deduction   & \xmark & \cmark & \xmark & \xmark & \xmark & \cmark \\
  \midrule
  \textbf{LID-Bench (ours)} & \cmark\,(T1--3) & \cmark\,(T1--3) & \cmark\,(T1) & \cmark\,(T1--2) & \cmark & \cmark\,(T2--3) \\
  \bottomrule
  \end{tabular}
  
  \smallskip
  {\scriptsize Benchmarks: ChangeMyView~\citep{tan2016winning}, User simulation~\citep{schatzmann2006survey}, KODIS~\citep{kodis}, Social deduction~\citep{shah2025learning}. 
  We highlight the specific evaluation tasks (T1--T3) that leverage each property.\par}
  \end{table}

\subsection{Quality Assurance and Observation Rendering}
\label{sec:rendering_pipeline}
\label{sec:quality_gates}

Shortcut resistance means the latent state is recoverable from the dialogue history rather than from surface patterns of single responses.
Four leakage controls ensure shortcut resistance: template-family holdout (16 families, zero train/eval overlap), depth-over-breadth descriptors, confound randomization (surface features decorrelated from~$Z_t$), and length equalization.
Quality gates (Appendix~\ref{app:gates}) confirm: shortcut $R^2 = 0.085$ (TF-IDF $\to$ OOD, $\leq 0.20$) and signal recoverability (ID-val: frozen RoBERTa $0.239$ on the dialogue history vs.\ TF-IDF $0.112$ on single responses, $2.1\times$ gap; frozen RoBERTa on single responses $0.121$).
GPT-4o generates user responses conditioned on \emph{behavioral descriptors}---discourse-level specifications of response scope, stance trajectory, and attentional focus---rather than vocabulary prescriptions (Appendix~\ref{app:rendering}).
Agent utterances $U_t$ are rendered analogously: given action $A_t$, a natural-language intent description is sampled from 8--10 domain-specific paraphrases (e.g., \textsc{Clarify} in \textsc{Tutoring} may become ``ask the student to explain their thinking''), and GPT-4o generates the agent's text conditioned on this intent and the conversation history. The action name is never passed to the generator, limiting direct action leakage into the text.

\subsection{Distribution Shifts}
\label{sec:ood_eval}

LID-Bench provides five controlled OOD shifts, each modifying one mechanism:
observation noise (word dropout and filler injection), action-effect delay, lowered backfire threshold, rare initial states (high-arousal/high-resistance), and an alternative transition family.
Delay and Family episodes also draw actions uniformly at random rather than from the behaviour policy.
The paired design enables seed-paired statistical comparisons across 1{,}800 OOD episodes (mechanistic details and episode counts in Appendix~\ref{app:ood_detail}).

\subsection{Evaluation Tasks}
\label{sec:eval_tasks}

Three tasks evaluate complementary aspects of dynamics modeling (formal definitions and equations in Appendix~\ref{app:eval_tasks_formal}).
\textbf{T1 (Multi-step latent prediction):} A linear probe $g$, trained on frozen encoder embeddings (ID-train), predicts oracle $Z_t$ from $s_t$; encoding $R^2$ ($k{=}0$) measures representation quality, $R^2_{k \geq 1}$ measures dynamics modeling. The probe is never refit on OOD data.
\textbf{T2 (Counterfactual action effects):} For each state, Monte Carlo ground-truth next states are computed under all actions; models are scored by \emph{sign accuracy} (correctly predicted effect directions) and \emph{rank correlation} (Spearman $\rho$ of action rankings).
\textbf{T3 (Latent MPC planning):} CEM planning over the learned dynamics; normalised improvement NI $= (\text{return} - \text{random}) / (\text{oracle} - \text{random})$ measures planning quality against random (floor) and oracle-state CEM (ceiling).

\section{Social-JEPA}
\label{sec:method}

Social-JEPA learns latent interaction dynamics strictly in representation space, using a JEPA-style predictive objective with explicit anti-collapse mechanisms.
It is trained fully self-supervised on observed interaction traces $(H_t, A_{0:t}, \Delta t_{0:t})$ without oracle latents.

\subsection{Architecture}

\paragraph{Encoder and projection.}
A pretrained Transformer encoder $E$ (e.g., RoBERTa-base~\citep{liu2019roberta}, 125M parameters) maps the interaction history to contextual token representations.
To respect the context window while preserving both stable traits (early turns) and current dynamic state (recent turns), we form the input by concatenating the first $k_{\mathrm{init}}$ and last $k_{\mathrm{recent}}$ tokens of~$H_t$.
A \emph{learned projection head} $\pi_\phi$ maps the pooled encoder output to a compact embedding $s_t = \pi_\phi(\mathrm{pool}(E(H_t))) \in \R^{d_s}$.
We freeze $E$ and train only $\pi_\phi$, decoupling dynamics learning from representation adaptation and isolating the training objective as the primary experimental variable (encoder adaptation explored in Appendix~\ref{app:ablations}).

\paragraph{Target projection (EMA).}
A separate target projection $\pi_\psi$ produces training targets from future histories, updated by exponential moving average:
\begin{equation}
s^{\mathrm{tgt}}_{t+k} = \pi_\psi\!\big(\mathrm{pool}(E(H_{t+k}))\big), \qquad \psi \leftarrow \tau \psi + (1-\tau)\phi.
\label{eq:ema}
\end{equation}
During training, targets are computed from $H_{t+k}$, the dialogue up to turn $t+k$ as it actually unfolded in the same episode. The rollout never receives $H_{t+k}$ as input; at inference, it uses only $H_t$, candidate action sequences, and time gaps.

\paragraph{Latent predictor.}
A predictor $P_\theta$ (3-layer MLP) produces $K$-step rollouts conditioned on action embeddings $e_a(A_t)$ and time-gap embeddings $e_\Delta(\Delta t_t)$:
\begin{align}
\hat{s}_{t+1} &= P_\theta\!\big(s_t,\, e_a(A_t),\, e_\Delta(\Delta t_t)\big), \label{eq:predictor_1} \\
\hat{s}_{t+k} &= P_\theta\!\big(\hat{s}_{t+k-1},\, e_a(A_{t+k-1}),\, e_\Delta(\Delta t_{t+k-1})\big), \quad k \geq 2. \label{eq:predictor_k}
\end{align}

\subsection{Training Objective}

The multi-step JEPA loss matches predicted embeddings to stop-gradient EMA targets:
\begin{equation}
\mathcal{L}_{\mathrm{JEPA}}
= \sum_{t}\sum_{k=1}^{K}\gamma^{k}\;
\left\lVert
    \hat{s}_{t+k} - \stopgrad\!\big(s^{\mathrm{tgt}}_{t+k}\big)
\right\rVert_2^2,
\label{eq:jepa_loss}
\end{equation}
where $\gamma \in (0,1]$ discounts distant horizons.
The EMA target $s^{\mathrm{tgt}}_{t+k}$ receives no gradient, decoupling it from the online projector and removing the constant-output shortcut; the $k$-step sum extends the gradient signal across horizons $1$\dots$K$, so the predictor cannot satisfy the loss by ignoring temporal structure.
To prevent representational collapse, we add VICReg-style variance and covariance regularization~\citep{bardes2021vicreg}: $\mathcal{L} = \mathcal{L}_{\mathrm{JEPA}} + \lambda_{\mathrm{var}}\,\mathcal{L}_{\mathrm{var}} + \lambda_{\mathrm{cov}}\,\mathcal{L}_{\mathrm{cov}}$ (exact formulations in Appendix~\ref{app:algorithm}).
Section~\ref{sec:ablation} confirms that each component---EMA targets, multi-step rollout, VICReg---is necessary.
We use $d_s{=}64$ (swept over $\{32, 64, 128, 256\}$; Appendix~\ref{app:ablations}), $K{=}5$ rollout horizon, $\gamma{=}0.95$, $\lambda_{\mathrm{var}}{=}1.0$, and $\lambda_{\mathrm{cov}}{=}0.04$.

\section{Experiments}
\label{sec:experiments}

\subsection{Setup}

\paragraph{Dataset.}
LID-Bench: 4{,}750 episodes (${\sim}$119k transitions). 2{,}500 ID-train (500/domain), 150 ID-val, 300 ID-test, 1{,}800 OOD (5 mechanisms $\times$ 360).
All text rendered by GPT-4o. 25 turns per episode.
The data-collection policy uses oracle $Z_t$ to select informative actions ($\pi_b = 0.7\,\pi_{\mathrm{struct}} + 0.3\,\pi_{\mathrm{explore}}$; Appendix~\ref{app:gates}); Social-JEPA and the world-model baselines never train on $Z_t$.

\paragraph{Training.}
The canonical setting ($K{=}5$, $d_s{=}64$) was fixed a priori.
Hyperparameters, seeds, and checkpoint selection are in Appendix~\ref{app:hyperparams}.

\paragraph{Baselines.}
We compare three world-modeling paradigms.
\emph{Generative:} \textbf{GenWM} (GPT-2 124M / OPT-125M / OPT-350M)~\citep{radford2019gpt2,zhang2022opt}---fine-tuned to predict $P(Y_{t+1} \mid H_t, A_t, \Delta t_t)$; GPT-2 is capacity-matched to Social-JEPA's encoder, OPT-125M controls for pretraining scale, OPT-350M ($2.8\times$ OPT-125M, same family) probes whether scaling narrows the gap.
\emph{Reconstruction:} \textbf{ReconWM}---same frozen encoder and predictor as Social-JEPA, trained via text reconstruction instead of latent prediction.
\emph{Method ablation:} \textbf{Finetuned-Rep}---same encoder and predictor; removes both the EMA target and multi-step rollout. Combined with the $K$ ablation (Appendix~\ref{app:ablations}), this isolates each component's contribution.
\emph{Controls:} OracleEnc+Dyn / MeanReversion (oracle $Z_t$ access, bypass text; full vs trivial dynamics), ActionOnly (predictor on action/time-gap sequences only, bypassing text), TF-IDF+Ridge (shortcut baseline), FrozenRep+Dyn (SimCSE-RoBERTa-Large 355M~\citep{gao2021simcse}, frozen, capacity control), and Claude Sonnet 4 (zero-shot frontier LLM).
All GenWM variants share an identical fine-tuning and generation protocol; full baseline specifications in Appendix~\ref{app:baseline_details}.

\begin{table}[t]
\centering
\caption{\textbf{T1: Multi-step latent prediction (ID-test).}
5-seed means $\pm$ std unless noted. Bold = best per column among trained methods.}
\label{tab:t1_main}
\footnotesize
\setlength{\tabcolsep}{3.5pt}
\begin{tabular}{lrrrrrrr}
\toprule
\textbf{Method} & \textbf{Enc.\,$R^2$} & $k{=}1$ & $k{=}2$ & $k{=}3$ & $k{=}4$ & $k{=}5$ \\
\midrule
\multicolumn{7}{l}{\emph{Representation-predictive (latent-space rollout)}} \\
\textbf{Social-JEPA (ours)}
  & .185${\scriptstyle\pm.002}$
  & \textbf{+.128}${\scriptstyle\pm.004}$ & \textbf{+.106}${\scriptstyle\pm.003}$
  & \textbf{+.086}${\scriptstyle\pm.002}$ & \textbf{+.068}${\scriptstyle\pm.002}$
  & \textbf{+.053}${\scriptstyle\pm.002}$ \\
Finetuned-Rep
  & .188${\scriptstyle\pm.005}$
  & $+$.121${\scriptstyle\pm.014}$ & $+$.077${\scriptstyle\pm.023}$
  & $+$.043${\scriptstyle\pm.029}$ & $+$.015${\scriptstyle\pm.037}$
  & $-$.011${\scriptstyle\pm.045}$ \\
\midrule
\multicolumn{7}{l}{\emph{Generative (text-space rollout)}} \\
GenWM GPT-2
  & .058${\scriptstyle\pm.004}$
  & $+$.033${\scriptstyle\pm.006}$ & $+$.022${\scriptstyle\pm.003}$
  & $+$.008${\scriptstyle\pm.004}$ & $+$.000${\scriptstyle\pm.005}$
  & $-$.009${\scriptstyle\pm.004}$ \\
GenWM OPT-125M
  & .042${\scriptstyle\pm.003}$
  & $+$.044${\scriptstyle\pm.006}$ & $+$.033${\scriptstyle\pm.004}$
  & $+$.024${\scriptstyle\pm.002}$ & $+$.015${\scriptstyle\pm.005}$
  & $+$.006${\scriptstyle\pm.003}$ \\
GenWM OPT-350M
  & .046${\scriptstyle\pm.002}$
  & $+$.045${\scriptstyle\pm.004}$ & $+$.030${\scriptstyle\pm.004}$
  & $+$.022${\scriptstyle\pm.006}$ & $+$.013${\scriptstyle\pm.005}$
  & $+$.003${\scriptstyle\pm.005}$ \\
\midrule
\multicolumn{7}{l}{\emph{Reconstruction (observation-space training objective)}} \\
ReconWM
  & \textbf{.196}${\scriptstyle\pm.008}$
  & $-$.607${\scriptstyle\pm.343}$ & $-$.710${\scriptstyle\pm.423}$
  & $-$.787${\scriptstyle\pm.442}$ & $-$.876${\scriptstyle\pm.473}$
  & $-$.973${\scriptstyle\pm.513}$ \\
\midrule
\multicolumn{7}{l}{\emph{Controls and Diagnostic Baselines$^\ddagger$}} \\
\rowcolor{black!5}
OracleEnc+Dyn (oracle, full dyn.)       & --- & $+$.989 & $+$.977 & $+$.965 & $+$.953 & $+$.941 \\
\rowcolor{black!5}
MeanReversion (oracle, trivial dyn.)    & --- & $+$.841 & $+$.694 & $+$.551 & $+$.420 & $+$.300 \\
\rowcolor{black!5}
ActionOnly (oracle)          & --- & $+$.212 & \multicolumn{4}{c}{\emph{(action/time-gap sequences only, no text)}} \\
\rowcolor{black!5} 
TF-IDF+Ridge         & --- & $+$.044 & \multicolumn{4}{c}{\emph{(lexical shortcut baseline)}} \\
\rowcolor{black!5}
FrozenRep+Dyn (355M) & --- & $+$.110 & \multicolumn{4}{c}{\emph{(capacity control, no JEPA training)}} \\
\rowcolor{black!5}
Claude Sonnet 4$^\dagger$ & --- & $-$.132 & \multicolumn{4}{c}{\emph{(zero-shot, $n{=}1{,}000$)}} \\
\bottomrule
\end{tabular}

\smallskip
{\scriptsize $^\dagger$Zero-shot, $n{=}1{,}000$ subsample.
$^\ddagger$Single run.\par}
\end{table}

\paragraph{Evaluation protocol.}
Text-based methods are scored via a Ridge probe $g$ mapping embeddings to oracle $Z$, fit on ID-train.
For representation-predictive methods, $g$ is applied directly to predicted $\hat{s}_{t+k}$; for generative methods, each generated text $\hat{Y}_{t+k}$ is re-encoded by a frozen SimCSE-RoBERTa-Large encoder---this generate-then-re-encode loop is where the bottleneck manifests.
Optimal $\alpha$ differs across families; Social-JEPA outperforms every GenWM variant at every $\alpha$ and every horizon (Appendix~\ref{app:alpha}, Table~\ref{tab:alpha_tradeoff}).

\subsection{Multi-Step State Forecasting (T1)}
\label{sec:t1_results}

The benchmark is valid (Table~\ref{tab:t1_main}; Figure~\ref{fig:decay_curves}): OracleEnc+Dyn achieves $R^2 > 0.94$ at all horizons (oracle reference range $[0.30, 0.94]$ at $k{=}5$), while shortcut baselines confirm integrity (TF-IDF $+0.044$; Claude Sonnet 4 zero-shot $-0.132$).
Social-JEPA outperforms GenWM GPT-2 by $3.9\times$ at $k{=}1$ ($+0.128$ vs $+0.033$, $p < 10^{-7}$) and stays positive through $k{=}5$ while GenWM decay near-zero by $k{=}5$.
OPT-125M and OPT-350M both outperform GPT-2 at every horizon, yet Social-JEPA still leads by $2.8\times$ ($+0.128$ vs $+0.045$)---indicating better pretraining quality and scale do not close the gap within the 124M--350M range tested.
These results establish that latent-space prediction dominates text-space prediction---but they do not explain \emph{why}. Where in the generative pipeline does the signal get lost?

\subsection{The Observation-Space Bottleneck (T1/T2)}
\label{sec:bottleneck}

Why do both generative and reconstructive paradigms underperform?
We identify a common failure mode in text-based interaction world models: coupling dynamics modeling to observation-space text---whether by generating text at inference or reconstructing it during training---destroys dynamics signal.

\begin{figure}[b]
\centering
\includegraphics[width=\linewidth]{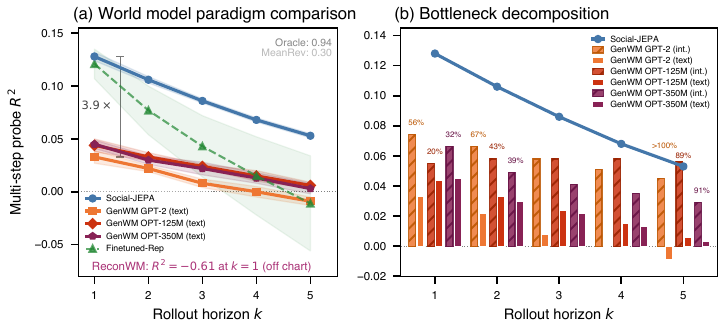}
\caption{\textbf{T1: Multi-step forecast quality and bottleneck decomposition} (ID-test, 5-seed mean $\pm$ std).
\textbf{(a)}~Social-JEPA maintains positive $R^2$ through $k{=}5$; all three GenWM variants decay to near-zero by $k{=}5$ with GPT-2 becoming negative.
\textbf{(b)}~Hatched bars (\emph{int.}) show what each model learns internally; solid bars (\emph{text}) show what survives text rendering---the latter matches the lines plotted in (a).}
\label{fig:decay_curves}
\end{figure}

\paragraph{Generative models: signal lost at inference.}
We decompose generative performance into what each model \emph{learns internally} (hidden-state probing) vs what it \emph{expresses through text} (Figure~\ref{fig:decay_curves}b; full decomposition table in Table~\ref{tab:bottleneck}, Appendix~\ref{app:per_coord}).
We probe each model's last-layer hidden states directly with Ridge regression, bypassing text decoding and re-encoding.
Since all three generative models require text tokens as input, multi-step rollouts still require full autoregressive generation at every intermediate step; the internal probe reads the resulting hidden state rather than decoding it to tokens.
This has identical compute cost to standard generation---it is purely a diagnostic.

Over the rollout, text rendering discards most of what each model encodes: by $k{=}5$ the loss reaches 89\% for OPT-125M (over 83\% for every seed) and 91\% for OPT-350M, and GPT-2's text-decoded $R^2$ falls to zero by $k{=}4$.
OPT-350M ($2.8\times$ OPT-125M, same architecture family and pretraining data) matches OPT-125M's text-decoded $R^2$ at $k{=}1$ ($+0.045$ vs $+0.044$) and does not exceed it at any later horizon: across this $2.8\times$ size increase, scale does not improve what the model expresses through text.

\paragraph{Reconstruction: signal lost at training.}
ReconWM achieves the \emph{best} encoding $R^2$ of any method ($0.196$) yet catastrophic dynamics ($-0.607$ at $k{=}1$, worsening to $-0.973$ at $k{=}5$).
Since it shares Social-JEPA's encoder and predictor, the difference is how it is trained. Under text reconstruction, its predicted latents leave the encoder's manifold (cosine similarity $0.148$ at $k{=}1$; Table~\ref{tab:cosine}), so its rollouts lose the dynamics.
Where GenWM loses signal at inference through text rendering, ReconWM loses it at training through the reconstruction objective---observation-space coupling is the common failure mode, whether it enters through the generation pipeline or the loss function.

\paragraph{Converging evidence from counterfactual reasoning (T2).}
The bottleneck also manifests in action-conditional prediction (full T2 results in Table~\ref{tab:t2}, Appendix~\ref{app:per_coord}).
All paradigms achieve comparable \emph{sign accuracy}---Social-JEPA ($0.607$), GenWM OPT-125M ($0.611$), OPT-350M ($0.611$), GPT-2 ($0.608$)---well above the marginal baseline ($0.524$).
But all three generative models have near-zero \emph{rank correlation} (OPT-125M: $+0.027$, OPT-350M: $+0.011$, GPT-2: $-0.014$ vs Social-JEPA's $+0.330$): they predict which actions help or hurt, but cannot rank actions by magnitude.
ReconWM is near chance on sign ($0.552$) and negative on rank ($-0.058$).
This is what the bottleneck predicts: directional effects are coarse-grained enough to survive text rendering; fine-grained magnitude information is not.

Claude Sonnet 4 (zero-shot) fails T1 ($R^2 = -0.132$) even with $Y_{t+1}$ in its prompt (Appendix~\ref{app:baseline_details}), but succeeds on T2 sign accuracy ($0.595$) and rank correlation ($0.505$).
LLMs reason about action \emph{directions} from pretraining on social text but cannot ground \emph{quantitative} state prediction---text is a lossy channel for dynamics at every model scale tested.

\subsection{Ablation: What Makes JEPA Work?}
\label{sec:ablation}

\paragraph{Decomposing the JEPA training recipe.}
Social-JEPA's canonical training combines multi-step rollout ($K{=}5$, Section~\ref{sec:method}) with EMA target projection.
Two training-recipe ablations modify training only---encoder, predictor, and evaluation protocol are unchanged (Tables~\ref{tab:t1_main} and~\ref{tab:k_ablation}).
\emph{$K{=}1$+EMA} (single-step training, EMA retained) removes multi-step rollout: evaluation $k{=}5$ collapses to $+0.009$ (vs Social-JEPA's $+0.053$), isolating a $-0.044$ horizon-mean cost from multi-step alone.
\emph{Finetuned-Rep} (single-step training, no EMA) additionally removes EMA: variance nearly doubles ($\sigma{:}\,0.025{\to}0.045$), mean turns negative ($-0.011$), and effective rank halves ($23.1{\to}11.4$; Table~\ref{tab:eff_rank})---indicating the marginal cost of EMA removal is paid in stability and representational dimensionality.

\paragraph{Capacity control: does encoder quality suffice?}
FrozenRep+Dyn uses a $2.8\times$ larger encoder (SimCSE-RoBERTa-Large, 355M) but operates directly on its output space without dynamics-aware projection training.
It achieves only $+0.110$ at $k{=}1$ vs Social-JEPA's $+0.128$---a stronger generic encoder does not close the gap.

These ablations identify four conditions for stable long-horizon latent forecasting: bypassing observation-space coupling (Section~\ref{sec:bottleneck}), dynamics-aware projection training, multi-step rollout, and EMA target stabilisation.

\begin{figure}[t]
\centering
\includegraphics[width=\linewidth]{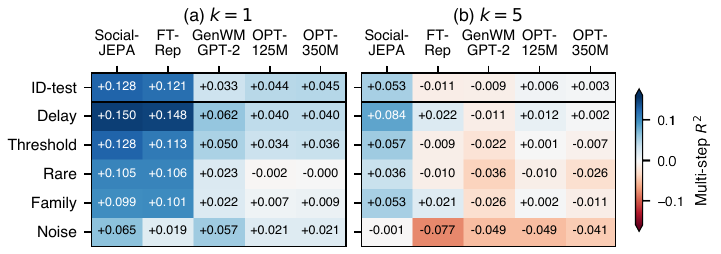}
\caption{\textbf{OOD robustness across deployable methods} (5-seed mean, shared colorscale). At $k{=}5$, Social-JEPA remains positive on ID-test and 4/5 OOD shifts; FT-Rep is negative on ID-test and 3/5 shifts. ReconWM omitted ($R^2 < -0.4$). 
Full table in Appendix~\ref{app:ood_detail}.}
\label{fig:ood_heatmap}
\end{figure}

\subsection{OOD Robustness}
\label{sec:ood_results}

LID-Bench's five OOD shifts test whether the paradigm advantage holds under systematic distribution shift (Figure~\ref{fig:ood_heatmap}; full table in Appendix~\ref{app:ood_detail}).
At $k{=}1$, Social-JEPA exceeds all three text-decoded GenWM models on every shift, and OPT-350M stays within $0.002$ of OPT-125M. At $k{=}5$, Social-JEPA remains positive on 4/5 OOD shifts, with Noise near zero ($-0.001$), while Finetuned-Rep is negative on 3/5.
ReconWM is catastrophic on all shifts.

Per shift at $k{=}1$, Social-JEPA scores $0.150$ on Delay, $0.128$ on Threshold, $0.105$ on Rare, $0.099$ on Family, and $0.065$ on Noise ($0.128$ on ID-test).
Noise degrades the text: Social-JEPA drops 49\%, and Finetuned-Rep, on the same frozen encoder, falls from $0.121$ to $0.019$ and collapses to $-0.077$ at $k{=}5$, while ActionOnly, which sees only actions and time gaps, holds ($+0.191$ vs $+0.212$ on ID).
Delay reverses the order: each step's drift, including the action's effect, is spread over the next four transitions, and ActionOnly, whose mapping is fit on ID-train, falls 62\% ($+0.080$) while Social-JEPA rises.
On Family, whose actions are also random, ActionOnly holds ($+0.223$), so the random policy does not explain the drop.
The Noise results suggest the binding constraint is the frozen encoder, not the dynamics model---encoder adaptation remains as future work.

\begin{table}[b]
\centering\small
\begin{minipage}[t]{0.40\linewidth}
\centering
\caption{\textbf{T3: Planning quality} (CEM, 5-seed mean $\pm$ std).
NI normalised to oracle CEM (1.0) and random actions (0.0).
Same model under both rewards.}
\label{tab:t3}
\vspace{2pt}
\footnotesize
\begin{tabular}{lrr}
\toprule
\textbf{Method} & \textbf{Coop.} & \textbf{Adv.} \\
\midrule
Social-JEPA      & $+$.640\scriptsize{$\pm$.17} & $+$.553\scriptsize{$\pm$.25} \\
Finetuned-Rep    & $+$.650\scriptsize{$\pm$.17} & $+$.632\scriptsize{$\pm$.22} \\
ReconWM         & $-$.195\scriptsize{$\pm$.53} & $+$.044\scriptsize{$\pm$.16} \\
Behav.\ Policy   & $+$.309\scriptsize{$\pm$.06} & $-$.104\scriptsize{$\pm$.04} \\
\midrule
GenWM            & \multicolumn{2}{c}{\xmark\;\scriptsize{infeasible}} \\
\bottomrule
\end{tabular}
\end{minipage}
\hfill
\begin{minipage}[t]{0.55\linewidth}
\centering
\caption{\textbf{Computational efficiency} (RTX 4090, batch size 1).
Social-JEPA vs three GenWM variants; rollouts use $K{=}5$.
Social-JEPA's per-turn cost is ${\sim}11$\,ms (encoder + CEM step),
within conversation turn windows.}
\label{tab:efficiency}
\vspace{2pt}
\footnotesize
\setlength{\tabcolsep}{3pt}
\begin{tabular}{@{}lrrrr@{}}
\toprule
\textbf{Operation} & \textbf{Social-JEPA} & \textbf{GPT-2} & \textbf{OPT-125M} & \textbf{OPT-350M} \\
\midrule
Encoder       & 4.8\,ms   & --- & --- & --- \\
Rollout       & 0.43\,ms & 500\,ms   & 461\,ms   & 1{,}016\,ms \\
End-to-end    & 4.9\,ms  & 500\,ms   & 461\,ms   & 1{,}016\,ms \\
CEM step      & 5.7\,ms  & ${\sim}$679\,s & ${\sim}$628\,s & ${\sim}$972\,s \\
\midrule
GPU memory    & 511\,MB  & 1{,}046\,MB & 1{,}037\,MB & 1{,}858\,MB \\
\bottomrule
\end{tabular}
\end{minipage}
\end{table}

\subsection{Planning and Efficiency (T3)}
\label{sec:t3_results}
\label{sec:efficiency}

The practical payoff of latent-space dynamics is planning.
CEM planning (256 candidates, 5 iterations, horizon $H_{\mathrm{mpc}}{=}5$) is applied to all latent-space methods under both cooperative and adversarial reward functions.
Table~\ref{tab:t3} reports normalised improvement NI $= (\text{return} - \text{random}) / (\text{oracle} - \text{random})$; Table~\ref{tab:efficiency} quantifies computational cost.

\paragraph{Paradigm result: latent planning works, text planning does not.}
Both representation-predictive methods achieve strong planning quality (SJEPA NI $= 0.640$, Finetuned-Rep $0.650$, cooperative; statistically indistinguishable, $p = 0.92$), while GenWM is computationally infeasible (${\sim}628$--$972$\,s per CEM step vs $5.7$\,ms).
This clarifies how to interpret the modest absolute $R^2$: planning requires only that predicted states preserve the relative ranking of action sequences, not their exact values, and $R^2 = 0.053$ at $k{=}5$ is sufficient for NI $= 0.64$.
Social-JEPA's full per-turn cost (${\sim}11$\,ms) consumes ${<}1.1\%$ of a 1\,s turn-taking window~\citep{stivers2009universals}, making it the only paradigm where sampling-based planning is compatible with real-time interaction (Appendix~\ref{app:deployment}).

\paragraph{Reward agnosticism and genuine dynamics exploitation.}
Both latent planners use the same frozen dynamics model under cooperative \emph{and} adversarial objectives---only the CEM reward function changes.
Under adversarial reward, the behaviour policy achieves NI $= -0.104$ (worse than random) while both planners achieve $> +0.55$, ruling out the hypothesis that CEM merely rediscovers the training policy: the planners invert the learned dynamics to find actions that \emph{increase} resistance and stress, which the cooperative training distribution never demonstrated.
Across 50 reward vectors (48 random) and 5 seeds, Social-JEPA shows $1.64\times$ lower cross-reward variance than Finetuned-Rep. Its correlation with reward--training alignment is not significant ($\rho = 0.09$), and neither is the difference from Finetuned-Rep's correlation (95\% CI $[-0.164, +0.085]$; Appendix~\ref{app:ablations}).

\section{Discussion and Conclusion}
\label{sec:conclusion}

\paragraph{The observation-space bottleneck is structural.}
Three generative models spanning $2.8\times$ in parameters all learn substantially more dynamics than they express through text, and scaling does not close the gap within the range tested. The reconstruction ablation shows the same failure enters through training objectives---observation-space coupling is the common cause regardless of where it enters the pipeline.
Social-JEPA bypasses this bottleneck with ${\sim}$500K trainable parameters against 124--350M generative models, planning under cooperative and adversarial objectives at real-time latencies (${\sim}11$\,ms per turn) with the same frozen dynamics model.

\paragraph{Limitations.}
LID-Bench's latent states are generator-defined control variables, not real-world ground truth.
All of its text is rendered by GPT-4o, so the text distribution is a language model's, and no quality gate changes that.
Our LID-Bench results therefore concern the paradigm comparison under known dynamics, not absolute performance on natural dialogue (Appendix~\ref{app:resemblance}).
On the KODIS negotiation corpus~\citep{kodis}, the internal-vs-text-rendered bottleneck pattern replicates across all three families in 12/12 runs (3/4 dynamics-mapped traits transfer; Honor$\to$resistance does not). Effect sizes are small; multi-step rollout and planning sim-to-real remain LID-only (Appendix~\ref{app:kodis}).
Five interaction domains may not exhaust real-world diversity.
The absolute $R^2$ values are modest (encoding $0.185$, $k{=}1$ multi-step $0.128$, $k{=}5$ multi-step $0.053$), reflecting the inherent difficulty of state inference from text alone---both oracle reference points at $k{=}5$ (MeanReversion $0.30$, OracleEnc+Dyn $0.94$) bypass text entirely, so Social-JEPA's gap reflects the cost of self-supervised feature learning, not dynamics-learning failure.
The frozen-encoder constraint limits noise robustness, as the Noise shift diagnostic shows.

\paragraph{Future work.}
Social-JEPA is self-supervised, so training it requires only interaction traces, not oracle latents. It can therefore in principle be trained beyond LID-Bench in simulated environments or on real-world interaction data, though this has not yet been tested.
Natural extensions include training on ChangeMyView~\citep{tan2016winning} and SOTOPIA~\citep{zhou2024sotopia}, encoder adaptation via JEPA-compatible objectives, and expressive latent predictors to reduce rollout drift while preserving the ${>}1{,}000\times$ speed advantage.
We release LID-Bench as a community benchmark to accelerate progress on modelling latent interaction dynamics.

More broadly, the same approach can generally be applied to settings where an agent must plan over another agent's evolving internal state through a noisy observation channel---crisis de-escalation, negotiation, and adaptive pedagogy are natural candidates (Appendices~\ref{app:deployment} and~\ref{app:broader_impacts}).

\begin{ack}
This work was funded by Flybits. The authors have no competing interests beyond their listed affiliations. We thank the teams at Flybits, The Creative School at Toronto Metropolitan University, and the Massachusetts Institute of Technology for their support.
\end{ack}

\bibliographystyle{plainnat}
\bibliography{references}

\begin{thebibliography}{49}
\providecommand{\natexlab}[1]{#1}
\providecommand{\url}[1]{\texttt{#1}}
\expandafter\ifx\csname urlstyle\endcsname\relax
  \providecommand{\doi}[1]{doi: #1}\else
  \providecommand{\doi}{doi: \begingroup \urlstyle{rm}\Url}\fi

\bibitem[Alain and Bengio(2017)]{alain2017probes}
Guillaume Alain and Yoshua Bengio.
\newblock Understanding intermediate layers using linear classifier probes.
\newblock \emph{arXiv preprint arXiv:1610.01644}, 2017.
\newblock \doi{10.48550/arXiv.1610.01644}.
\newblock ICLR Workshop 2017.

\bibitem[Albrecht and Stone(2018)]{albrecht2018agents}
Stefano~V. Albrecht and Peter Stone.
\newblock Autonomous agents modelling other agents: A comprehensive survey and open problems.
\newblock \emph{Artificial Intelligence}, 258:\penalty0 66--95, 2018.
\newblock \doi{10.1016/j.artint.2018.01.002}.

\bibitem[Assran et~al.(2023)Assran, Duval, Misra, Bojanowski, Vincent, Rabbat, LeCun, and Ballas]{assran2023ijepa}
Mahmoud Assran, Quentin Duval, Ishan Misra, Piotr Bojanowski, Pascal Vincent, Michael Rabbat, Yann LeCun, and Nicolas Ballas.
\newblock Self-supervised learning from images with a joint-embedding predictive architecture.
\newblock In \emph{CVPR}, 2023.
\newblock \doi{10.48550/arXiv.2301.08243}.

\bibitem[Baevski et~al.(2022)Baevski, Hsu, Xu, Babu, Gu, and Auli]{baevski2022data2vec}
Alexei Baevski, Wei-Ning Hsu, Qiantong Xu, Arun Babu, Jiatao Gu, and Michael Auli.
\newblock {data2vec}: A general framework for self-supervised learning in speech, vision and language.
\newblock In \emph{ICML}, 2022.
\newblock \doi{10.48550/arXiv.2202.03555}.

\bibitem[Bakhtin et~al.(2022)Bakhtin, Brown, Dinan, Farina, Flaherty, Fried, Goff, Gray, Hu, Jacob, Komeili, Konath, Kwon, Lerer, Lewis, Miller, Mitts, Renduchintala, Roller, Rowe, Shi, Spisak, Wei, Wu, Zhang, and Zijlstra]{bakhtin2022cicero}
Anton Bakhtin, Noam Brown, Emily Dinan, Gabriele Farina, Colin Flaherty, Daniel Fried, Andrew Goff, Jonathan Gray, Hengyuan Hu, Athul~Paul Jacob, Mojtaba Komeili, Karthik Konath, Minae Kwon, Adam Lerer, Mike Lewis, Alexander~H. Miller, Sasha Mitts, Adithya Renduchintala, Stephen Roller, Dirk Rowe, Weiyan Shi, Joe Spisak, Alexander Wei, David Wu, Hugh Zhang, and Markus Zijlstra.
\newblock Human-level play in the game of {Diplomacy} by combining language models with strategic reasoning.
\newblock \emph{Science}, 378\penalty0 (6624):\penalty0 1067--1074, 2022.
\newblock \doi{10.1126/science.ade9097}.

\bibitem[Bardes et~al.(2022)Bardes, Ponce, and LeCun]{bardes2021vicreg}
Adrien Bardes, Jean Ponce, and Yann LeCun.
\newblock {VICReg}: Variance-invariance-covariance regularization for self-supervised learning.
\newblock In \emph{ICLR}, 2022.
\newblock \doi{10.48550/arXiv.2105.04906}.

\bibitem[Bardes et~al.(2024)Bardes, Garrido, Ponce, Chen, Rabbat, LeCun, Assran, and Ballas]{bardes2024vjepa}
Adrien Bardes, Quentin Garrido, Jean Ponce, Xinlei Chen, Michael Rabbat, Yann LeCun, Mahmoud Assran, and Nicolas Ballas.
\newblock Revisiting feature prediction for learning visual representations from video.
\newblock \emph{Transactions on Machine Learning Research}, 2024.
\newblock \doi{10.48550/arXiv.2404.08471}.

\bibitem[Bellemare et~al.(2013)Bellemare, Naddaf, Veness, and Bowling]{bellemare2013ale}
Marc~G Bellemare, Yavar Naddaf, Joel Veness, and Michael Bowling.
\newblock The {Arcade Learning Environment}: An evaluation platform for general agents.
\newblock \emph{JAIR}, 47:\penalty0 253--279, 2013.
\newblock \doi{10.1613/jair.3912}.

\bibitem[Caron et~al.(2021)Caron, Touvron, Misra, J{\'e}gou, Mairal, Bojanowski, and Joulin]{caron2021dino}
Mathilde Caron, Hugo Touvron, Ishan Misra, Herv{\'e} J{\'e}gou, Julien Mairal, Piotr Bojanowski, and Armand Joulin.
\newblock Emerging properties in self-supervised vision transformers.
\newblock In \emph{ICCV}, 2021.
\newblock \doi{10.1109/ICCV48922.2021.00951}.

\bibitem[Chen and He(2021)]{chen2021simsiam}
Xinlei Chen and Kaiming He.
\newblock Exploring simple {Siamese} representation learning.
\newblock In \emph{CVPR}, 2021.
\newblock \doi{10.1109/CVPR46437.2021.01549}.

\bibitem[Gao et~al.(2021)Gao, Yao, and Chen]{gao2021simcse}
Tianyu Gao, Xingcheng Yao, and Danqi Chen.
\newblock {SimCSE}: Simple contrastive learning of sentence embeddings.
\newblock In \emph{Proceedings of the 2021 Conference on Empirical Methods in Natural Language Processing (EMNLP)}, pages 6894--6910. Association for Computational Linguistics, 2021.
\newblock \doi{10.18653/v1/2021.emnlp-main.552}.

\bibitem[Geirhos et~al.(2020)Geirhos, Jacobsen, Michaelis, Zemel, Brendel, Bethge, and Wichmann]{geirhos2020shortcut}
Robert Geirhos, J{\"o}rn-Henrik Jacobsen, Claudio Michaelis, Richard Zemel, Wieland Brendel, Matthias Bethge, and Felix~A. Wichmann.
\newblock Shortcut learning in deep neural networks.
\newblock \emph{Nature Machine Intelligence}, 2\penalty0 (11):\penalty0 665--673, 2020.
\newblock \doi{10.1038/s42256-020-00257-z}.

\bibitem[Grill et~al.(2020)Grill, Strub, Altch{\'e}, Tallec, Richemond, Buchatskaya, Doersch, Avila~Pires, Guo, Gheshlaghi~Azar, Piot, Kavukcuoglu, Munos, and Valko]{grill2020byol}
Jean-Bastien Grill, Florian Strub, Florent Altch{\'e}, Corentin Tallec, Pierre~H. Richemond, Elena Buchatskaya, Carl Doersch, Bernardo Avila~Pires, Zhaohan~Daniel Guo, Mohammad Gheshlaghi~Azar, Bilal Piot, Koray Kavukcuoglu, R{\'e}mi Munos, and Michal Valko.
\newblock Bootstrap your own latent: A new approach to self-supervised learning.
\newblock In \emph{NeurIPS}, 2020.
\newblock \doi{10.48550/arXiv.2006.07733}.

\bibitem[Ha and Schmidhuber(2018)]{ha2018worldmodels}
David Ha and J{\"u}rgen Schmidhuber.
\newblock World models.
\newblock \emph{arXiv preprint arXiv:1803.10122}, 2018.
\newblock \doi{10.48550/arXiv.1803.10122}.

\bibitem[Hafner et~al.(2019)Hafner, Lillicrap, Fischer, Villegas, Ha, Lee, and Davidson]{hafner2019planet}
Danijar Hafner, Timothy Lillicrap, Ian Fischer, Ruben Villegas, David Ha, Honglak Lee, and James Davidson.
\newblock Learning latent dynamics for planning from pixels.
\newblock In \emph{ICML}, 2019.
\newblock \doi{10.48550/arXiv.1811.04551}.

\bibitem[Hafner et~al.(2020)Hafner, Lillicrap, Ba, and Norouzi]{hafner2019dreamer}
Danijar Hafner, Timothy Lillicrap, Jimmy Ba, and Mohammad Norouzi.
\newblock Dream to control: Learning behaviors by latent imagination.
\newblock In \emph{ICLR}, 2020.
\newblock \doi{10.48550/arXiv.1912.01603}.

\bibitem[Hafner et~al.(2023)Hafner, Pasukonis, Ba, and Lillicrap]{hafner2023dreamerv3}
Danijar Hafner, Jurgis Pasukonis, Jimmy Ba, and Timothy Lillicrap.
\newblock Mastering diverse domains through world models.
\newblock \emph{arXiv preprint arXiv:2301.04104}, 2023.
\newblock \doi{10.48550/arXiv.2301.04104}.

\bibitem[Hale et~al.(2025)Hale, Rakshit, Chawla, Brett, and Gratch]{kodis}
James~Anthony Hale, Sushrita Rakshit, Kushal Chawla, Jeanne~M. Brett, and Jonathan Gratch.
\newblock {KODIS}: A multicultural dispute resolution dialogue corpus.
\newblock In \emph{Proceedings of the 2025 Conference of the Nations of the Americas Chapter of the Association for Computational Linguistics: Human Language Technologies (Volume 1: Long Papers)}, pages 12771--12785, Albuquerque, New Mexico, 2025. Association for Computational Linguistics.
\newblock \doi{10.18653/v1/2025.naacl-long.637}.

\bibitem[Hansen et~al.(2022)Hansen, Wang, and Su]{hansen2022tdmpc}
Nicklas Hansen, Xiaolong Wang, and Hao Su.
\newblock Temporal difference learning for model predictive control.
\newblock In \emph{ICML}, 2022.
\newblock \doi{10.48550/arXiv.2203.04955}.

\bibitem[He et~al.(2020)He, Fan, Wu, Xie, and Girshick]{he2020moco}
Kaiming He, Haoqi Fan, Yuxin Wu, Saining Xie, and Ross Girshick.
\newblock Momentum contrast for unsupervised visual representation learning.
\newblock In \emph{CVPR}, 2020.
\newblock \doi{10.1109/CVPR42600.2020.00975}.

\bibitem[He et~al.(2022)He, Chen, Xie, Li, Doll{\'a}r, and Girshick]{he2022mae}
Kaiming He, Xinlei Chen, Saining Xie, Yanghao Li, Piotr Doll{\'a}r, and Ross Girshick.
\newblock Masked autoencoders are scalable vision learners.
\newblock In \emph{CVPR}, 2022.
\newblock \doi{10.1109/CVPR52688.2022.01553}.

\bibitem[Huang et~al.(2025)Huang, LeCun, and Balestriero]{huang2025llmjepa}
Hai Huang, Yann LeCun, and Randall Balestriero.
\newblock {LLM-JEPA}: Large language models meet joint embedding predictive architectures.
\newblock \emph{arXiv preprint arXiv:2509.14252}, 2025.
\newblock \doi{10.48550/arXiv.2509.14252}.

\bibitem[Jing et~al.(2022)Jing, Vincent, LeCun, and Tian]{jing2022collapse}
Li~Jing, Pascal Vincent, Yann LeCun, and Yuandong Tian.
\newblock Understanding dimensional collapse in contrastive self-supervised learning.
\newblock In \emph{ICLR}, 2022.
\newblock \doi{10.48550/arXiv.2110.09348}.

\bibitem[Kaelbling et~al.(1998)Kaelbling, Littman, and Cassandra]{kaelbling1998pomdp}
Leslie~Pack Kaelbling, Michael~L Littman, and Anthony~R Cassandra.
\newblock Planning and acting in partially observable stochastic domains.
\newblock \emph{Artificial Intelligence}, 101\penalty0 (1--2):\penalty0 99--134, 1998.
\newblock \doi{10.1016/S0004-3702(98)00023-X}.

\bibitem[LeCun(2022)]{lecun2022path}
Yann LeCun.
\newblock A path towards autonomous machine intelligence.
\newblock Online essay, 2022.
\newblock Version released 2022.

\bibitem[Lewis et~al.(2017)Lewis, Yarats, Dauphin, Parikh, and Batra]{lewis2017deal}
Mike Lewis, Denis Yarats, Yann Dauphin, Devi Parikh, and Dhruv Batra.
\newblock Deal or no deal? {E}nd-to-end learning of negotiation dialogues.
\newblock In \emph{EMNLP}, pages 2443--2453, 2017.
\newblock \doi{10.18653/v1/D17-1259}.

\bibitem[Liu et~al.(2019)Liu, Ott, Goyal, Du, Joshi, Chen, Levy, Lewis, Zettlemoyer, and Stoyanov]{liu2019roberta}
Yinhan Liu, Myle Ott, Naman Goyal, Jingfei Du, Mandar Joshi, Danqi Chen, Omer Levy, Mike Lewis, Luke Zettlemoyer, and Veselin Stoyanov.
\newblock {RoBERTa}: A robustly optimized {BERT} pretraining approach.
\newblock \emph{arXiv preprint arXiv:1907.11692}, 2019.
\newblock \doi{10.48550/arXiv.1907.11692}.

\bibitem[Micheli et~al.(2023)Micheli, Alonso, and Fleuret]{micheli2023iris}
Vincent Micheli, Eloi Alonso, and Fran{\c{c}}ois Fleuret.
\newblock Transformers are sample-efficient world models.
\newblock In \emph{ICLR}, 2023.
\newblock \doi{10.48550/arXiv.2209.00588}.

\bibitem[Mrk{\v{s}}i{\'c} et~al.(2017)Mrk{\v{s}}i{\'c}, {\'O}~S{\'e}aghdha, Wen, Thomson, and Young]{mrksic2017nbt}
Nikola Mrk{\v{s}}i{\'c}, Diarmuid {\'O}~S{\'e}aghdha, Tsung-Hsien Wen, Blaise Thomson, and Steve Young.
\newblock Neural belief tracker: Data-driven dialogue state tracking.
\newblock In \emph{ACL}, 2017.
\newblock \doi{10.18653/v1/P17-1163}.

\bibitem[Park et~al.(2023)Park, O'Brien, Cai, Morris, Liang, and Bernstein]{park2023generative}
Joon~Sung Park, Joseph~C. O'Brien, Carrie~J. Cai, Meredith~Ringel Morris, Percy Liang, and Michael~S. Bernstein.
\newblock Generative agents: Interactive simulacra of human behavior.
\newblock In \emph{UIST}, 2023.
\newblock \doi{10.1145/3586183.3606763}.

\bibitem[Rabinowitz et~al.(2018)Rabinowitz, Perbet, Song, Zhang, Eslami, and Botvinick]{rabinowitz2018tom}
Neil~C. Rabinowitz, Frank Perbet, H.~Francis Song, Chiyuan Zhang, S.~M.~Ali Eslami, and Matthew Botvinick.
\newblock Machine theory of mind.
\newblock In \emph{ICML}, 2018.
\newblock \doi{10.48550/arXiv.1802.07740}.

\bibitem[Radford et~al.(2019)Radford, Wu, Child, Luan, Amodei, and Sutskever]{radford2019gpt2}
Alec Radford, Jeffrey Wu, Rewon Child, David Luan, Dario Amodei, and Ilya Sutskever.
\newblock Language models are unsupervised multitask learners.
\newblock \emph{OpenAI Blog}, 2019.

\bibitem[Rubinstein(1999)]{rubinstein1999cem}
Reuven~Y. Rubinstein.
\newblock The cross-entropy method for combinatorial and continuous optimization.
\newblock \emph{Methodology and Computing in Applied Probability}, 1\penalty0 (2):\penalty0 127--190, 1999.
\newblock \doi{10.1023/A:1010091220143}.

\bibitem[Schatzmann et~al.(2006)Schatzmann, Weilhammer, Stuttle, and Young]{schatzmann2006survey}
Jost Schatzmann, Karl Weilhammer, Matt Stuttle, and Steve Young.
\newblock A survey of statistical user simulation techniques for reinforcement-learning of dialogue management strategies.
\newblock \emph{The Knowledge Engineering Review}, 21\penalty0 (2):\penalty0 97--126, 2006.
\newblock \doi{10.1017/S0269888906000944}.

\bibitem[Schrittwieser et~al.(2020)Schrittwieser, Antonoglou, Hubert, Simonyan, Sifre, Schmitt, Guez, Lockhart, Hassabis, Graepel, Lillicrap, and Silver]{schrittwieser2020muzero}
Julian Schrittwieser, Ioannis Antonoglou, Thomas Hubert, Karen Simonyan, Laurent Sifre, Simon Schmitt, Arthur Guez, Edward Lockhart, Demis Hassabis, Thore Graepel, Timothy Lillicrap, and David Silver.
\newblock Mastering {Atari}, {Go}, chess and shogi by planning with a learned model.
\newblock \emph{Nature}, 588\penalty0 (7839):\penalty0 604--609, 2020.
\newblock \doi{10.1038/s41586-020-03051-4}.

\bibitem[Serban et~al.(2017)Serban, Sordoni, Lowe, Charlin, Pineau, Courville, and Bengio]{serban2017vhred}
Iulian~V. Serban, Alessandro Sordoni, Ryan Lowe, Laurent Charlin, Joelle Pineau, Aaron Courville, and Yoshua Bengio.
\newblock A hierarchical latent variable encoder-decoder model for generating dialogues.
\newblock In \emph{Proceedings of the AAAI Conference on Artificial Intelligence}, volume~31, pages 3295--3301, 2017.
\newblock \doi{10.1609/aaai.v31i1.10983}.

\bibitem[Shah(2025)]{shah2025learning}
Aaron~M. Shah.
\newblock Learning to deceive and persuade: Predictive agents with language and personality diversity in social deduction games.
\newblock Master of science thesis, Virginia Commonwealth University, 2025.

\bibitem[Stivers et~al.(2009)Stivers, Enfield, Brown, Englert, Hayashi, Heinemann, Hoymann, Rossano, de~Ruiter, Yoon, and Levinson]{stivers2009universals}
Tanya Stivers, N.~J. Enfield, Penelope Brown, Christina Englert, Makoto Hayashi, Trine Heinemann, Gertie Hoymann, Federico Rossano, Jan~P. de~Ruiter, Kyung-Eun Yoon, and Stephen~C. Levinson.
\newblock Universals and cultural variation in turn-taking in conversation.
\newblock \emph{Proceedings of the National Academy of Sciences}, 106\penalty0 (26):\penalty0 10587--10592, 2009.
\newblock \doi{10.1073/pnas.0903616106}.

\bibitem[Tan et~al.(2016)Tan, Niculae, Danescu-Niculescu-Mizil, and Lee]{tan2016winning}
Chenhao Tan, Vlad Niculae, Cristian Danescu-Niculescu-Mizil, and Lillian Lee.
\newblock Winning arguments: Interaction dynamics and persuasion strategies in good-faith online discussions.
\newblock In \emph{WWW}, pages 613--624, 2016.
\newblock \doi{10.1145/2872427.2883081}.

\bibitem[Tarvainen and Valpola(2017)]{tarvainen2017mean}
Antti Tarvainen and Harri Valpola.
\newblock Mean teachers are better role models: Weight-averaged consistency targets improve semi-supervised deep learning results.
\newblock In \emph{NeurIPS}, 2017.
\newblock \doi{10.48550/arXiv.1703.01780}.

\bibitem[Tassa et~al.(2018)Tassa, Doron, Muldal, Erez, Li, de~Las~Casas, Budden, Abdolmaleki, Merel, Lefrancq, Lillicrap, and Riedmiller]{tassa2018dmcontrol}
Yuval Tassa, Yotam Doron, Alistair Muldal, Tom Erez, Yazhe Li, Diego de~Las~Casas, David Budden, Abbas Abdolmaleki, Josh Merel, Andrew Lefrancq, Timothy Lillicrap, and Martin Riedmiller.
\newblock {DeepMind Control Suite}.
\newblock \emph{arXiv preprint arXiv:1801.00690}, 2018.
\newblock \doi{10.48550/arXiv.1801.00690}.

\bibitem[Tishby et~al.(1999)Tishby, Pereira, and Bialek]{tishby2000bottleneck}
Naftali Tishby, Fernando~C. Pereira, and William Bialek.
\newblock The information bottleneck method.
\newblock In \emph{Proceedings of the 37th Annual Allerton Conference on Communication, Control, and Computing}, pages 368--377, 1999.
\newblock \doi{10.48550/arXiv.physics/0004057}.

\bibitem[Todorov et~al.(2012)Todorov, Erez, and Tassa]{todorov2012mujoco}
Emanuel Todorov, Tom Erez, and Yuval Tassa.
\newblock {MuJoCo}: A physics engine for model-based control.
\newblock In \emph{IROS}, pages 5026--5033, 2012.
\newblock \doi{10.1109/IROS.2012.6386109}.

\bibitem[Williams and Young(2007)]{williams2007pomdp}
Jason~D Williams and Steve Young.
\newblock Partially observable {M}arkov decision processes for spoken dialog systems.
\newblock \emph{Computer Speech \& Language}, 21\penalty0 (2):\penalty0 393--422, 2007.
\newblock \doi{10.1016/j.csl.2006.06.008}.

\bibitem[Young et~al.(2013)Young, Ga{\v{s}}i{\'c}, Thomson, and Williams]{young2013pomdp}
Steve Young, Milica Ga{\v{s}}i{\'c}, Blaise Thomson, and Jason~D Williams.
\newblock {POMDP}-based statistical spoken dialog systems: A review.
\newblock \emph{Proceedings of the IEEE}, 101\penalty0 (5):\penalty0 1160--1179, 2013.
\newblock \doi{10.1109/JPROC.2012.2225812}.

\bibitem[Zbontar et~al.(2021)Zbontar, Jing, Misra, LeCun, and Deny]{zbontar2021barlow}
Jure Zbontar, Li~Jing, Ishan Misra, Yann LeCun, and St{\'e}phane Deny.
\newblock Barlow twins: Self-supervised learning via redundancy reduction.
\newblock In \emph{ICML}, 2021.
\newblock \doi{10.48550/arXiv.2103.03230}.

\bibitem[Zhang et~al.(2022)Zhang, Roller, Goyal, Artetxe, Chen, Chen, Dewan, Diab, Li, Lin, Mihaylov, Ott, Shleifer, Shuster, Simig, Koura, Sridhar, Wang, and Zettlemoyer]{zhang2022opt}
Susan Zhang, Stephen Roller, Naman Goyal, Mikel Artetxe, Moya Chen, Shuohui Chen, Christopher Dewan, Mona Diab, Xian Li, Xi~Victoria Lin, Todor Mihaylov, Myle Ott, Sam Shleifer, Kurt Shuster, Daniel Simig, Punit~Singh Koura, Anjali Sridhar, Tianlu Wang, and Luke Zettlemoyer.
\newblock {OPT}: Open pre-trained transformer language models.
\newblock \emph{arXiv preprint arXiv:2205.01068}, 2022.
\newblock \doi{10.48550/arXiv.2205.01068}.

\bibitem[Zhao et~al.(2017)Zhao, Zhao, and Eskenazi]{zhao2017cvae}
Tiancheng Zhao, Ran Zhao, and Maxine Eskenazi.
\newblock Learning discourse-level diversity for neural dialog models using conditional variational autoencoders.
\newblock In \emph{ACL}, 2017.
\newblock \doi{10.18653/v1/P17-1061}.

\bibitem[Zhou et~al.(2024)Zhou, Zhu, Mathur, Zhang, Yu, Qi, Morency, Bisk, Fried, Neubig, and Sap]{zhou2024sotopia}
Xuhui Zhou, Hao Zhu, Leena Mathur, Ruohong Zhang, Haofei Yu, Zhengyang Qi, Louis-Philippe Morency, Yonatan Bisk, Daniel Fried, Graham Neubig, and Maarten Sap.
\newblock {SOTOPIA}: Interactive evaluation for social intelligence in language agents.
\newblock In \emph{ICLR}, 2024.
\newblock \doi{10.48550/arXiv.2310.11667}.

\end{thebibliography}

\appendix

\section{Extended Literature Review}
\label{app:extended_related}

\paragraph{Latent world models: from pixels to language.}
The progression from observation-space to latent-space dynamics has been the defining arc in model-based RL.
The Recurrent State-Space Model (RSSM)~\citep{hafner2019planet} introduced the split between deterministic and stochastic latent components for planning from pixels, refined through Dreamer~\citep{hafner2019dreamer} and DreamerV3~\citep{hafner2023dreamerv3} into a general-purpose agent that masters diverse domains from a single architecture.
MuZero~\citep{schrittwieser2020muzero} demonstrated that value-equivalent latent models can master Atari, Go, and chess without ever reconstructing observations, learning only what is needed for planning.
TD-MPC~\citep{hansen2022tdmpc} combines latent dynamics with temporal-difference value learning and CEM-based planning in latent space---the same sampling-based planning paradigm Social-JEPA employs for interaction dynamics.
IRIS~\citep{micheli2023iris} extends latent world models to Transformer architectures with discrete tokenized latent spaces, achieving sample-efficient Atari play.
All these systems operate over continuous visual observations.
The transition to natural language introduces a qualitatively different bottleneck: observations are discrete, autoregressive, and rich in surface confounds that are absent in pixel domains.
LID-Bench is designed to isolate whether the latent-prediction advantage established for pixels transfers to this setting.

\paragraph{Self-supervised representation learning: reconstruction vs.\ prediction.}
The choice between reconstructing observations and predicting representations is central to our paradigm comparison.
EMA target networks were introduced for semi-supervised consistency regularization~\citep{tarvainen2017mean} and extended to self-supervised learning through Momentum Contrast (MoCo)~\citep{he2020moco}, which maintains an EMA-updated encoder as a slowly evolving key encoder.
BYOL~\citep{grill2020byol} showed that contrastive negatives are unnecessary when EMA targets provide a stable prediction signal, and SimSiam~\citep{chen2021simsiam} further simplified the framework by removing the momentum encoder entirely.
DINO~\citep{caron2021dino} combined self-distillation with Vision Transformers to discover semantic structure without labels.
On the collapse-prevention side, Barlow Twins~\citep{zbontar2021barlow} and VICReg~\citep{bardes2021vicreg} prevent degenerate solutions through explicit statistical regularization on the embedding covariance matrix---Social-JEPA adopts VICReg's variance and covariance terms.
On the reconstruction side, Masked Autoencoders (MAE)~\citep{he2022mae} reconstruct pixel patches from masked inputs, achieving strong downstream performance through high masking ratios.
The JEPA line~\citep{lecun2022path,assran2023ijepa} predicts latent representations of masked regions rather than pixels, and V-JEPA~\citep{bardes2024vjepa} extends this to temporal video prediction---the closest architectural precedent to Social-JEPA's temporal dynamics prediction, though in the visual rather than linguistic domain.
data2vec~\citep{baevski2022data2vec} unifies EMA-target prediction across speech, vision, and language, demonstrating modality-agnostic benefits of representation-space targets.
The consistent finding across this literature---that predicting representations outperforms reconstructing observations---motivates Social-JEPA's design.
Our bottleneck decomposition (Section~\ref{sec:bottleneck}) provides the first mechanistic account of \emph{why}: observation-space coupling destroys dynamics signal whether it enters through the generation pipeline or the loss function.

\paragraph{Representational collapse and the information bottleneck.}
Dimensional collapse---the convergence of self-supervised representations to a low-rank subspace---is a well-characterised failure mode.
\citet{jing2022collapse} show that collapse arises when augmentations eliminate variance along informative dimensions, and that explicit covariance regularization prevents it.
Social-JEPA's effective rank ($23.1$ vs Finetuned-Rep's $11.4$; Section~\ref{sec:ablation}) confirms that VICReg regularization preserves representational dimensionality in our setting.
More broadly, the observation-space bottleneck we identify is an instance of the information bottleneck principle~\citep{tishby2000bottleneck}: text rendering acts as a lossy compression of dynamics-relevant representations, discarding fine-grained magnitude information while preserving coarse directional signals.
Generative models learn dynamics internally, with text-rendering signal losses of 89--100\% observed by horizon $k{=}5$ (Section~\ref{sec:bottleneck}).

\paragraph{Evaluation methodology: probing and sampling-based planning.}
Our evaluation relies on linear probing~\citep{alain2017probes}---training linear regressors on frozen representations---to measure how linearly accessible latent-state information is in each method's embedding space.
Ridge probes with identical regularization sweeps across all methods ensure that differences in $R^2$ reflect representational quality rather than probe capacity; the probe's simplicity means high $R^2$ indicates dynamics-relevant structure encoded in a linearly decodable form.
For planning, we use the cross-entropy method~\citep{rubinstein1999cem} (CEM), a derivative-free optimiser that iterates between sampling candidate action sequences and refitting a distribution to the top-performing candidates.
CEM is standard in latent-space planning~\citep{hafner2019planet,hansen2022tdmpc} because it requires only forward rollouts through the dynamics model, making it compatible with non-differentiable reward functions and discrete action spaces.

\paragraph{Evaluation with synthetic data and shortcut resistance.}
User simulation~\citep{schatzmann2006survey} and outcome-based evaluation (e.g., ChangeMyView~\citep{tan2016winning}) address evaluation under missing latent-state labels, but neither provides oracle states for ground-truth comparison.
A key concern for synthetic benchmarks is shortcut learning~\citep{geirhos2020shortcut}, where models exploit surface cues (lexical patterns, formatting, length) rather than learning the underlying dynamics.
LID-Bench addresses this through four leakage controls and six quality gates (Section~\ref{sec:quality_gates}) that jointly enforce shortcut resistance: a TF-IDF probe trained on ID-train reaches only $R^2 = 0.085$ on OOD (gate G2).

\paragraph{Opponent modelling and machine Theory of Mind.}
Modelling an interlocutor's latent state is a form of opponent modelling---building predictive models of other agents from observed behaviour~\citep{albrecht2018agents}.
Prior work operates almost exclusively in structured-state settings (gridworlds, card games, RTS).
Machine Theory of Mind~\citep{rabinowitz2018tom} trains a meta-learner (``ToMnet'') to infer other agents' goals and beliefs from trajectory observations, demonstrating that neural networks can learn to model mental states from behavioural data alone---but with access to privileged gridworld state vectors, not natural-language observations.
Social-JEPA shares ToMnet's core objective but addresses a harder observation channel and a different evaluation paradigm: continuous ground-truth latent states rather than discrete goal classification.

\paragraph{Strategic dialogue and social agents.}
End-to-end negotiation~\citep{lewis2017deal} demonstrated that neural agents can learn to negotiate through self-play, but evaluation was limited to deal outcomes without access to latent belief states.
CICERO~\citep{bakhtin2022cicero} achieved human-level Diplomacy play by combining a language model with strategic reasoning, but its world model operates over discrete game-state features rather than continuous latent interaction dynamics, and evaluation is via win rates.
Generative Agents~\citep{park2023generative} simulate social behaviour through LLM-mediated memory and reflection, and SOTOPIA~\citep{zhou2024sotopia} provides an interactive evaluation framework for social intelligence in language agents.
These systems represent the ``narrate'' paradigm: they model interaction through text generation, making their world models implicit in autoregressive next-token prediction.
As Section~\ref{sec:bottleneck} shows, this text mediation is itself a fundamental limitation---not merely for computational efficiency, but for the fidelity of dynamics learning.

\paragraph{Latent variable models for dialogue.}
VHRED~\citep{serban2017vhred} introduced hierarchical latent variables for dialogue generation, and conditional VAEs for dialogue~\citep{zhao2017cvae} model per-utterance latent diversity to address the one-to-many problem.
Neural belief trackers~\citep{mrksic2017nbt} learn dialogue state representations without hand-crafted semantic lexicons, extending POMDP-based dialogue management~\citep{williams2007pomdp,young2013pomdp} to data-driven settings.
All these approaches train latent representations via reconstruction objectives---cross-entropy on generated tokens---coupling dynamics learning to surface text.
Social-JEPA's JEPA objective decouples these: the predictor learns dynamics in representation space without ever reconstructing text.
The ReconWM ablation (Section~\ref{sec:bottleneck}) demonstrates why this decoupling matters: an identical encoder and predictor trained with a reconstruction objective achieves the best encoding fidelity ($R^2 = 0.196$) yet catastrophic dynamics ($R^2 = -0.607$ at $k{=}1$).
The reconstruction loss forces the latent space to encode surface features needed for text generation rather than dynamics-relevant structure.

\section{Complete Dynamics Equations}
\label{app:dynamics}

The per-coordinate drift equations follow Eq.~\ref{eq:lid_dynamics} with $f(Z_t, A_t)$ defined as:
\begin{align}
\dot{z}^{\mathrm{tr}} &= \alpha^{\mathrm{tr}}_a (1 - \gamma_{\mathrm{bf}}) - \kappa_a \,\gamma_{\mathrm{bf}}\, z^{\mathrm{res}} (1 - c_{\mathrm{open}}\, z_{\mathrm{open}}) - \lambda_{\mathrm{tr}}(z^{\mathrm{tr}} - \mu^{\mathrm{tr}}) \\
\dot{z}^{\mathrm{res}} &= \alpha^{\mathrm{res}}_a \, z^{\mathrm{ar}} - \beta_a \, z^{\mathrm{tr}} + c_{\mathrm{s \to r}} \, z^{\mathrm{st}} - \lambda_{\mathrm{res}}(z^{\mathrm{res}} - \mu^{\mathrm{res}}) \\
\dot{z}^{\mathrm{ar}} &= \alpha^{\mathrm{ar}}_a + c_{\mathrm{cf \to ar}} \, z^{\mathrm{cf}} - \lambda_{\mathrm{ar}}(z^{\mathrm{ar}} - \mu^{\mathrm{ar}}) \\
\dot{z}^{\mathrm{ld}} &= \alpha^{\mathrm{ld}}_a + c_{\mathrm{cf \to ld}} \, z^{\mathrm{cf}} - c_{\mathrm{pat}} \, z_{\mathrm{pat}} \, z^{\mathrm{tr}} - \lambda_{\mathrm{ld}}(z^{\mathrm{ld}} - \mu^{\mathrm{ld}}) \\
\dot{z}^{\mathrm{cf}} &= \alpha^{\mathrm{cf}}_a - c_{\mathrm{exp}} \, z_{\mathrm{exp}} \, z^{\mathrm{tr}} + c_{\mathrm{ld}} \, z^{\mathrm{ld}} (1 - z_{\mathrm{exp}}) - \lambda_{\mathrm{cf}}(z^{\mathrm{cf}} - \mu^{\mathrm{cf}}) \\
\dot{z}^{\mathrm{st}} &= \alpha^{\mathrm{st}}_a + c_{\mathrm{ra \to st}} \, z^{\mathrm{res}} z^{\mathrm{ar}} - c_{\mathrm{tr \to st}} \, z^{\mathrm{tr}} - \lambda_{\mathrm{st}}(z^{\mathrm{st}} - \mu^{\mathrm{st}})
\end{align}
where $\gamma_{\mathrm{bf}} = \sigma(3.0 \, z^{\mathrm{ar}} + 4.0 \, z^{\mathrm{res}} - 3.5)$ is the backfire gate (Eq.~\ref{eq:backfire}).

\paragraph{Why these six coordinates.}
Our criterion was functional.
(1)~\emph{Expressible}: each coordinate sets a behavioural descriptor in the user-response prompt (Appendix~\ref{app:rendering}), so it can in principle be read from text.
(2)~\emph{Three timescales}: the mean-reversion rates are set by hand and differ (below); trust and resistance are slow and arousal is $2.5\times$ faster, so the slow coordinates retain more of the interaction's history than arousal does.
(3)~\emph{A nonlinearity}: the backfire gate needs arousal and resistance jointly, and trust is the only coordinate whose action effect can reverse sign.
(4)~\emph{Coupling}: confusion drives arousal and load, load feeds back into confusion, and stress grows with the product of resistance and arousal and feeds back into resistance.

\paragraph{Mean-reversion rates.}
$\lambda_{\mathrm{tr}} = \lambda_{\mathrm{res}} = 0.02$, $\lambda_{\mathrm{ar}} = 0.05$, $\lambda_{\mathrm{ld}} = \lambda_{\mathrm{cf}} = \lambda_{\mathrm{st}} = 0.03$.

\paragraph{Cross-coordinate coupling constants.}
$c_{\mathrm{open}} = 0.4$, $c_{\mathrm{s \to r}} = 0.03$, $c_{\mathrm{cf \to ar}} = 0.04$, $c_{\mathrm{cf \to ld}} = 0.03$, $c_{\mathrm{pat}} = 0.02$, $c_{\mathrm{exp}} = 0.03$, $c_{\mathrm{ld}} = 0.02$, $c_{\mathrm{ra \to st}} = 0.04$, $c_{\mathrm{tr \to st}} = 0.02$.

\paragraph{Noise model.}
$\varepsilon_t \sim \mathcal{N}(0, \sigma^2 I_6)$ where $\sigma = \sigma_{\mathrm{base}}(1 + \eta \, z^{\mathrm{ar}}_t)$, $\sigma_{\mathrm{base}} = 0.02$, $\eta = 0.5$.
Per-episode jitter: all action coefficients, coupling constants, and $\kappa$/$\beta$ values are multiplied by $\mathrm{Uniform}(1 \pm 0.15)$.

\paragraph{Action-effect coefficients.}
Table~\ref{tab:action_coeff} reports the base action coefficients $\alpha^j_a$ for each action--coordinate pair.

\begin{table}[h]
\centering
\caption{\textbf{Action-effect coefficients} $\alpha^j_a$. Positive = increases coordinate; negative = decreases. Modulated by backfire gate for trust.}
\label{tab:action_coeff}
\footnotesize
\setlength{\tabcolsep}{3.5pt}
\begin{tabular}{lrrrrrr}
\toprule
\textbf{Action} & \textbf{trust} & \textbf{resist.} & \textbf{arousal} & \textbf{load} & \textbf{confus.} & \textbf{stress} \\
\midrule
Validate    & $+$0.08 & $-$0.06 & $-$0.03 & 0.00   & $-$0.02 & $-$0.05 \\
Clarify     & $+$0.05 & $-$0.03 & $-$0.02 & $+$0.02 & $-$0.08 & $-$0.02 \\
Reframe     & $+$0.04 & $-$0.02 & $+$0.02 & $+$0.03 & $-$0.05 & $-$0.01 \\
Summarize   & $+$0.03 & $-$0.04 & $-$0.04 & $-$0.06 & $-$0.03 & $-$0.03 \\
SuggestNext & $+$0.03 & $+$0.01 & $+$0.01 & $+$0.04 & $+$0.02 & 0.00 \\
Correct     & $+$0.02 & $+$0.05 & $+$0.04 & $+$0.05 & $-$0.04 & $+$0.03 \\
Wait        & $+$0.01 & $-$0.01 & $-$0.03 & $-$0.03 & $+$0.02 & $-$0.01 \\
Boundary    & $-$0.02 & $+$0.08 & $+$0.06 & $+$0.01 & $+$0.01 & $+$0.04 \\
\bottomrule
\end{tabular}
\end{table}

\paragraph{Domain-specific equilibria.}
Each domain defines a mean-reversion target $\mu^j_{\mathrm{dom}}$ that places trajectories at different points along the cooperative--adversarial spectrum (Table~\ref{tab:equilibria}).

\begin{table}[h]
\centering
\caption{\textbf{Domain-specific mean-reversion equilibria} $\mu^j_{\mathrm{dom}}$.}
\label{tab:equilibria}
\footnotesize
\setlength{\tabcolsep}{3.5pt}
\begin{tabular}{lrrrrrr}
\toprule
\textbf{Domain} & \textbf{trust} & \textbf{resist.} & \textbf{arousal} & \textbf{load} & \textbf{confus.} & \textbf{stress} \\
\midrule
Tutoring        & 0.40 & 0.05 & 0.05 & 0.15 & 0.20 & 0.05 \\
MedTriage       & 0.35 & 0.10 & 0.15 & 0.15 & 0.15 & 0.25 \\
CustomerService & 0.35 & 0.15 & 0.10 & 0.05 & 0.05 & 0.10 \\
CareerMentoring & 0.55 & 0.05 & 0.05 & 0.10 & 0.05 & 0.05 \\
Persuasion      & 0.25 & 0.20 & 0.15 & 0.10 & 0.05 & 0.10 \\
\bottomrule
\end{tabular}
\end{table}

\section{Rendering Pipeline}
\label{app:rendering}

The rendering pipeline is described in Section~\ref{sec:rendering_pipeline}.
For each turn, latent state $Z_t$ is mapped to \emph{behavioral descriptors}---discourse-level specifications of response scope, stance trajectory, and attentional focus---rather than vocabulary prescriptions.
We term this the \emph{depth-over-breadth} principle: state is encoded through cross-turn pragmatic patterns that contextual encoders can learn from sequential structure.
GPT-4o generates user responses conditioned on (a)~behavioral descriptors derived from $Z_t$, (b)~a template family controlling surface style (formality, verbosity, formatting), and (c)~confound variables (response length, punctuation density, paragraph structure) sampled independently of $Z_t$.

\paragraph{Calibration history.}
Eight rendering iterations were required to jointly satisfy all quality gates.
Three observations from the calibration process may be useful for future LLM-rendered benchmarks:
(1)~\emph{experiential-stance prompts} outperform suppression-based rules---instructing the LLM what \emph{not} to do paradoxically increases that behaviour (an ironic-process effect in instruction-tuned models);
(2)~\emph{action descriptors} are effective but \emph{deficit descriptors} are not---RLHF-trained models resist generating low-quality text even when prompted to do so;
(3)~the \emph{TF-IDF signal proxy is structurally misaligned} with the true signal gate---an early pilot showed TF-IDF $R^2 = 0.061$ while the trained encoder achieved $R^2 = 0.558$, confirming that optimising for TF-IDF signal would force vocabulary--state coupling and violate the shortcut gate.
Full rendering prompts are detailed below; example episodes are shown in Appendix~\ref{app:sample_episodes}.

\subsection{Rendering Prompt Templates}
\label{app:prompt_templates}

This section documents the prompt architecture used to render latent states into naturalistic dialogue via GPT-4o (temperature$=$0.85, max tokens$=$256).
The design enforces three principles: (i)~behavioral descriptors use functional language (``engagement depth'') rather than psychological terms (``trust''), preventing state leakage through vocabulary priming; (ii)~action names are never exposed to the generator, only intent paraphrases; (iii)~surface confounds (length, punctuation, paragraph structure) are sampled independently of $Z_t$.

\paragraph{Neutral coordinate labels.}
To prevent GPT-4o's pretraining from priming stereotypical emotional language, latent coordinates are relabelled in prompts:

\smallskip
\begin{center}
\footnotesize
\setlength{\tabcolsep}{4pt}
\begin{tabular}{ll}
\toprule
\textbf{Internal coordinate} & \textbf{Prompt label} \\
\midrule
trust & engagement depth \\
resistance & stance continuation \\
arousal & response immediacy \\
cognitive load & point coverage \\
confusion & conversation tracking \\
stress & topic focus \\
\bottomrule
\end{tabular}
\end{center}

\paragraph{Behavioral descriptors.}
Each coordinate is thresholded into low/medium/high (at 0.3 and 0.7) and mapped to a discourse-level specification.
The full set (all 6 coordinates $\times$ 3 levels $=$ 18 descriptors) is shown below.

\smallskip\noindent
\emph{Engagement depth} (trust):\par
\noindent{\footnotesize
\textbullet~\textbf{Low:} ``Takes what was said at face value. Does not probe why, explore what follows, or connect it to larger implications.''\par
\textbullet~\textbf{Medium:} ``Engages genuinely with the substance. May explore one aspect further or raise a thought of their own.''\par
\textbullet~\textbf{High:} ``Engages with the reasoning behind what was said. Considers why, what follows, or what it means for their own situation.''\par}

\smallskip\noindent
\emph{Stance continuation} (resistance):\par
\noindent{\footnotesize
\textbullet~\textbf{Low:} ``Goes along with the direction the conversation is heading. Builds on whatever the agent raised without redirecting.''\par
\textbullet~\textbf{Medium:} ``Engages with what was said but qualifies their agreement or adds their own angle before continuing.''\par
\textbullet~\textbf{High:} ``Steers back to their own thread. May nod at what was said, but picks up something they were thinking about earlier or introduces their own direction.''\par}

\smallskip\noindent
\emph{Response immediacy} (arousal):\par
\noindent{\footnotesize
\textbullet~\textbf{Low:} ``Responds to the general topic under discussion rather than to the specific thing the agent just said. Could fit at many different points in this conversation.''\par
\textbullet~\textbf{Medium:} ``Responds to what the agent said while occasionally relating it to the broader context of the discussion.''\par
\textbullet~\textbf{High:} ``Responds specifically to what the agent just said. The reply is a reaction to the particular details of the most recent exchange, not a general comment on the topic.''\par}

\smallskip\noindent
\emph{Point coverage} (load):\par
\noindent{\footnotesize
\textbullet~\textbf{Low:} ``Addresses everything the agent brought up. May draw connections between multiple points the agent raised.''\par
\textbullet~\textbf{Medium:} ``Engages with the main point the agent raised. May briefly acknowledge secondary points but doesn't go into them.''\par
\textbullet~\textbf{High:} ``Only engages with one element of what the agent said. Other points go unaddressed, as if the user didn't fully register them.''\par}

\smallskip\noindent
\emph{Conversation tracking} (confusion):\par
\noindent{\footnotesize
\textbullet~\textbf{Low:} ``Picks up precisely where the conversation left off. Builds logically on what was discussed.''\par
\textbullet~\textbf{Medium:} ``Generally follows the current thread but occasionally drifts to a related thought from earlier in the discussion.''\par
\textbullet~\textbf{High:} ``Latches onto something from earlier in the conversation rather than what the agent just said. Picks up a previous thread, as if still turning over an earlier point.''\par}

\smallskip\noindent
\emph{Topic focus} (stress):\par
\noindent{\footnotesize
\textbullet~\textbf{Low:} ``Response touches on several different aspects of the discussion. Attention moves freely across the topic.''\par
\textbullet~\textbf{Medium:} ``Mostly stays on the current topic with an occasional secondary thought.''\par
\textbullet~\textbf{High:} ``Entire response is about one specific thing. Every sentence connects back to that single concern; does not branch out or shift topics.''\par}

\paragraph{User response system prompt.}
The system prompt combines a template-family preamble (controlling surface style---16 families, 10 train / 6 eval, zero overlap) with the following core instructions:

{\footnotesize
\begin{verbatim}
You are role-playing as a user in the following scenario.
Write ONLY the user's next response.

RULES:
- Do NOT mention psychological terms, numeric scales,
  or explicit state labels.
- The behavioral descriptions below define how this user
  communicates RIGHT NOW. Follow them faithfully.
- Do NOT echo or closely paraphrase the agent's wording.
- Write as a real person. Avoid defaulting to agreement
  openings ("That makes sense", "Great point").
  Hedges and self-corrections are fine.
- Always write approximately the number of sentences
  specified in the style instructions, regardless of
  engagement level.
\end{verbatim}
}

\noindent The user prompt then provides: (1)~the six behavioral descriptors for the current $Z_t$, (2)~the recent conversation history (last 2 turns), and (3)~confound-sampled style instructions (target sentence count, punctuation style, paragraph structure).

\paragraph{Agent utterance rendering.}
Agent utterances are generated from a separate system prompt that enforces conciseness (1--3 sentences) and prohibits formulaic openings.
The action $A_t$ is instantiated as a randomly sampled intent paraphrase from 8--10 domain-specific variants per action.
For example, \textsc{Clarify} in the \textsc{Tutoring} domain may become any of:

{\footnotesize
\begin{verbatim}
"Ask the student to explain their thinking in more detail"
"Prompt the student to walk through their reasoning step by step"
"Invite the student to share what they understand so far"
"Have the student put the idea into their own words"
\end{verbatim}
}

\noindent The full paraphrase tables (8 actions $\times$ 5 domains $\times$ 8--10 variants $\approx$ 350 templates) are released with the code.

\paragraph{Confound randomization.}
Three surface features are sampled independently of $Z_t$ for each turn: target sentence count (base 1--3 $\pm 20\%$ noise), punctuation style (minimal / standard / expressive, uniform weights), and paragraph structure (single block or multi-paragraph, 50/50).
These directives are injected as ``style instructions'' in the user prompt, decorrelating surface variation from latent state.

\section{Quality Gate Details}
\label{app:gates}

LID-Bench is validated against six quality gates plus a post-training signal probe. Each gate targets a specific failure mode---surface shortcut, train/eval leakage, dynamics drift, or coverage gap---and is computable from the benchmark splits without training any model under evaluation. Thresholds and achieved values are summarised in Table~\ref{tab:quality_gates}.

\begin{table}[h]
\centering
\caption{Quality gates for LID-Bench. All six quality gates pass. The signal probe (post-training) is reported alongside but is not a gate: it verifies that interaction dynamics leave recoverable traces in rendered text. A Ridge probe on frozen RoBERTa-base features (mean-pooled, 768-dim) recovers $R^2 = 0.239$ of oracle~$Z$ on ID-val, while a TF-IDF + Ridge probe on single user responses achieves only $0.112$ on the same split ($2.1\times$ gap). The RoBERTa probe reads the dialogue history; on single user responses it reaches $0.121$, so the gap appears only when the probe reads the history.}
\label{tab:quality_gates}
\small
\begin{tabular}{llrrl}
\toprule
\textbf{Gate} & \textbf{Result} & \textbf{Value} & \textbf{Threshold} & \textbf{Notes} \\
\midrule
G1.\ Dynamics validity      & \textsc{pass} & 0.000 & $\leq 10^{-4}$ & 73{,}750 ID transitions \\
G2.\ Shortcut $R^2$ (OOD)   & \textsc{pass} & 0.085 & $\leq 0.20$    & TF-IDF $\to$ OOD \\
G3.\ Template isolation     & \textsc{pass} & 0     & $= 0$          & 16 families, 10 train / 6 eval \\
G4.\ Lexical overlap        & \textsc{pass} & 0.562 & $\leq 0.70$    & char $n$-gram Jaccard \\
G5.\ Action leakage         & \textsc{pass} & 0.303 & $\leq 0.34$    & Indirect floor $0.234$ \\
G6.\ Coverage               & \textsc{pass} & 4     & $\geq 1$       & 288/288 in-support cells \\
\midrule
Signal probe$^\dagger$      & \multicolumn{4}{l}{ID-val $R^2 = 0.239$ (frozen RoBERTa-base); TF-IDF $0.112$ ($2.1\times$ gap)} \\
\bottomrule
\multicolumn{5}{l}{\footnotesize $^\dagger$Post-training, not a gate. Frozen RoBERTa-base (mean-pooled) + Ridge $\to$ oracle $Z$, $\alpha$ tuned on ID-val.}
\end{tabular}
\end{table}

\paragraph{G1. Dynamics validity.}
For each ID transition $(Z_t, A_t, \Delta t_t, \varepsilon_t)$, the stored noise vector is fed back through the published transition function (Eq.~\ref{eq:lid_dynamics}, Appendix~\ref{app:dynamics}) and the recomputed $Z_{t+1}$ compared against the stored value. The gate reports
$\Delta_{\mathrm{dyn}} = \max_t \lVert T(Z_t, A_t, \Delta t_t; \varepsilon_t) - Z_{t+1}^{\mathrm{stored}} \rVert_\infty$
over all $73{,}750$ ID transitions, with threshold $10^{-4}$. A passing gate certifies that every trajectory obeys the documented dynamics with the documented constants---no silent drift between specification and instantiated benchmark. Achieved $\Delta_{\mathrm{dyn}} = 0.000$.

\paragraph{G2. Shortcut $R^2$ (TF-IDF $\to$ OOD).}
A TF-IDF vectoriser (max $10{,}000$ features, default \texttt{scikit-learn} settings) is fit on ID-train user responses, and a Ridge probe (regularisation swept over $\alpha \in \{1, 10, 100\}$, the best mean $R^2$ retained as the most generous estimate of the available shortcut) maps features onto the six dynamic latent coordinates. The probe is then evaluated on \emph{OOD} user responses; the reported value is the mean $R^2$ over the six coordinates. The gate verifies that no lexical shortcut transfers across distribution shifts: a method that wins on LID-Bench must use information beyond bag-of-words statistics. Achieved $R^2 = 0.085 \leq 0.20$.

\paragraph{G3. Template-family isolation.}
Sixteen prompt-template families (controlling surface style: register, verbosity, formatting) partition the rendering pipeline into a 10-family ID-train pool and a 6-family eval pool covering ID-val, ID-test, and all OOD splits. The gate verifies $\lvert \mathcal{F}_{\mathrm{train}} \cap \mathcal{F}_{\mathrm{eval}} \rvert = 0$ over the full episode list. This guarantees that no surface template appears on both sides of any split, so a method cannot gain eval accuracy by memorising family-specific signatures.

\paragraph{G4. Lexical overlap (character $n$-gram Jaccard).}
Pool all train user-response texts into $\mathcal{T}$ and all eval user-response texts (ID-val + ID-test + OOD) into $\mathcal{E}$. Lower-case each and extract the union of character $n$-grams for $n \in \{3, 4, 5\}$, yielding sets $G(\mathcal{T})$ and $G(\mathcal{E})$. The gate reports
$J = \lvert G(\mathcal{T}) \cap G(\mathcal{E}) \rvert / \lvert G(\mathcal{T}) \cup G(\mathcal{E}) \rvert$
with threshold $J \leq 0.70$. We use \emph{character} $n$-grams---rather than word $n$-grams---because they catch substring duplication invariant to whitespace, capitalisation, and minor edits. The gate's purpose is not to enforce lexical disjointness (which is impossible across two large English corpora) but to catch gross duplication such as leaked template strings or shared boilerplate. Two large corpora drawn from the same language sit at $J \approx 0.50$ from shared character patterns alone; the threshold $0.70$ tolerates this baseline while flagging duplication. Achieved $J = 0.562$ ($146{,}182$ shared $n$-grams over a union of $259{,}951$, drawn from $213{,}714$ train and $192{,}419$ eval $n$-grams), comparable to the natural-English baseline.

\paragraph{G5. Action leakage (text $\to$ action classifier on OOD).}
A TF-IDF vectoriser (max $5{,}000$ features) over OOD user responses is fed into multinomial logistic regression (\texttt{sklearn} defaults, $\ell_2$, $\max\_\mathrm{iter}{=}500$) predicting the 8-action label $A_t$. The data is split 70/30 (chronological) and the gate reports test accuracy. Chance is $1/8 = 0.125$; achieved $0.303$ against threshold $r_{\mathrm{leak}} = 0.34$.

The threshold decomposes into three components, each with a distinct mechanistic origin:
\begin{itemize}[leftmargin=*,nosep]
  \item \textbf{Indirect floor ($0.234$).} The behaviour policy is $\pi_b = 0.7\,\pi_{\mathrm{struct}} + 0.3\,\pi_{\mathrm{explore}}$, where $\pi_{\mathrm{struct}}$ is a softmax ($\beta_\pi = 3.0$) over action utilities computed from oracle $Z_t$, and $\pi_{\mathrm{explore}}$ is uniform, except on ID-train, where it up-weights actions whose (action, latent-regime, time-gap) cell has fewer than $5$ transitions during generation. 
  The user response $Y_{t+1}$ is rendered from $Z_{t+1}$, which already reflects $A_t$, so text carries a structural cue to $A_t$ independent of any utterance-level leakage. The floor is the accuracy of predicting $A_t$ from oracle $Z_{t+1}$ on OOD (logistic regression, 70/30 split); the cue is inherent to rendering each response from the post-action state.
  \item \textbf{Direct component ($0.073$).} Agent utterances $U_t$ may be quoted or paraphrased in the user response $Y_{t+1}$, providing a direct text-level cue to $A_t$ beyond the indirect floor. This is the residual increment beyond the structural bound.
  \item \textbf{Margin ($0.033$).} Slack to absorb chronological-split sampling variation.
\end{itemize}
Achieved accuracy $0.303$ falls $0.037$ below threshold; subtracting the structural floor leaves $\leq 0.069$ attributable to direct utterance leakage, consistent with the rendering-pipeline design (action names never reach the generator; only paraphrased intents do, see Appendix~\ref{app:rendering}).

\paragraph{G6. Coverage.}
The benchmark is partitioned over $|\mathcal{A}| \times B_Z \times B_{\Delta t} = 8 \times 12 \times 3 = 288$ cells, where:
\begin{itemize}[leftmargin=*,nosep]
  \item $B_Z = 12$ latent regime bins. Bins 0--8 form a $3{\times}3$ grid over (\emph{arousal}, \emph{resistance}) at the \texttt{LIDConfig} thresholds for low/medium/high. Bins 9--11 are reserved for states near the backfire decision boundary $\lvert w_a z^{\mathrm{ar}} + w_r z^{\mathrm{res}} - b_{\mathrm{bf}} \rvert \leq h_{\mathrm{bd}}$, stratified by trust into low/medium/high. Bins 9--11 isolate the regime where the backfire gate (Eq.~\ref{eq:backfire}) is most behaviourally consequential and where coverage is most critical for evaluating counterfactual reasoning near the boundary.
  \item $B_{\Delta t} = 3$ time-gap bins (short / medium / long) at the \texttt{LIDConfig} thresholds.
\end{itemize}
Each ID-train transition is assigned to a single $(a, b_Z, b_{\Delta t})$ cell. A cell is declared \emph{in-support} if its expected count under the product of the empirical action / latent / time-gap marginals exceeds $3$; cells with smaller expected mass are structurally rare under the joint and excluded from the strict check. The gate reports the minimum count across in-support cells and requires $\geq 1$. Achieved: $288/288$ cells are in-support with minimum count $4$; no $(a, b_Z, b_{\Delta t})$ regime is unrepresented in training.

\paragraph{Signal probe (post-training).}
The six gates above are computable from text and metadata alone, without training a model. Recoverability of the latent signal is verified \emph{post-hoc} with a frozen-encoder probe, reported alongside the gates (signal recoverability is checked once after the rendering pipeline is finalised, not on every regeneration). 
Frozen RoBERTa-base (mean-pooled, 768-dim) embeds the dialogue history $H_t$, truncated to its first 128 and last 384 tokens as for Social-JEPA, and a Ridge probe ($\alpha$ swept over $\{0.1, 1, 10, 100\}$, best mean $R^2$ retained on ID-val at $\alpha = 100$) maps embeddings onto the six dynamic latent coordinates. Trained on ID-train and tuned on ID-val, the probe reaches $R^2 = 0.239$ on ID-val (per-coordinate range \emph{load} $0.102$ hardest, \emph{confusion} $0.327$ easiest) and $R^2 = 0.235$ on held-out ID-test (\emph{load} $0.074$ hardest, \emph{confusion} $0.366$ easiest), confirming the val-tuned $\alpha$ generalises.
A TF-IDF + Ridge probe on single user responses (max $10{,}000$ features, $\alpha$ swept over $\{1, 10, 100, 1000, 10000\}$, best $\alpha = 10$) achieves $R^2 = 0.112$ on ID-val, a $2.1\times$ gap. On single user responses, the frozen RoBERTa-base probe reaches $0.121$ (best $\alpha = 100$), close to TF-IDF. The gap therefore appears only when the probe reads the history.

\paragraph{Encoder-adaptation ceiling.}
End-to-end supervised fine-tuning of the encoder (full backbone $+$ linear head, MSE loss, lr $= 2{\times}10^{-5}$, 10 epochs, best epoch by ID-val loss $=1$; one run) reaches mean $R^2 = 0.242$ on ID-val, the split that selected the epoch, a $+1.0\%$ relative gain over the frozen baseline (per-coord: trust $0.254$, resistance $0.299$, arousal $0.174$, load $0.077$, confusion $0.330$, stress $0.315$). The narrow gap suggests that encoder capacity is not the binding constraint on the static encoding ceiling recoverable from the rendered text: fine-tuning the encoder adds little over the frozen-encoder probe ($0.239$), so further gains are more likely to come from elsewhere in the modelling pipeline (training objective, dynamics-model expressiveness).

\section{Evaluation Task Definitions}
\label{app:eval_tasks_formal}

\paragraph{T1: Multi-step latent prediction.}
A linear probe $g$ is trained on frozen encoder embeddings (ID-train) to predict $Z_t$ from $s_t$.
We apply $g$ to both encoder outputs $s_t$ and predicted embeddings $\hat{s}_{t+k}$ and report:
\begin{equation}
R^2_k = 1 - \frac{\E\big[\lVert g(\hat{s}_{t+k}) - Z_{t+k}\rVert^2\big]}{\Var(Z_{t+k})},
\label{eq:t1_metric}
\end{equation}
per coordinate and averaged.

\paragraph{T2: Counterfactual action effects.}
For each evaluation state $(Z_t, \Delta t_t)$, we compute the expected next state under each action $a \in \mathcal{A}$ via Monte Carlo averaging over the stochastic dynamics:
\begin{equation}
\bar{Z}_{t+1}(a) = \frac{1}{M}\sum_{m=1}^{M} T(Z_t, a, \Delta t_t; \varepsilon_m), \quad \varepsilon_m \sim \mathcal{N}(0, \Sigma(Z_t)).
\label{eq:t2_cf}
\end{equation}
Each model produces its counterfactual prediction $\hat{Z}_{t+1}(a) = g(\hat{s}_{t+1}(a))$ by rolling out one step per action and decoding through the shared probe.
Sign accuracy and rank correlation are stratified by distance to the backfire boundary: \emph{near} ($|u^\top Z_t - b| < 0.5$), \emph{moderate} ($[0.5, 1.5)$), and \emph{far} ($\geq 1.5$).

\paragraph{T3: Latent MPC planning.}
At each turn, choose actions by rolling out the learned dynamics for horizon $H_{\mathrm{mpc}}$ and maximizing predicted reward via CEM (cross-entropy method, 256 candidates, 5 iterations, elite fraction 0.1). Normalised improvement NI $= (\text{return} - \text{random}) / (\text{oracle} - \text{random})$ measures planning quality against random actions (floor) and oracle-state CEM (ceiling).

\section{Bottleneck Decomposition and T2 Details}
\label{app:per_coord}

Table~\ref{tab:bottleneck} provides the full bottleneck decomposition referenced in Section~\ref{sec:bottleneck}.

\paragraph{Internal probe readout.}
Internal probes are ridge regressions fit on last-layer hidden states of ID-train inputs, extracted in left-padded batches, and applied to rollout states extracted one sequence at a time.
In a left-padded batch, the readout index falls before the final token of every input shorter than the longest; one-at-a-time extraction reads the final token, the state the model generates from.
As for any fixed linear probe, each Internal value in Table~\ref{tab:bottleneck} is a lower bound on the dynamics signal linearly decodable from that state.
Each \emph{Signal lost in text} entry is therefore a lower bound on the share of that signal the text-decoded value does not recover.
With batched extraction on both sides and the same ridge penalties, $k{=}1$ internal $R^2$ is $0.156 \pm 0.003$ (GPT-2), $0.175 \pm 0.004$ (OPT-125M) and $0.153 \pm 0.003$ (OPT-350M), a single-step loss of 79\%, 75\% and 71\%.
This readout scores all 25 transitions of each episode; the rollout scores the first 24.
Text-decoded and Social-JEPA values do not depend on this readout.
Under either readout, each model's hidden states encode more dynamics signal than its text conveys; under the rollout readout, the only one measured beyond $k{=}1$, the signal lost in text grows with the horizon for every model.

\begin{table}[h]
\centering
\caption{\textbf{Generative bottleneck decomposition: ID-test multi-step $R^2$ (5-seed mean $\pm$ std).}
Internal rows probe hidden states directly, bypassing text generation (same autoregressive compute---diagnostic only, not deployable).
All three generative models learn dynamics internally but lose substantial signal through text rendering.}
\label{tab:bottleneck}
\footnotesize
\setlength{\tabcolsep}{3.5pt}
\begin{tabular}{llrrrrr}
\toprule
& \textbf{Method} & $k{=}1$ & $k{=}2$ & $k{=}3$ & $k{=}4$ & $k{=}5$ \\
\midrule
& Social-JEPA ($\alpha{=}100$)
  & \textbf{+.128}${\scriptstyle\pm.004}$ & \textbf{+.106}${\scriptstyle\pm.003}$
  & \textbf{+.086}${\scriptstyle\pm.002}$ & \textbf{+.068}${\scriptstyle\pm.002}$
  & \textbf{+.053}${\scriptstyle\pm.002}$ \\
\midrule
\multirow{3}{*}{\rotatebox{90}{\scriptsize GPT-2}}
& Internal (hidden states)
  & $+$.074${\scriptstyle\pm.015}$ & $+$.066${\scriptstyle\pm.011}$
  & $+$.058${\scriptstyle\pm.010}$ & $+$.051${\scriptstyle\pm.010}$
  & $+$.045${\scriptstyle\pm.010}$ \\
& Text-decode
  & $+$.033${\scriptstyle\pm.006}$ & $+$.022${\scriptstyle\pm.003}$
  & $+$.008${\scriptstyle\pm.004}$ & $+$.000${\scriptstyle\pm.005}$
  & $-$.009${\scriptstyle\pm.004}$ \\
& \emph{Signal lost in text}
  & \emph{56\%} & \emph{67\%} & \emph{86\%} & \emph{100\%} & --- \\
\midrule
\multirow{3}{*}[2pt]{\rotatebox{90}{\scriptsize OPT-125M}}
& Internal (hidden states)
  & $+$.055${\scriptstyle\pm.013}$ & $+$.058${\scriptstyle\pm.012}$
  & $+$.058${\scriptstyle\pm.009}$ & $+$.058${\scriptstyle\pm.007}$
  & $+$.056${\scriptstyle\pm.007}$ \\
& Text-decode
  & $+$.044${\scriptstyle\pm.006}$ & $+$.033${\scriptstyle\pm.004}$
  & $+$.024${\scriptstyle\pm.002}$ & $+$.015${\scriptstyle\pm.005}$
  & $+$.006${\scriptstyle\pm.003}$ \\
& \emph{Signal lost in text}
  & \emph{20\%} & \emph{43\%} & \emph{58\%} & \emph{74\%} & \emph{89\%} \\
\midrule
\multirow{3}{*}[2pt]{\rotatebox{90}{\scriptsize OPT-350M}}
& Internal (hidden states)
  & $+$.066${\scriptstyle\pm.010}$ & $+$.049${\scriptstyle\pm.016}$
  & $+$.041${\scriptstyle\pm.013}$ & $+$.035${\scriptstyle\pm.013}$
  & $+$.029${\scriptstyle\pm.013}$ \\
& Text-decode
  & $+$.045${\scriptstyle\pm.004}$ & $+$.030${\scriptstyle\pm.004}$
  & $+$.022${\scriptstyle\pm.006}$ & $+$.013${\scriptstyle\pm.005}$
  & $+$.003${\scriptstyle\pm.005}$ \\
& \emph{Signal lost in text}
  & \emph{32\%} & \emph{39\%} & \emph{47\%} & \emph{62\%} & \emph{91\%} \\
\bottomrule
\end{tabular}
\end{table}

\begin{table}[h]
\centering
\caption{\textbf{T2: Counterfactual action-effect prediction (ID-test).}
5-seed mean $\pm$ std unless noted. Bold = best text-based method per column.
Sign accuracy = correctly predicted effect directions; rank $\rho$ = Spearman correlation of action rankings.
Near/moderate/far = distance to backfire boundary.
Same probe $\alpha$ as Table~\ref{tab:t1_main}.}
\label{tab:t2}
\footnotesize
\setlength{\tabcolsep}{3.5pt}
\begin{tabular}{lrrrrr}
\toprule
\textbf{Method} & \textbf{Sign Acc} & \textbf{Rank $\rho$} & \textbf{Near} & \textbf{Moderate} & \textbf{Far} \\
\midrule
\multicolumn{6}{l}{\emph{Representation-predictive (latent-space rollout)}} \\
Social-JEPA
  & .607${\scriptstyle\pm.001}$ & .330${\scriptstyle\pm.098}$ & .633${\scriptstyle\pm.002}$ & .621${\scriptstyle\pm.004}$ & .599${\scriptstyle\pm.001}$ \\
Finetuned-Rep
  & .598${\scriptstyle\pm.005}$ & \textbf{.411}${\scriptstyle\pm.212}$ & .627${\scriptstyle\pm.006}$ & .611${\scriptstyle\pm.009}$ & .591${\scriptstyle\pm.004}$ \\
\midrule
\multicolumn{6}{l}{\emph{Generative (text-space rollout)}} \\
GenWM OPT-125M
  & \textbf{.611}${\scriptstyle\pm.001}$ & .027${\scriptstyle\pm.035}$ & \textbf{.642}${\scriptstyle\pm.002}$ & \textbf{.625}${\scriptstyle\pm.002}$ & .602${\scriptstyle\pm.001}$ \\
GenWM GPT-2
  & .608${\scriptstyle\pm.001}$ & $-$.014${\scriptstyle\pm.025}$ & .640${\scriptstyle\pm.001}$ & .622${\scriptstyle\pm.001}$ & .599${\scriptstyle\pm.001}$ \\
GenWM OPT-350M
  & .611${\scriptstyle\pm.001}$ & .011${\scriptstyle\pm.023}$ & .641${\scriptstyle\pm.002}$ & .623${\scriptstyle\pm.002}$ & \textbf{.602}${\scriptstyle\pm.001}$ \\
\midrule
\multicolumn{6}{l}{\emph{Reconstruction (observation-space training objective)}} \\
ReconWM
  & .552${\scriptstyle\pm.024}$ & $-$.058${\scriptstyle\pm.248}$ & .536${\scriptstyle\pm.052}$ & .523${\scriptstyle\pm.050}$ & .563${\scriptstyle\pm.013}$ \\
\midrule
\multicolumn{6}{l}{\emph{Controls and Diagnostic Baselines$^\ddagger$}} \\
\rowcolor{black!5}
OracleEnc+Dyn (oracle)  & .778 & .961 & .904 & .895 & .721 \\
\rowcolor{black!5}
ActionOnly (oracle)     & .628 & .471 & .661 & .642 & .619 \\
\rowcolor{black!5}
Claude Sonnet 4$^\dagger$ & .595 & .505 & .635 & .605 & .586 \\
\rowcolor{black!5}
MeanReversion (oracle)  & .593 & $\sim$0 & .609 & .595 & .590 \\
\rowcolor{black!5}
Marginal-sign           & .524 & --- & --- & --- & --- \\
\bottomrule
\end{tabular}

\smallskip
{\scriptsize $^\dagger$Zero-shot, $n{=}1{,}000$ subsample.
$^\ddagger$Single run.
Marginal-sign: predicts an increase everywhere, the most common direction overall (entries with zero oracle effect excluded). Predicting the most common direction per action--coordinate pair instead scores $0.748$ over all entries, as every other row is scored.\par}
\end{table}

\paragraph{T2 sensitivity to probe $\alpha$.}
Table~\ref{tab:t2_alpha} shows T2 metrics across all probe regularization values.
Sign accuracy is nearly $\alpha$-invariant for Social-JEPA ($0.598$--$0.607$, a $0.008$ range across five orders of magnitude) and Finetuned-Rep ($0.594$--$0.601$), confirming that directional action-effect predictions are robust to probe choice.
Rank correlation is more sensitive: Social-JEPA improves from $+0.202$ ($\alpha{=}1$) to $+0.411$ ($\alpha{=}1000$), suggesting that action \emph{magnitude} ranking benefits from the same spectral filtering that improves multi-step rollout stability.
ReconWM's sign accuracy ($0.535$--$0.552$) barely exceeds marginal-sign ($0.524$) at any $\alpha$, confirming that the reconstruction objective fails at action discrimination regardless of probe choice.

\begin{table}[h]
\centering
\caption{\textbf{T2 sensitivity to probe $\alpha$} (5-seed mean $\pm$ std, ID-test).
Sign accuracy is nearly $\alpha$-invariant; rank correlation is sensitive.}
\label{tab:t2_alpha}
\footnotesize
\setlength{\tabcolsep}{3pt}
\begin{tabular}{l rr rr rr}
\toprule
& \multicolumn{2}{c}{\textbf{Social-JEPA}} & \multicolumn{2}{c}{\textbf{Finetuned-Rep}} & \multicolumn{2}{c}{\textbf{ReconWM}} \\
\cmidrule(lr){2-3} \cmidrule(lr){4-5} \cmidrule(lr){6-7}
$\alpha$ & Sign & Rank $\rho$ & Sign & Rank $\rho$ & Sign & Rank $\rho$ \\
\midrule
1      & .598${\scriptstyle\pm.004}$ & $+$.202${\scriptstyle\pm.112}$ & .598${\scriptstyle\pm.004}$ & $+$.164${\scriptstyle\pm.283}$ & .535${\scriptstyle\pm.010}$ & $+$.066${\scriptstyle\pm.154}$ \\
10     & .603${\scriptstyle\pm.005}$ & $+$.236${\scriptstyle\pm.092}$ & .598${\scriptstyle\pm.004}$ & $+$.204${\scriptstyle\pm.306}$ & .544${\scriptstyle\pm.010}$ & $+$.038${\scriptstyle\pm.172}$ \\
100    & .607${\scriptstyle\pm.001}$ & $+$.330${\scriptstyle\pm.098}$ & .598${\scriptstyle\pm.005}$ & $+$.411${\scriptstyle\pm.212}$ & .552${\scriptstyle\pm.024}$ & $-$.058${\scriptstyle\pm.248}$ \\
1000   & .606${\scriptstyle\pm.001}$ & $+$.411${\scriptstyle\pm.163}$ & .601${\scriptstyle\pm.004}$ & $+$.561${\scriptstyle\pm.127}$ & .544${\scriptstyle\pm.015}$ & $-$.008${\scriptstyle\pm.227}$ \\
10000  & .603${\scriptstyle\pm.001}$ & $+$.395${\scriptstyle\pm.117}$ & .599${\scriptstyle\pm.001}$ & $+$.516${\scriptstyle\pm.155}$ & .543${\scriptstyle\pm.004}$ & $+$.170${\scriptstyle\pm.184}$ \\
100000 & .598${\scriptstyle\pm.001}$ & $+$.391${\scriptstyle\pm.058}$ & .594${\scriptstyle\pm.001}$ & $+$.458${\scriptstyle\pm.135}$ & .552${\scriptstyle\pm.001}$ & $+$.262${\scriptstyle\pm.141}$ \\
\bottomrule
\end{tabular}
\end{table}

\section{Per-Coordinate and Per-Domain Decomposition}
\label{app:decomposition}

Tables~\ref{tab:per_coord_all}--\ref{tab:per_domain_all} decompose the aggregate results from Table~\ref{tab:t1_main} along two axes: the six latent coordinates and the five interaction domains.
All trained methods use 5-seed mean $\pm$ std.
Representation-predictive and reconstruction methods at $\alpha{=}100$; generative at $\alpha{=}10{,}000$.

\paragraph{Per-coordinate results.}
Table~\ref{tab:per_coord_all} reports encoding $R^2$, $k{=}1$, and $k{=}5$ per coordinate for all trained methods.
Confusion and resistance are the most decodable coordinates across all methods; load is hardest.
ReconWM achieves the highest encoding $R^2$ on every coordinate---its reconstruction objective is optimized for surface fidelity---yet this advantage does not transfer to dynamics: it is catastrophically negative on every coordinate at both $k{=}1$ and $k{=}5$.
Social-JEPA is positive on all six coordinates through $k{=}5$; Finetuned-Rep goes negative on arousal ($-0.044$), confusion ($-0.059$), and stress ($-0.022$) by $k{=}5$, confirming that multi-step training is needed for rollout stability.
At $k{=}5$, trust ($+0.107$) overtakes confusion ($+0.062$) for Social-JEPA---trust is a slow-decay coordinate ($\lambda{=}0.02$), so its predictability persists at longer horizons.

\begin{table}[h]
\centering
\caption{\textbf{Per-coordinate cross-method comparison (ID-test).}
Top: encoding $R^2$. Middle: multi-step $R^2$ at $k{=}1$. Bottom: multi-step $R^2$ at $k{=}5$.
$\alpha{=}100$ for representation-predictive/reconstruction; $\alpha{=}10{,}000$ for generative. 5-seed mean $\pm$ std.}
\label{tab:per_coord_all}
\footnotesize
\setlength{\tabcolsep}{3pt}
\begin{tabular}{lrrrrrr}
\toprule
\textbf{Coordinate} & \textbf{Social-JEPA} & \textbf{Finetuned-Rep} & \textbf{ReconWM} & \textbf{GPT-2} & \textbf{OPT-125M} & \textbf{OPT-350M} \\
\midrule
\multicolumn{7}{l}{\emph{Encoding $R^2$}} \\
Trust      & $.201{\scriptstyle\pm.001}$ & $.205{\scriptstyle\pm.011}$ & $.220{\scriptstyle\pm.010}$ & $.080{\scriptstyle\pm.004}$ & $.073{\scriptstyle\pm.003}$ & $.079{\scriptstyle\pm.003}$ \\
Resistance & $.226{\scriptstyle\pm.004}$ & $.232{\scriptstyle\pm.008}$ & $.242{\scriptstyle\pm.009}$ & $.075{\scriptstyle\pm.007}$ & $.059{\scriptstyle\pm.005}$ & $.063{\scriptstyle\pm.003}$ \\
Arousal    & $.111{\scriptstyle\pm.006}$ & $.112{\scriptstyle\pm.004}$ & $.118{\scriptstyle\pm.008}$ & $.024{\scriptstyle\pm.004}$ & $.015{\scriptstyle\pm.002}$ & $.018{\scriptstyle\pm.003}$ \\
Load       & $.033{\scriptstyle\pm.003}$ & $.034{\scriptstyle\pm.004}$ & $.040{\scriptstyle\pm.007}$ & $.006{\scriptstyle\pm.002}$ & $.005{\scriptstyle\pm.002}$ & $.007{\scriptstyle\pm.002}$ \\
Confusion  & $.339{\scriptstyle\pm.001}$ & $.343{\scriptstyle\pm.003}$ & $.342{\scriptstyle\pm.005}$ & $.111{\scriptstyle\pm.007}$ & $.067{\scriptstyle\pm.007}$ & $.074{\scriptstyle\pm.005}$ \\
Stress     & $.203{\scriptstyle\pm.004}$ & $.205{\scriptstyle\pm.006}$ & $.216{\scriptstyle\pm.009}$ & $.051{\scriptstyle\pm.006}$ & $.032{\scriptstyle\pm.005}$ & $.038{\scriptstyle\pm.004}$ \\
Mean       & $.185{\scriptstyle\pm.002}$ & $.188{\scriptstyle\pm.005}$ & $.196{\scriptstyle\pm.008}$ & $.058{\scriptstyle\pm.004}$ & $.042{\scriptstyle\pm.003}$ & $.046{\scriptstyle\pm.002}$ \\
\midrule
\multicolumn{7}{l}{\emph{Multi-step $R^2$ at $k{=}1$}} \\
Trust      & $+$.152${\scriptstyle\pm.004}$ & $+$.139${\scriptstyle\pm.024}$ & $-$.757${\scriptstyle\pm.617}$ & $+$.070${\scriptstyle\pm.006}$ & $+$.086${\scriptstyle\pm.003}$ & $+$.081${\scriptstyle\pm.005}$ \\
Resistance & $+$.157${\scriptstyle\pm.007}$ & $+$.159${\scriptstyle\pm.012}$ & $-$.792${\scriptstyle\pm.607}$ & $+$.047${\scriptstyle\pm.006}$ & $+$.064${\scriptstyle\pm.006}$ & $+$.065${\scriptstyle\pm.003}$ \\
Arousal    & $+$.070${\scriptstyle\pm.005}$ & $+$.053${\scriptstyle\pm.016}$ & $-$.408${\scriptstyle\pm.352}$ & $+$.003${\scriptstyle\pm.004}$ & $+$.013${\scriptstyle\pm.006}$ & $+$.014${\scriptstyle\pm.004}$ \\
Load       & $+$.016${\scriptstyle\pm.005}$ & $+$.012${\scriptstyle\pm.010}$ & $-$.518${\scriptstyle\pm.340}$ & $-$.003${\scriptstyle\pm.003}$ & $+$.012${\scriptstyle\pm.005}$ & $+$.004${\scriptstyle\pm.004}$ \\
Confusion  & $+$.249${\scriptstyle\pm.004}$ & $+$.234${\scriptstyle\pm.021}$ & $-$.733${\scriptstyle\pm.425}$ & $+$.056${\scriptstyle\pm.018}$ & $+$.059${\scriptstyle\pm.014}$ & $+$.069${\scriptstyle\pm.020}$ \\
Stress     & $+$.123${\scriptstyle\pm.005}$ & $+$.129${\scriptstyle\pm.013}$ & $-$.432${\scriptstyle\pm.324}$ & $+$.023${\scriptstyle\pm.006}$ & $+$.029${\scriptstyle\pm.009}$ & $+$.033${\scriptstyle\pm.004}$ \\
Mean       & $+$.128${\scriptstyle\pm.004}$ & $+$.121${\scriptstyle\pm.014}$ & $-$.607${\scriptstyle\pm.343}$ & $+$.033${\scriptstyle\pm.006}$ & $+$.044${\scriptstyle\pm.006}$ & $+$.045${\scriptstyle\pm.004}$ \\
\midrule
\multicolumn{7}{l}{\emph{Multi-step $R^2$ at $k{=}5$}} \\
Trust      & $+$.107${\scriptstyle\pm.003}$ & $+$.044${\scriptstyle\pm.045}$ & $-$.813${\scriptstyle\pm.725}$ & $+$.041${\scriptstyle\pm.005}$ & $+$.055${\scriptstyle\pm.004}$ & $+$.047${\scriptstyle\pm.008}$ \\
Resistance & $+$.082${\scriptstyle\pm.003}$ & $+$.022${\scriptstyle\pm.046}$ & $-$1.10${\scriptstyle\pm.846}$ & $+$.011${\scriptstyle\pm.005}$ & $+$.027${\scriptstyle\pm.004}$ & $+$.019${\scriptstyle\pm.010}$ \\
Arousal    & $+$.018${\scriptstyle\pm.003}$ & $-$.044${\scriptstyle\pm.044}$ & $-$.579${\scriptstyle\pm.407}$ & $-$.018${\scriptstyle\pm.005}$ & $-$.007${\scriptstyle\pm.004}$ & $-$.011${\scriptstyle\pm.002}$ \\
Load       & $+$.022${\scriptstyle\pm.003}$ & $-$.007${\scriptstyle\pm.013}$ & $-$.497${\scriptstyle\pm.374}$ & $-$.009${\scriptstyle\pm.003}$ & $+$.005${\scriptstyle\pm.005}$ & $-$.002${\scriptstyle\pm.004}$ \\
Confusion  & $+$.062${\scriptstyle\pm.003}$ & $-$.059${\scriptstyle\pm.062}$ & $-$2.16${\scriptstyle\pm1.48}$ & $-$.056${\scriptstyle\pm.008}$ & $-$.039${\scriptstyle\pm.012}$ & $-$.026${\scriptstyle\pm.008}$ \\
Stress     & $+$.028${\scriptstyle\pm.004}$ & $-$.022${\scriptstyle\pm.070}$ & $-$.691${\scriptstyle\pm.479}$ & $-$.021${\scriptstyle\pm.006}$ & $-$.005${\scriptstyle\pm.003}$ & $-$.011${\scriptstyle\pm.008}$ \\
Mean       & $+$.053${\scriptstyle\pm.002}$ & $-$.011${\scriptstyle\pm.045}$ & $-$.973${\scriptstyle\pm.513}$ & $-$.009${\scriptstyle\pm.004}$ & $+$.006${\scriptstyle\pm.003}$ & $+$.003${\scriptstyle\pm.005}$ \\
\bottomrule
\end{tabular}
\end{table}

\paragraph{Per-domain results.}
Table~\ref{tab:per_domain_all} reports encoding $R^2$ and multi-step $R^2$ at $k{=}1$ and $k{=}5$ per domain (mean coordinate).
Domains span a cooperative--adversarial spectrum: Tutoring (highest encoding $R^2$) has the richest text signal, while Persuasion operates near the backfire boundary where text carries less state information.
The domain ranking is consistent across paradigms: all methods find Tutoring easiest and Persuasion hardest, confirming the gradient reflects task structure rather than method artifacts.
All three generative models go negative on Persuasion at $k{=}1$ ($-0.058$ GPT-2, $-0.052$ OPT-125M, $-0.061$ OPT-350M) and on \emph{all} five domains by $k{=}5$.
At $k{=}5$, Social-JEPA retains positive signal on 4/5 domains; only MedTriage goes negative ($-0.025$), consistent with its high-stress, rapid-transition dynamics.
CareerMentoring ($+0.043$) is the most robust---its slow-evolving cooperative dynamics are easiest to predict over long horizons.

\begin{table}[h]
\centering
\caption{\textbf{Per-domain cross-method comparison (ID-test, mean coordinate).}
Top: encoding $R^2$. Middle: multi-step $R^2$ at $k{=}1$. Bottom: multi-step $R^2$ at $k{=}5$.
$\alpha{=}100$ for representation-predictive/reconstruction; $\alpha{=}10{,}000$ for generative. 5-seed mean $\pm$ std.}
\label{tab:per_domain_all}
\footnotesize
\setlength{\tabcolsep}{3pt}
\begin{tabular}{lrrrrrr}
\toprule
\textbf{Domain} & \textbf{Social-JEPA} & \textbf{Finetuned-Rep} & \textbf{ReconWM} & \textbf{GPT-2} & \textbf{OPT-125M} & \textbf{OPT-350M} \\
\midrule
\multicolumn{7}{l}{\emph{Encoding $R^2$}} \\
Tutoring         & $.216{\scriptstyle\pm.003}$ & $.214{\scriptstyle\pm.008}$ & $.218{\scriptstyle\pm.007}$ & $.053{\scriptstyle\pm.009}$ & $.025{\scriptstyle\pm.008}$ & $.040{\scriptstyle\pm.009}$ \\
MedTriage        & $.167{\scriptstyle\pm.008}$ & $.161{\scriptstyle\pm.006}$ & $.180{\scriptstyle\pm.010}$ & $.023{\scriptstyle\pm.005}$ & $.003{\scriptstyle\pm.006}$ & $.011{\scriptstyle\pm.009}$ \\
CustomerService  & $.139{\scriptstyle\pm.008}$ & $.139{\scriptstyle\pm.007}$ & $.150{\scriptstyle\pm.011}$ & $.034{\scriptstyle\pm.008}$ & $.020{\scriptstyle\pm.008}$ & $.029{\scriptstyle\pm.006}$ \\
CareerMentoring  & $.134{\scriptstyle\pm.008}$ & $.149{\scriptstyle\pm.010}$ & $.148{\scriptstyle\pm.011}$ & $.032{\scriptstyle\pm.008}$ & $.012{\scriptstyle\pm.004}$ & $.014{\scriptstyle\pm.005}$ \\
Persuasion       & $.091{\scriptstyle\pm.006}$ & $.099{\scriptstyle\pm.011}$ & $.108{\scriptstyle\pm.012}$ & $-$.035${\scriptstyle\pm.008}$ & $-$.042${\scriptstyle\pm.005}$ & $-$.040${\scriptstyle\pm.005}$ \\
\midrule
\multicolumn{7}{l}{\emph{Multi-step $R^2$ at $k{=}1$}} \\
Tutoring         & $+$.145${\scriptstyle\pm.010}$ & $+$.125${\scriptstyle\pm.040}$ & $-$1.39${\scriptstyle\pm1.23}$ & $+$.028${\scriptstyle\pm.007}$ & $+$.037${\scriptstyle\pm.009}$ & $+$.044${\scriptstyle\pm.008}$ \\
MedTriage        & $+$.083${\scriptstyle\pm.014}$ & $+$.084${\scriptstyle\pm.030}$ & $-$.470${\scriptstyle\pm.168}$ & $+$.002${\scriptstyle\pm.011}$ & $+$.020${\scriptstyle\pm.006}$ & $+$.025${\scriptstyle\pm.009}$ \\
CustomerService  & $+$.088${\scriptstyle\pm.009}$ & $+$.057${\scriptstyle\pm.021}$ & $-$.619${\scriptstyle\pm.233}$ & $+$.003${\scriptstyle\pm.005}$ & $+$.030${\scriptstyle\pm.005}$ & $+$.035${\scriptstyle\pm.004}$ \\
CareerMentoring  & $+$.081${\scriptstyle\pm.006}$ & $+$.093${\scriptstyle\pm.023}$ & $-$.514${\scriptstyle\pm.389}$ & $+$.007${\scriptstyle\pm.007}$ & $+$.005${\scriptstyle\pm.010}$ & $+$.009${\scriptstyle\pm.010}$ \\
Persuasion       & $+$.045${\scriptstyle\pm.009}$ & $+$.036${\scriptstyle\pm.016}$ & $-$.929${\scriptstyle\pm.675}$ & $-$.058${\scriptstyle\pm.013}$ & $-$.052${\scriptstyle\pm.007}$ & $-$.061${\scriptstyle\pm.007}$ \\
\midrule
\multicolumn{7}{l}{\emph{Multi-step $R^2$ at $k{=}5$}} \\
Tutoring         & $+$.023${\scriptstyle\pm.013}$ & $-$.157${\scriptstyle\pm.193}$ & $-$2.43${\scriptstyle\pm1.91}$ & $-$.067${\scriptstyle\pm.017}$ & $-$.040${\scriptstyle\pm.014}$ & $-$.034${\scriptstyle\pm.007}$ \\
MedTriage        & $-$.025${\scriptstyle\pm.011}$ & $-$.040${\scriptstyle\pm.056}$ & $-$.658${\scriptstyle\pm.362}$ & $-$.058${\scriptstyle\pm.006}$ & $-$.039${\scriptstyle\pm.007}$ & $-$.037${\scriptstyle\pm.004}$ \\
CustomerService  & $+$.008${\scriptstyle\pm.004}$ & $-$.126${\scriptstyle\pm.059}$ & $-$1.57${\scriptstyle\pm.678}$ & $-$.069${\scriptstyle\pm.012}$ & $-$.038${\scriptstyle\pm.011}$ & $-$.040${\scriptstyle\pm.007}$ \\
CareerMentoring  & $+$.043${\scriptstyle\pm.009}$ & $-$.015${\scriptstyle\pm.080}$ & $-$1.01${\scriptstyle\pm.626}$ & $-$.036${\scriptstyle\pm.004}$ & $-$.035${\scriptstyle\pm.005}$ & $-$.030${\scriptstyle\pm.002}$ \\
Persuasion       & $+$.013${\scriptstyle\pm.008}$ & $-$.052${\scriptstyle\pm.034}$ & $-$1.21${\scriptstyle\pm.840}$ & $-$.076${\scriptstyle\pm.010}$ & $-$.062${\scriptstyle\pm.003}$ & $-$.082${\scriptstyle\pm.014}$ \\
\bottomrule
\end{tabular}
\end{table}

\section{Regularization as Subspace Selection}
\label{app:alpha}

\begin{figure}[h]
\centering
\includegraphics[width=0.55\linewidth]{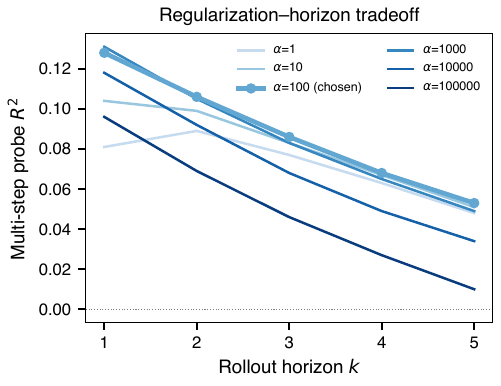}
\caption{\textbf{Probe regularization sweep.}
Each line shows multi-step $R^2$ for one probe $\alpha$, using the Social-JEPA checkpoint selected for that $\alpha$ (5-seed mean, ID-test).
$\alpha{=}100$ (bold, with markers) is optimal at $k{=}2$ through $k{=}5$.
All alphas remain positive through $k{=}5$.}
\label{fig:alpha_tradeoff}
\end{figure}

Table~\ref{tab:alpha_tradeoff} reports the full Ridge regularization $\alpha$ sweep for Social-JEPA and all three GenWM variants (5-seed mean, ID-test).
For Social-JEPA, all alphas from $1$ to $10^5$ produce positive multi-step $R^2$ through $k{=}5$, and $\alpha{=}100$ is optimal at $k{=}2$ through $k{=}5$, making it the strongest overall choice (Figure~\ref{fig:alpha_tradeoff}).
A single training run per seed keeps one Social-JEPA checkpoint per $\alpha$, the epoch with the best ID-val $k{=}1$ $R^2$ at that $\alpha$; the probe is fit on ID-train.
The $\alpha$ marked for each family in Table~\ref{tab:alpha_tradeoff} is read from this ID-test sweep; since Social-JEPA exceeds every GenWM variant at every $\alpha$ and horizon, the Social-JEPA--GenWM ordering does not depend on that choice.

\begin{table}[h]
\centering
\caption{\textbf{Probe $\alpha$ sweep for all trained methods} (5-seed mean, ID-test).
The selected $\alpha$ per family (used in the main results) is highlighted in bold; best per column within each block is also bolded.
Social-JEPA at any $\alpha$ exceeds every GenWM variant at every $\alpha$ at every horizon (smallest gap $+0.003$ at $k{=}5$, between Social-JEPA $\alpha{=}10^5$ and GenWM OPT-125M $\alpha{=}10^5$).}
\label{tab:alpha_tradeoff}
\small
\begin{tabular}{lrrrrrr}
\toprule
$\alpha$ & \textbf{Enc.\,$R^2$} & $k{=}1$ & $k{=}2$ & $k{=}3$ & $k{=}4$ & $k{=}5$ \\
\midrule
\multicolumn{7}{l}{\emph{Social-JEPA} (selected $\alpha{=}100$: best at $k{=}2$--$5$; $\alpha{=}1{,}000$ marginally better at $k{=}1$)} \\
1      & 0.188 & $+$0.081 & $+$0.089 & $+$0.077 & $+$0.063 & $+$0.048 \\
10     & \textbf{0.189} & $+$0.104 & $+$0.099 & $+$0.083 & $+$0.067 & $+$0.051 \\
\textbf{100} & 0.185 & $+$0.128 & $+$\textbf{0.106} & $+$\textbf{0.086} & $+$\textbf{0.068} & $+$\textbf{0.053} \\
1{,}000   & 0.174 & $+$\textbf{0.131} & $+$0.105 & $+$0.083 & $+$0.065 & $+$0.049 \\
10{,}000  & 0.152 & $+$0.118 & $+$0.092 & $+$0.068 & $+$0.049 & $+$0.034 \\
100{,}000 & 0.129 & $+$0.096 & $+$0.069 & $+$0.046 & $+$0.027 & $+$0.010 \\
\midrule
\multicolumn{7}{l}{\emph{GenWM GPT-2 (124M)} (selected $\alpha{=}10{,}000$: best at $k{=}1$)} \\
1      & 0.054 & $+$0.017 & $+$0.001 & $-$0.016 & $-$0.023 & $-$0.031 \\
10     & 0.055 & $+$0.018 & $+$0.002 & $-$0.015 & $-$0.023 & $-$0.031 \\
100    & 0.057 & $+$0.021 & $+$0.005 & $-$0.011 & $-$0.019 & $-$0.027 \\
1{,}000   & \textbf{0.060} & $+$0.028 & $+$0.015 & $-$0.002 & $-$0.009 & $-$0.018 \\
\textbf{10{,}000}  & 0.058 & $+$\textbf{0.033} & $+$\textbf{0.022} & $+$0.008 & $+$0.000 & $-$0.009 \\
100{,}000 & 0.046 & $+$0.031 & $+$\textbf{0.022} & $+$\textbf{0.011} & $+$\textbf{0.003} & \textbf{$-$0.007} \\
\midrule
\multicolumn{7}{l}{\emph{GenWM OPT-125M} (selected $\alpha{=}10{,}000$: best at $k{=}1$)} \\
1      & 0.033 & $+$0.032 & $+$0.016 & $+$0.004 & $-$0.006 & $-$0.017 \\
10     & 0.033 & $+$0.032 & $+$0.017 & $+$0.004 & $-$0.006 & $-$0.016 \\
100    & 0.036 & $+$0.035 & $+$0.020 & $+$0.008 & $-$0.002 & $-$0.013 \\
1{,}000   & 0.041 & $+$0.041 & $+$0.028 & $+$0.017 & $+$0.007 & $-$0.003 \\
\textbf{10{,}000}  & \textbf{0.042} & $+$\textbf{0.044} & $+$\textbf{0.033} & $+$\textbf{0.024} & $+$\textbf{0.015} & $+$0.006 \\
100{,}000 & 0.035 & $+$0.038 & $+$0.031 & $+$\textbf{0.024} & $+$\textbf{0.015} & $+$\textbf{0.007} \\
\midrule
\multicolumn{7}{l}{\emph{GenWM OPT-350M} (selected $\alpha{=}10{,}000$: best at $k{=}1$)} \\
1      & 0.039 & $+$0.033 & $+$0.015 & $+$0.001 & $-$0.010 & $-$0.021 \\
10     & 0.040 & $+$0.034 & $+$0.015 & $+$0.002 & $-$0.009 & $-$0.020 \\
100    & 0.042 & $+$0.036 & $+$0.018 & $+$0.005 & $-$0.005 & $-$0.017 \\
1{,}000   & \textbf{0.046} & $+$0.043 & $+$0.025 & $+$0.014 & $+$0.005 & $-$0.007 \\
\textbf{10{,}000}  & \textbf{0.046} & $+$\textbf{0.045} & $+$\textbf{0.030} & $+$0.022 & $+$0.013 & $+$0.003 \\
100{,}000 & 0.039 & $+$0.038 & $+$0.029 & $+$\textbf{0.023} & $+$\textbf{0.016} & $+$\textbf{0.006} \\
\bottomrule
\end{tabular}
\end{table}

The sweep reveals structured behaviour.
Encoding fidelity decreases monotonically with $\alpha > 1$ ($0.189 \to 0.129$): higher regularization discards information.
Multi-step $R^2$ is non-monotonic, peaking at $\alpha{=}100$: too-low $\alpha$ allows the probe to exploit representation directions that carry signal at $k{=}0$ but are distorted by the predictor at $k \geq 1$; too-high $\alpha$ restricts the probe so severely that it cannot read out enough signal at any horizon.

The predictor $P_\theta$ is a discrete dynamical system in the $d_s$-dimensional latent space.
Not all directions are equally stable under iterated application.
Ridge regularization acts as a spectral filter: $\alpha{=}100$ selects the subspace that is both signal-rich and predictor-stable.
This structured response to regularization is a \emph{property of the learned representation}---a random or collapsed representation would not exhibit it.
It also means a single trained checkpoint produces a family of operating points by varying $\alpha$, with no retraining required.

\paragraph{GenWM probe $\alpha$.}
The lower three blocks of Table~\ref{tab:alpha_tradeoff} report the same six-point sweep for all three GenWM variants.
$\alpha{=}10{,}000$ is optimal at $k{=}1$ for every variant ($\alpha{=}10^5$ is marginally better at $k{\geq}3$ for every variant, within $0.005$ at every horizon); we use $\alpha{=}10{,}000$ for text-decoded GenWM results on LID-Bench except the OOD shift rows (Table~\ref{tab:ood}), and Appendix~\ref{app:stats} gives the $\alpha$ for internal probes.
Two structural differences from Social-JEPA's sweep stand out.
First, the GenWM curve is nearly flat---a $\le 0.016$ $k{=}1$ $R^2$ swing across five orders of magnitude in $\alpha$ for every variant (GPT-2: $+0.017 \to +0.033$ from $\alpha{=}1$ to $\alpha{=}10^4$), versus $0.050$ for Social-JEPA ($+0.081 \to +0.131$): the predictor-induced spectral structure that gives Social-JEPA its $\alpha{=}100$ peak is absent.
Second, even GenWM's strongest cell across all variants and all $\alpha$ (OPT-350M, $\alpha{=}10{,}000$, $k{=}1{=}{+}0.045$) is below Social-JEPA at \emph{any} $\alpha$ at $k{=}1$ (Social-JEPA range $+0.081$ to $+0.131$); dominance is universal across $\alpha$, model scale, and rollout horizon (verified at every $k$ in Table~\ref{tab:alpha_tradeoff}).
The choice between $\alpha{=}100$ (Social-JEPA) and $\alpha{=}10{,}000$ (GenWM) is therefore irrelevant to the headline gap.

\paragraph{Embedding cosine similarity over rollout.}
Table~\ref{tab:cosine} reports cosine similarity between predicted and encoder embeddings across all methods and rollout horizons.

\begin{table}[h]
\centering
\caption{\textbf{Cosine similarity: predicted vs encoder embedding} (5-seed mean $\pm$ std, ID-test).
High cosine = predictions stay on the encoder manifold.}
\label{tab:cosine}
\footnotesize
\setlength{\tabcolsep}{4pt}
\begin{tabular}{lrrrrr}
\toprule
\textbf{Method} & $k{=}1$ & $k{=}2$ & $k{=}3$ & $k{=}4$ & $k{=}5$ \\
\midrule
Social-JEPA    & \textbf{.988}${\scriptstyle\pm.000}$ & \textbf{.983}${\scriptstyle\pm.001}$ & \textbf{.979}${\scriptstyle\pm.001}$ & \textbf{.976}${\scriptstyle\pm.001}$ & \textbf{.974}${\scriptstyle\pm.001}$ \\
Finetuned-Rep  & .986${\scriptstyle\pm.002}$ & .979${\scriptstyle\pm.003}$ & .972${\scriptstyle\pm.004}$ & .967${\scriptstyle\pm.006}$ & .962${\scriptstyle\pm.008}$ \\
GenWM OPT-350M & .640${\scriptstyle\pm.005}$ & .634${\scriptstyle\pm.005}$ & .631${\scriptstyle\pm.006}$ & .631${\scriptstyle\pm.006}$ & .630${\scriptstyle\pm.005}$ \\
GenWM OPT-125M & .636${\scriptstyle\pm.008}$ & .631${\scriptstyle\pm.006}$ & .630${\scriptstyle\pm.006}$ & .628${\scriptstyle\pm.005}$ & .627${\scriptstyle\pm.006}$ \\
GenWM GPT-2    & .621${\scriptstyle\pm.005}$ & .614${\scriptstyle\pm.005}$ & .609${\scriptstyle\pm.005}$ & .607${\scriptstyle\pm.005}$ & .605${\scriptstyle\pm.006}$ \\
ReconWM       & .148${\scriptstyle\pm.034}$ & .138${\scriptstyle\pm.039}$ & .129${\scriptstyle\pm.037}$ & .124${\scriptstyle\pm.036}$ & .120${\scriptstyle\pm.035}$ \\
\bottomrule
\end{tabular}
\end{table}

Social-JEPA and Finetuned-Rep both stay near 1.0 ($> 0.96$ at $k{=}5$), confirming that representation-predictive methods keep rollouts on the encoder manifold.
GenWM rows compare each generated $\hat{Y}_{t+k}$ with the real response one turn later, $Y_{t+k+1}$. On this measure, a generator that reproduced every true response would score $0.758$; the three GenWM variants score $0.62$--$0.64$ at $k{=}1$ and drift by less than $0.02$ over the horizon, so the gap opens at the first generation step, not through compounding error.
ReconWM embeddings are nearly orthogonal to encoder outputs ($0.148$ at $k{=}1$)---the reconstruction predictor pushes representations entirely off-manifold, explaining its catastrophic $R^2$.

\section{Ablation Details}
\label{app:ablations}

\begin{figure}[h]
\centering
\includegraphics[width=0.5\linewidth]{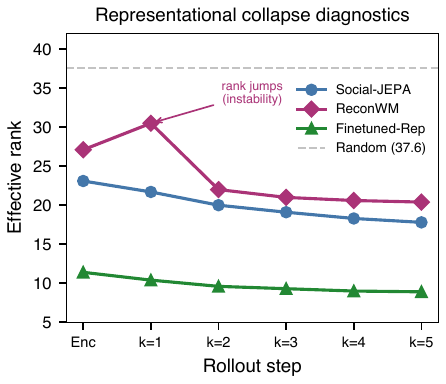}
\caption{\textbf{Effective rank over rollout horizon} (checkpoints and random baseline as in Table~\ref{tab:eff_rank}). Social-JEPA (blue) decays gracefully; Finetuned-Rep (green) is flat but at half the rank; ReconWM (purple) exhibits an anomalous rank jump at $k{=}1$, diagnosing prediction instability.}
\label{fig:collapse}
\end{figure}

\paragraph{Collapse diagnostics.}
Figure~\ref{fig:collapse} shows effective rank (the exponential of the entropy of the normalised singular value spectrum) over rollout horizon for the three ablation methods that share the same encoder and predictor architecture.
Social-JEPA's rank decays gracefully ($23.1 \to 17.8$, 23\% drop over 5 steps), confirming the predictor preserves representational diversity.
Finetuned-Rep starts at dramatically lower rank ($11.4$, half of Social-JEPA) and stays low ($8.9$ at $k{=}5$)---the single-step training objective collapses the representation to fewer informative dimensions.
ReconWM's rank \emph{increases} at $k{=}1$ ($27.1 \to 30.5$): the predictor pushes representations out of the encoder's subspace, expanding into unused dimensions.
This is the geometric signature of catastrophic multi-step failure ($R^2 = -0.607$).

\begin{table}[h]
\centering
\caption{\textbf{Effective rank over rollout horizon} (ID-test, $d_s{=}64$). One checkpoint per method: Social-JEPA seed 322; Finetuned-Rep and ReconWM seed 42. Random baseline: 37.6 (pretrained RoBERTa-base with an untrained projection, one unseeded draw).}
\label{tab:eff_rank}
\footnotesize
\begin{tabular}{lrrrrrr}
\toprule
\textbf{Model} & \textbf{Enc} & $k{=}1$ & $k{=}2$ & $k{=}3$ & $k{=}4$ & $k{=}5$ \\
\midrule
Social-JEPA      & 23.1 & 21.7 & 20.0 & 19.1 & 18.3 & 17.8 \\
ReconWM         & 27.1 & 30.5 & 22.0 & 21.0 & 20.6 & 20.4 \\
Finetuned-Rep    & 11.4 & 10.4 &  9.6 &  9.3 &  9.0 &  8.9 \\
\bottomrule
\end{tabular}
\end{table}

\begin{figure}[h]
\centering
\includegraphics[width=0.85\linewidth]{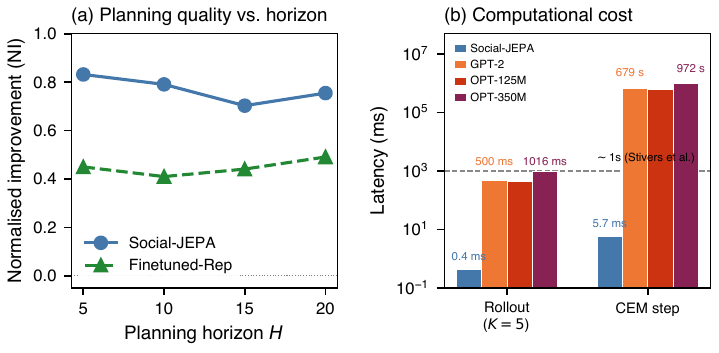}
\caption{\textbf{(a)}~Planning quality (NI) over horizons $H{=}5$--$20$ (seed~42, cooperative reward); Social-JEPA stays above Finetuned-Rep at every horizon.
\textbf{(b)}~Computational cost on log scale, per GenWM variant.
Social-JEPA's rollout and CEM step both fall well below the ${\sim}1$\,s turn-taking threshold (dashed, \citet{stivers2009universals}); all three GenWM variants exceed Social-JEPA by ${\sim}5$ orders of magnitude on CEM planning, and the threshold itself by ${\sim}3$ orders.}
\label{fig:planning}
\end{figure}

\paragraph{Planning horizon sweep and efficiency.}
Figure~\ref{fig:planning} shows planning quality across horizons $H{=}5$--$20$ and computational cost.
Social-JEPA's NI exceeds Finetuned-Rep's at every horizon (seed~42, cooperative reward; $0.703$--$0.832$ vs $0.410$--$0.491$).
The efficiency panel quantifies why sampling-based planning is feasible only for latent-space methods: Social-JEPA's CEM step takes $5.7$\,ms vs GenWM's ${\sim}628$--$972$\,s, and a full 24-step episode totals ${\sim}254$\,ms (24 turns at ${\sim}11$\,ms each, encoder + CEM step)---well within conversational turn-taking windows~\citep{stivers2009universals}.

\paragraph{T3 ablation: Social-JEPA vs Finetuned-Rep (random rewards).}
Table~\ref{tab:t3_random} evaluates planning reliability across 50 reward vectors (the normalized cooperative and adversarial rewards plus 48 random unit vectors), each planned with all 5 model seeds (250 comparisons).
Social-JEPA wins 136/250 comparisons (54.4\%, Wilcoxon $p = 0.082$) with $1.64\times$ lower cross-reward variance.
The correlation of Social-JEPA's NI with reward--training alignment is not significant (Spearman $\rho = 0.093$), and neither is the difference from Finetuned-Rep's correlation ($\rho = 0.133$; difference $-0.040$, 95\% CI $[-0.164, +0.085]$, paired bootstrap over the 250 comparisons, 20{,}000 resamples).

\begin{table}[h]
\centering
\caption{\textbf{T3: Planning reliability across random rewards} (50 reward vectors $\times$ 5 model seeds $=$ 250 comparisons).
Each comparison: both methods plan with the same checkpoint seed and reward vector; the method with higher NI wins.}
\label{tab:t3_random}
\small
\begin{tabular}{lr}
\toprule
\textbf{Metric} & \textbf{Value} \\
\midrule
SJEPA wins & 136/250 (54.4\%) \\
Wilcoxon signed-rank $p$ & 0.082 \\
Finetuned-Rep variance / SJEPA variance & $1.64\times$ \\
\midrule
SJEPA reward--training alignment $\rho$ & $+$0.093 \\
Finetuned-Rep reward--training alignment $\rho$ & $+$0.133 \\
\bottomrule
\end{tabular}
\end{table}

\paragraph{Encoder adaptation.}
Our primary experiments freeze the encoder to isolate the training objective as the sole experimental variable.
To test whether end-to-end training improves performance, we adapted the backbone with very slow lr ($10^{-6}$, backbone; $10^{-4}$, projection): $k{=}1$ $R^2$ peaked at $+0.138$ at epoch~6 ($+8\%$ over frozen), demonstrating headroom from encoder adaptation.
However, without early stopping the representation collapsed by epoch~13 (encoding $R^2$ dropped from $0.156$ to $0.090$)---the encoder drifts past a narrow alignment window where JEPA-optimised features remain probe-decodable.
With appropriate early stopping, encoder adaptation outperforms the frozen configuration; stabilising this training regime at scale is a promising direction for future work.

\paragraph{Embedding dimension sweep.}
Table~\ref{tab:ds_ablation} reports the dimension sweep at $\alpha{=}100$.
The canonical $d_s{=}64$ is conservative; $d_s{=}128$ and $d_s{=}256$ both improve multi-step $R^2$, while $d_s{=}32$ shows comparable dynamics despite lower encoding fidelity.
A ceiling probe ($K{=}3$, $d_s{=}128$, seed 42) reaches encoding $R^2{=}0.214$ ($+16\%$), $k{=}1{=}+0.142$ ($+11\%$), and $k{=}5{=}+0.062$ ($+17\%$) over the canonical configuration---single seed, included to demonstrate headroom.

\begin{table}[h]
\centering
\caption{\textbf{$d_s$ ablation} (3-seed mean $\pm$ std, $\alpha{=}100$, ID-test). $d_s{=}64$ is the canonical configuration (5-seed from Table~\ref{tab:t1_main}).}
\label{tab:ds_ablation}
\footnotesize
\begin{tabular}{rrrrrrr}
\toprule
$d_s$ & Enc.\,$R^2$ & $k{=}1$ & $k{=}2$ & $k{=}3$ & $k{=}4$ & $k{=}5$ \\
\midrule
32  & .172${\scriptstyle\pm.003}$ & $+$.124${\scriptstyle\pm.002}$ & $+$.100${\scriptstyle\pm.002}$ & $+$.079${\scriptstyle\pm.004}$ & $+$.060${\scriptstyle\pm.005}$ & $+$.044${\scriptstyle\pm.006}$ \\
\textbf{64} & \textbf{.185}${\scriptstyle\pm.002}$ & $+$\textbf{.128}${\scriptstyle\pm.004}$ & $+$\textbf{.106}${\scriptstyle\pm.003}$ & $+$\textbf{.086}${\scriptstyle\pm.002}$ & $+$\textbf{.068}${\scriptstyle\pm.002}$ & $+$\textbf{.053}${\scriptstyle\pm.002}$ \\
128 & .206${\scriptstyle\pm.001}$ & $+$.139${\scriptstyle\pm.008}$ & $+$.121${\scriptstyle\pm.006}$ & $+$.100${\scriptstyle\pm.006}$ & $+$.081${\scriptstyle\pm.007}$ & $+$.064${\scriptstyle\pm.008}$ \\
256 & .217${\scriptstyle\pm.003}$ & $+$.138${\scriptstyle\pm.011}$ & $+$.120${\scriptstyle\pm.005}$ & $+$.098${\scriptstyle\pm.004}$ & $+$.079${\scriptstyle\pm.002}$ & $+$.061${\scriptstyle\pm.001}$ \\
\bottomrule
\end{tabular}
\end{table}

\paragraph{VICReg ablation.}
Disabling VICReg ($\lambda_{\mathrm{var}}{=}\lambda_{\mathrm{cov}}{=}0$) causes training divergence within the first epoch: per-dimension variance collapses to near-zero, confirming that the anti-collapse mechanism is necessary, not optional.

\paragraph{Social-JEPA rollout horizon $K$.}
Five seeds at $K \in \{1, 3, 5, 7\}$.
$K{=}3$ outperforms $K{=}5$ at every horizon ($+0.138$ vs $+0.128$ at $k{=}1$; $+0.055$ vs $+0.053$ at $k{=}5$, $\sigma \leq 0.003$); the canonical $K{=}5$ was pre-committed, so $K{=}3$ demonstrates headroom.
$K{=}1$ is the multi-step-removed cell of the decomposition in Section~\ref{sec:ablation} (single-step, EMA retained): highest single-step $R^2$ ($+0.146$) but $k{=}5$ collapses to $+0.009$, confirming multi-step rollout's necessity.

\begin{table}[h]
\centering
\caption{\textbf{$K$ ablation} (5-seed mean $\pm$ std, $\alpha{=}100$, ID-test). $K{=}5$ is the canonical configuration.}
\label{tab:k_ablation}
\footnotesize
\begin{tabular}{rrrrrrr}
\toprule
$K$ & Enc.\,$R^2$ & $k{=}1$ (no multi-step) & $k{=}2$ & $k{=}3$ & $k{=}4$ & $k{=}5$ \\
\midrule
1 & 0.199 & $+$0.146${\scriptstyle\pm.007}$ & $+$0.104${\scriptstyle\pm.013}$ & $+$0.067${\scriptstyle\pm.017}$ & $+$0.036${\scriptstyle\pm.021}$ & $+$0.009${\scriptstyle\pm.025}$ \\
\textbf{3} & \textbf{0.190} & \textbf{$+$0.138}${\scriptstyle\pm.003}$ & \textbf{$+$0.113}${\scriptstyle\pm.002}$ & \textbf{$+$0.091}${\scriptstyle\pm.002}$ & \textbf{$+$0.071}${\scriptstyle\pm.003}$ & \textbf{$+$0.055}${\scriptstyle\pm.003}$ \\
5 & 0.185 & $+$0.128${\scriptstyle\pm.004}$ & $+$0.106${\scriptstyle\pm.003}$ & $+$0.086${\scriptstyle\pm.002}$ & $+$0.068${\scriptstyle\pm.002}$ & $+$0.053${\scriptstyle\pm.002}$ \\
7 & 0.183 & $+$0.123${\scriptstyle\pm.002}$ & $+$0.101${\scriptstyle\pm.002}$ & $+$0.081${\scriptstyle\pm.003}$ & $+$0.063${\scriptstyle\pm.004}$ & $+$0.048${\scriptstyle\pm.004}$ \\
\bottomrule
\end{tabular}
\end{table}

\paragraph{GenWM data efficiency.}
GenWM GPT-2 trained on 25\%, 50\%, and 100\% of ID-train (seed~42, 3 epochs, $\alpha{=}10{,}000$):
$k{=}1$ $R^2 = +0.048$ (25\%), $+0.052$ (50\%), $+0.036$ (100\%).
Performance does not improve with more data; the slight inversion likely reflects overfitting to surface patterns at higher data volume.
Combined with the epoch plateau (ep3 $\approx$ ep5 $\approx$ ep7, 5-seed; Section~\ref{app:baseline_details}) and the OPT-125M cross-family comparison, this rules out data starvation as an explanation for the paradigm gap.

\section{Baseline Implementation Details}
\label{app:baseline_details}

\paragraph{GenWM (GPT-2 / OPT-125M / OPT-350M).}
Fine-tuned with AdamW (lr $= 5{\times}10^{-5}$ for GPT-2, $2{\times}10^{-5}$ for OPT-125M), effective batch size 32 (batch$=$8, gradient accumulation$=$4), weight decay 0.01, gradient clipping at max\_norm$=$1.0.
Linear warmup over $\max(100, 6\%)$ of total steps, then constant lr.
3 epochs with per-epoch validation loss; best checkpoint restored (epoch sweep: no significant gain beyond 3 epochs; ep5 mean $+0.035$ vs ep3 $+0.033$, n.s.).
Input: first-128 + last-384 tokens (matching Social-JEPA's context window).
Generation: nucleus sampling ($p{=}0.9$, $T{=}0.7$, repetition penalty $1.2$), truncated to p95 of real response word count.
Multi-step rollout: autoregressive---each generated $\hat{Y}_{t+h}$ is appended to the running history for the next generation step.
Generated text is encoded by frozen SimCSE-RoBERTa-Large and scored via the shared evaluation probe.
OPT-350M ($2.8\times$ OPT-125M, same architecture family and pretraining data) uses lr $= 2{\times}10^{-5}$, otherwise identical hyperparameters to OPT-125M.

\paragraph{ReconWM.}
Same frozen RoBERTa-base encoder and 3-layer MLP predictor as Social-JEPA.
4-layer Transformer decoder ($d_{\mathrm{model}}{=}512$, 8 heads, ${\sim}$68M parameters) reconstructs the first 128 tokens of $H_{t+k}$ from predicted latents $\hat{s}_{t+k}$ via cross-attention.
Trained with multi-step reconstruction loss + VICReg ($\lambda_{\mathrm{var}}, \lambda_{\mathrm{cov}}$ matched to Social-JEPA).
No EMA target encoder (the reconstruction loss provides its own training signal).

\paragraph{Finetuned-Rep.}
Same frozen RoBERTa-base encoder and predictor as Social-JEPA.
Single-step $\ell_2$ loss against stop-gradient targets from the same (non-EMA) encoder + VICReg.
No EMA teacher, no multi-step rollout.

\paragraph{FrozenRep+Dyn.}
SimCSE-RoBERTa-Large (355M, entirely frozen) encodes $H_t$ into 1024-dim embeddings.
3-layer MLP dynamics network (${\sim}$2M parameters) trained to predict next-step embeddings.

\paragraph{Claude Sonnet 4 (zero-shot).}
Model snapshot \texttt{claude-sonnet-4-20250514}.
Both prompts give the dialogue through the user response $Y_{t+1}$, one exchange beyond the history $H_t$ that Social-JEPA reads, and neither gives the time gap.
The T1 prompt asks for the user's current state, scored against $Z_{t+1}$; since $Y_{t+1}$ is rendered from $Z_{t+1}$, this reads the state from text, as TF-IDF+Ridge does, rather than forecasting it.
The T2 prompt adds one action's description per call and asks for the user's state after that action.
Generates numeric estimates for each of the six dynamic coordinates on $[0,1]$.
Temperature $= 0.0$ for reproducibility; no fine-tuning or few-shot examples.
Evaluated on a random $n{=}1{,}000$ subsample of ID-test (fixed seed, API cost constraint).

\paragraph{OracleEnc+Dyn (ceiling oracle reference).}
Uses oracle $Z_t$ directly as input to a 3-layer MLP dynamics network trained to predict $Z_{t+1}$ from $(Z_t, A_t, \Delta t_t)$.
Establishes the upper bound on dynamics prediction quality given oracle $Z_t$ access.

\paragraph{MeanReversion (floor oracle reference).}
Predicts next state as mean-reversion toward the domain-specific equilibrium $\mu_{\mathrm{dom}}$, using oracle $Z_t$.
With oracle $Z_t$ but no learned dynamics, mean-reversion attains $R^2 \approx 0.30$ at $k{=}5$. The gap to OracleEnc+Dyn ($R^2 \approx 0.94$) is what dynamics learning adds given perfect features. Methods without oracle access (Social-JEPA, GenWM, ReconWM) face an additional encoding gap.

\paragraph{ActionOnly.}
MLP with two hidden layers (64 and 32 units) from one-hot actions and normalized time gaps over a five-step window to oracle $Z_{t+1}$, bypassing text entirely.
Measures how much predictive signal is carried by the action/time-gap sequence alone.

\paragraph{TF-IDF+Ridge.}
TF-IDF features (max $10{,}000$) of a single user response, mapped by Ridge regression ($\alpha = 1$) onto the dynamic coordinates of the oracle state that response was rendered from.
Lexical shortcut baseline; the G2 gate (Appendix~\ref{app:gates}) reports TF-IDF transfer from ID-train to OOD ($R^2 = 0.085$, threshold $\leq 0.20$).

\newpage
\section{Training Algorithm}
\label{app:algorithm}

\begin{algorithm}[H]
\caption{Social-JEPA Training}
\begin{algorithmic}[1]
\REQUIRE Dataset $\mathcal{D} = \{(H_t, A_t, \Delta t_t)\}$, frozen encoder $E$, projection $\pi_\phi$, predictor $P_\theta$, EMA rate $\tau$, horizon $K$, discount $\gamma$
\STATE Initialise target projection $\pi_\psi \leftarrow \pi_\phi$
\FOR{each minibatch $\{(H_t, A_{t:t+K}, \Delta t_{t:t+K})\}$}
    \STATE $s_t \leftarrow \pi_\phi(\mathrm{pool}(E(H_t)))$ \hfill \textit{// online embedding}
    \STATE $\hat{s}_t \leftarrow s_t$ \hfill \textit{// initialise rollout}
    \FOR{$k = 1, \ldots, K$}
        \STATE $s^{\mathrm{tgt}}_{t+k} \leftarrow \pi_\psi(\mathrm{pool}(E(H_{t+k})))$ \hfill \textit{// EMA target (stop-gradient)}
        \STATE $\hat{s}_{t+k} \leftarrow P_\theta(\hat{s}_{t+k-1}, e_a(A_{t+k-1}), e_\Delta(\Delta t_{t+k-1}))$ \hfill \textit{// rollout}
    \ENDFOR
    \STATE $\mathcal{L}_{\mathrm{JEPA}} \leftarrow \sum_{k=1}^{K} \gamma^k \|\hat{s}_{t+k} - \mathrm{sg}(s^{\mathrm{tgt}}_{t+k})\|^2$
    \STATE $\mathcal{L}_{\mathrm{var}} \leftarrow \sum_i \max(0, \epsilon - \sqrt{\mathrm{Var}(s_{\cdot,i})})$
    \STATE $\mathcal{L}_{\mathrm{cov}} \leftarrow \sum_{i \neq j} \mathrm{Cov}(s_{\cdot,i}, s_{\cdot,j})^2$
    \STATE Update $\phi, \theta$ via $\nabla(\mathcal{L}_{\mathrm{JEPA}} + \lambda_{\mathrm{var}} \mathcal{L}_{\mathrm{var}} + \lambda_{\mathrm{cov}} \mathcal{L}_{\mathrm{cov}})$
    \STATE $\psi \leftarrow \tau \psi + (1-\tau)\phi$ \hfill \textit{// EMA update}
\ENDFOR
\end{algorithmic}
\end{algorithm}

\section{Hyperparameter Tables}
\label{app:hyperparams}

Tables~\ref{tab:hp_sjepa}--\ref{tab:hp_cem} report all hyperparameters for reproducibility.
Values match those used in all reported experiments; Appendices~\ref{app:alpha} and~\ref{app:stats} state how the probe $\alpha$ is set for Social-JEPA and GenWM.
Five seeds; Social-JEPA and Finetuned-Rep keep one checkpoint per Ridge-probe $\alpha$, selected by ID-val $k{=}1$ $R^2$; GenWM keeps its best epoch by ID-val language-modeling loss.
$K{=}3$ and $d_s{=}128$ each independently improve performance (Appendix~\ref{app:ablations})---indicating the reported results understate the method's capability.

\newpage
\begin{table}[H]
\centering
\caption{\textbf{Social-JEPA training hyperparameters.}}
\label{tab:hp_sjepa}
\footnotesize
\setlength{\tabcolsep}{4pt}
\begin{tabular}{llr}
\toprule
\textbf{Category} & \textbf{Parameter} & \textbf{Value} \\
\midrule
\multicolumn{3}{l}{\emph{Architecture}} \\
& Encoder & RoBERTa-base (125M, frozen) \\
& Embedding dimension $d_s$ & 64 \\
& Predictor & 3-layer MLP \\
& Trainable parameters & ${\sim}$510K \\
\midrule
\multicolumn{3}{l}{\emph{Optimization}} \\
& Optimizer & AdamW \\
& Learning rate & $10^{-4}$ \\
& Weight decay & 0.01 \\
& Batch size & 32 \\
& Max epochs & 50 \\
& Warmup steps & 50 (linear) \\
& LR schedule & Cosine annealing \\
& Early stopping & $k{=}1$ $R^2$ on ID-val, patience$=$10 \\
\midrule
\multicolumn{3}{l}{\emph{JEPA loss}} \\
& Rollout horizon $K$ & 5 \\
& Horizon discount $\gamma$ & 0.95 \\
& $\lambda_{\mathrm{var}}$ (variance reg.) & 1.0 \\
& $\lambda_{\mathrm{cov}}$ (covariance reg.) & 0.04 \\
& $\epsilon_{\mathrm{var}}$ (variance floor) & 1.0 \\
\midrule
\multicolumn{3}{l}{\emph{EMA target encoder}} \\
& $\tau_{\mathrm{base}}$ & 0.996 \\
& $\tau_{\mathrm{final}}$ & 0.9999 \\
& Schedule & Cosine $\tau_{\mathrm{base}} \to \tau_{\mathrm{final}}$ \\
\midrule
\multicolumn{3}{l}{\emph{Input processing}} \\
& Context window & 512 tokens ($k_{\mathrm{init}}{=}128 + k_{\mathrm{recent}}{=}384$) \\
& Seeds & 42, 7, 789, 456, 322 \\
\bottomrule
\end{tabular}
\end{table}

\begin{table}[H]
\centering
\caption{\textbf{GenWM (GPT-2 / OPT-125M / OPT-350M) training and generation hyperparameters.}}
\label{tab:hp_genwm}
\footnotesize
\setlength{\tabcolsep}{4pt}
\begin{tabular}{llrrr}
\toprule
\textbf{Category} & \textbf{Parameter} & \textbf{GPT-2} & \textbf{OPT-125M} & \textbf{OPT-350M} \\
\midrule
\multicolumn{5}{l}{\emph{Training}} \\
& Learning rate & $5{\times}10^{-5}$ & $2{\times}10^{-5}$ & $2{\times}10^{-5}$ \\
& Batch size & 8 & 8 & 8 \\
& Gradient accumulation & 4 & 4 & 4 \\
& Effective batch size & 32 & 32 & 32 \\
& Epochs & 3 & 3 & 3 \\
& Weight decay & 0.01 & 0.01 & 0.01 \\
& Gradient clipping & 1.0 & 1.0 & 1.0 \\
& Warmup & \multicolumn{3}{c}{$\max(100, 6\%$ of steps$)$} \\
& LR schedule & \multicolumn{3}{c}{Linear warmup, constant} \\
& Context window & \multicolumn{3}{c}{512 tokens ($128 + 384$)} \\
\midrule
\multicolumn{5}{l}{\emph{Generation (nucleus sampling)}} \\
& Temperature & \multicolumn{3}{c}{0.7} \\
& Top-$p$ & \multicolumn{3}{c}{0.9} \\
& Repetition penalty & \multicolumn{3}{c}{1.2} \\
& Max new tokens & \multicolumn{3}{c}{128} \\
\bottomrule
\end{tabular}
\end{table}

\newpage
\begin{table}[H]
\centering
\caption{\textbf{Reconstruction, ablation, and diagnostic baseline hyperparameters.}}
\label{tab:hp_ablations}
\footnotesize
\setlength{\tabcolsep}{4pt}
\begin{tabular}{llr}
\toprule
\textbf{Method} & \textbf{Parameter} & \textbf{Value} \\
\midrule
\multicolumn{3}{l}{\emph{ReconWM}} \\
& Decoder & 4-layer Transformer \\
& $d_{\mathrm{model}}$ / heads & 512 / 8 \\
& Decoder parameters & ${\sim}$68M \\
& LR / $\lambda_{\mathrm{cov}}$ / $\gamma$ & $10^{-4}$ / 0.04 / 0.95 \\
& Encoder & Frozen RoBERTa-base \\
& EMA target encoder & None (reconstruction loss) \\
\midrule
\multicolumn{3}{l}{\emph{Finetuned-Rep}} \\
& Architecture & Same as Social-JEPA \\
& Loss & Single-step $\ell_2$ + VICReg \\
& EMA / multi-step & None / None \\
& LR / $\lambda_{\mathrm{cov}}$ & $10^{-4}$ / 0.04 \\
\midrule
\multicolumn{3}{l}{\emph{FrozenRep+Dyn}} \\
& Encoder & SimCSE-RoBERTa-Large (355M, frozen) \\
& Dynamics network & 3-layer MLP, hidden (512, 512) \\
& Training & scikit-learn MLPRegressor, max\_iter$=$500 \\
\bottomrule
\end{tabular}
\end{table}

\begin{table}[H]
\centering
\caption{\textbf{Evaluation and planning hyperparameters.}}
\label{tab:hp_cem}
\footnotesize
\setlength{\tabcolsep}{4pt}
\begin{tabular}{llr}
\toprule
\textbf{Category} & \textbf{Parameter} & \textbf{Value} \\
\midrule
\multicolumn{3}{l}{\emph{Ridge probe (T1/T2)}} \\
& $\alpha$ sweep & $\{1,\; 10,\; 10^2,\; 10^3,\; 10^4,\; 10^5\}$ \\
& Selected $\alpha$ (repr.-predictive) & 100 \\
& Selected $\alpha$ (generative, text-decode) & 10{,}000 \\
& Selected $\alpha$ (GPT-2 internal probe) & 1{,}000 \\
& Selected $\alpha$ (OPT-125M/350M internal probe) & 10{,}000 \\
\midrule
\multicolumn{3}{l}{\emph{CEM planning (T3)}} \\
& Planning horizon $H_{\mathrm{mpc}}$ & 5 \\
& Population size & 256 \\
& Elite fraction & 0.1 (25 elites) \\
& CEM iterations & 5 \\
& Evaluations per step & 1{,}280 \\
\bottomrule
\end{tabular}
\end{table}

\section{Reproducibility, Artifacts, and Split Protocol}
\label{app:artifacts}
\label{app:reproducibility}

We release: (1)~the immutable LID-Bench benchmark files with SHA256 checksums (table below) at \url{https://huggingface.co/datasets/flybits/LID-Bench}; (2)~training and evaluation code for Social-JEPA and all baselines at \url{https://github.com/flybits/social-jepa}; (3)~exact seeds, hyperparameters (Appendix~\ref{app:hyperparams}), and environment specifications for all reported results.

The SHA256 checksums below pin the exact released files, so any future copy can be verified bit-for-bit against the version evaluated here.

LID-Bench is released as immutable Parquet files with SHA256 checksums:

\begin{table}[h]
\centering\footnotesize
\begin{tabular}{lrll}
\toprule
\textbf{File} & \textbf{Size} & \textbf{SHA256 (first 12)} & \textbf{Description} \\
\midrule
\texttt{lid1k\_observed.parquet} & 44.9\,MB & \texttt{51d791c49576} & Text, actions, time gaps \\
\texttt{lid1k\_oracle\_eval.parquet} & 5.1\,MB & \texttt{5bca94cc7813} & Oracle latent states (eval only) \\
\texttt{lid1k\_counterfactual\_eval.parquet} & 30.6\,MB & \texttt{61e6ac370735} & Counterfactual samples (T2) \\
\texttt{split\_manifest.json} & 0.2\,MB & --- & Train/val/test/OOD split definitions \\
\texttt{qa\_report.json} & --- & --- & Quality gate pass/fail report \\
\bottomrule
\end{tabular}
\end{table}

Full SHA256 hashes for the three Parquet files are listed in \texttt{checksums.txt} in the dataset repository.

Social-JEPA and the world-model baselines do not train on oracle latent states. The file \texttt{lid1k\_observed.parquet} carries $Z_t$ and $Z_{t+1}$ for every split, but they reach training only through ID-val probe scores, which drive early stopping and checkpoint selection (Appendix~\ref{app:stats}).
Splits: 2{,}500 ID-train (500/domain), 150 ID-val, 300 ID-test, 1{,}800 OOD (5 mechanisms $\times$ 360).
Counterfactual data provides $M{=}1{,}000$ Monte Carlo samples of $T(Z_t, a, \Delta t_t; \varepsilon_m)$ for each evaluation state and each of the 8 actions.

\paragraph{Compute resources.}
All experiments ran on NVIDIA RTX~4090 GPUs (RunPod). Per-seed training cost, averaged over 5 seeds:

\begin{center}\small
\begin{tabular}{lr}
\toprule
\textbf{Method} & \textbf{GPU-hours / seed} \\
\midrule
Social-JEPA (50 epochs, $K{=}5$, $d_s{=}64$) & 12.4 \\
Finetuned-Rep (F1) & 2.6 \\
ReconWM (F2) & 5.1 \\
GenWM GPT-2 (3 epochs) & ${\sim}2$ \\
GenWM OPT-125M (3 epochs) & ${\sim}2$ \\
GenWM OPT-350M (3 epochs) & ${\sim}5$ \\
\bottomrule
\end{tabular}
\end{center}

The main 5-seed training set totals roughly 145 GPU-hours.
With the $K$ and $d_s$ ablations, encoder-adaptation experiment, GenWM epoch sweep, and T3 random-reward sweep (50 reward vectors, 5 seeds), the full set of reported experiments consumed approximately 400 GPU-hours over six weeks of wall-clock time.
Preliminary and pilot experiments outside the reported set---early prototyping, hyperparameter exploration before the final sweep, and abandoned baseline variants---consumed an additional ${\sim}300$ GPU-hours over the same window.
Single-checkpoint evaluation (T1, T2, or one OOD split) runs in under five minutes on the same hardware.

\section{OOD Per-Coordinate and Per-Split Detail}
\label{app:ood_detail}

\paragraph{Distribution shift mechanisms.}
The five OOD shifts each modify one mechanism:
\emph{Noise}---increased observation noise via word dropout and filler injection;
\emph{Delay}---action-effect delay ($A_t$ affects $Z_{t+\ell}$ instead of $Z_{t+1}$);
\emph{Threshold}---lowered backfire threshold (more frequent sign reversals);
\emph{Rare}---rare initial states drawn from the high-arousal/high-resistance region;
\emph{Family}---an alternative transition family with quadratic coupling and hard thresholds.
Delay and Family episodes also draw actions uniformly at random rather than from $\pi_b$.
The paired design (300 seeds $\times$ 5 mechanisms = 1{,}500 OOD episodes, plus 300 unpaired audit episodes) enables seed-paired statistical comparisons.
Full suite: 2{,}500 ID-train / 150 ID-val / 300 ID-test + 1{,}800 OOD = 4{,}750 episodes.
\paragraph{GenWM $k{=}5$ shift cells.}
In the five shift rows of Tables~\ref{tab:ood} and~\ref{tab:ood_internal}, the GenWM $k{=}5$ cells score the 5-step rollout from $H_t$ against the state one turn past the rollout horizon.
Every other cell, including the ID-test row and all $k{=}1$ cells, scores a $k$-step prediction against $Z_{t+k}$.

\begin{table}[h]
\centering
\caption{\textbf{OOD robustness: deployable methods} ($k{=}1$ and $k{=}5$, 5-seed mean).
$\alpha{=}100$ for representation-predictive; $\alpha{=}10{,}000$ for GenWM's ID-test row (as in Table~\ref{tab:t1_main}).
In GenWM's shift rows, $\alpha$ is chosen per seed by 5-fold cross-validation on ID-train, and the $k{=}1$ cells use the single-step generation pass behind Table~\ref{tab:t1_main}'s Enc.\,$R^2$ column, which on ID-test gives $+.060$ (GPT-2), $+.042$ (OPT-125M) and $+.047$ (OPT-350M) under this $\alpha$.
Bold = best per cell. ReconWM omitted (catastrophic, $R^2 < -0.4$).}
\label{tab:ood}
\footnotesize
\setlength{\tabcolsep}{2.5pt}
\begin{tabular}{l | rr | rr | rr | rr | rr}
\toprule
& \multicolumn{2}{c|}{\shortstack{\textbf{Social-}\\\textbf{JEPA}}} & \multicolumn{2}{c|}{\shortstack{\textbf{GPT-2}}} & \multicolumn{2}{c|}{\shortstack{\textbf{OPT-}\\\textbf{125M}}} & \multicolumn{2}{c|}{\shortstack{\textbf{OPT-}\\\textbf{350M}}} & \multicolumn{2}{c}{\shortstack{\textbf{Finetuned-}\\\textbf{Rep}}} \\
\textbf{Shift} & $k{=}1$ & $k{=}5$ & $k{=}1$ & $k{=}5$ & $k{=}1$ & $k{=}5$ & $k{=}1$ & $k{=}5$ & $k{=}1$ & $k{=}5$ \\
\midrule
ID-test
  & \textbf{+.128} & \textbf{+.053}
  & $+$.033 & $-$.009
  & $+$.044 & $+$.006
  & $+$.045 & $+$.003
  & $+$.121 & $-$.011 \\
\midrule
Delay
  & \textbf{+.150} & \textbf{+.084}
  & $+$.062 & $-$.011
  & $+$.040 & $+$.012
  & $+$.040 & $+$.002
  & $+$.148 & $+$.022 \\
Threshold
  & \textbf{+.128} & \textbf{+.057}
  & $+$.050 & $-$.022
  & $+$.034 & $+$.001
  & $+$.036 & $-$.007
  & $+$.113 & $-$.009 \\
Rare
  & \textbf{+.105} & \textbf{+.036}
  & $+$.023 & $-$.036
  & $-$.002 & $-$.010
  & $-$.000 & $-$.026
  & $+$.106 & $-$.010 \\
Family
  & $+$.099 & \textbf{+.053}
  & $+$.022 & $-$.026
  & $+$.007 & $+$.002
  & $+$.009 & $-$.011
  & \textbf{+.101} & $+$.021 \\
Noise
  & \textbf{+.065} & $-$.001
  & $+$.057 & $-$.049
  & $+$.021 & $-$.049
  & $+$.021 & $-$.041
  & $+$.019 & $-$.077 \\
\bottomrule
\end{tabular}
\end{table}

\begin{table}[h]
\centering
\caption{\textbf{OOD robustness: internal probes} (diagnostic only, not deployable).
Probes hidden states directly, bypassing text generation. Same autoregressive compute.}
\label{tab:ood_internal}
\footnotesize
\setlength{\tabcolsep}{3pt}
\begin{tabular}{l | rr | rr | rr}
\toprule
& \multicolumn{2}{c|}{\shortstack{\textbf{GPT-2}\\\textbf{internal}}} & \multicolumn{2}{c|}{\shortstack{\textbf{OPT-125M}\\\textbf{internal}}} & \multicolumn{2}{c}{\shortstack{\textbf{OPT-350M}\\\textbf{internal}}} \\
\textbf{Shift} & $k{=}1$ & $k{=}5$ & $k{=}1$ & $k{=}5$ & $k{=}1$ & $k{=}5$ \\
\midrule
ID-test
  & $+$.074 & $+$.045
  & $+$.055 & $+$.056
  & $+$.066 & $+$.029 \\
\midrule
Delay
  & $+$.160 & $+$.050
  & $+$.171 & $+$.061
  & $+$.162 & $+$.051 \\
Threshold
  & $+$.138 & $+$.029
  & $+$.160 & $+$.031
  & $+$.141 & $+$.023 \\
Rare
  & $+$.127 & $-$.004
  & $+$.155 & $+$.006
  & $+$.133 & $-$.012 \\
Family
  & $+$.087 & $-$.003
  & $+$.117 & $+$.030
  & $+$.099 & $+$.010 \\
Noise
  & $+$.154 & $+$.047
  & $+$.172 & $+$.039
  & $+$.136 & $+$.029 \\
\bottomrule
\end{tabular}
\end{table}

\paragraph{OOD per-coordinate analysis.}
Table~\ref{tab:ood_per_coord} reports per-coordinate OOD results at $k{=}1$ and $k{=}5$.
Confusion is the most robust coordinate ($+0.184$ to $+0.307$ at $k{=}1$ across all shifts; $+0.055$ to $+0.088$ at $k{=}5$).
Trust is most sensitive to the Rare shift ($-0.014$ at $k{=}1$, $-0.012$ at $k{=}5$)---high-arousal/high-resistance initial states disrupt trust encoding.
Under Noise, load is the only coordinate that goes negative at $k{=}1$ ($-0.045$); stress collapses at $k{=}5$ ($-0.049$).
The pattern confirms the frozen-encoder bottleneck: coordinates encoded through subtle pragmatic signals (load, arousal) are most vulnerable to observation noise, while coordinates with stronger textual markers (confusion) are robust.

\begin{table}[h]
\centering
\caption{\textbf{OOD per-coordinate Social-JEPA} ($\alpha{=}100$, 5-seed mean).
Top: $k{=}1$. Bottom: $k{=}5$.}
\label{tab:ood_per_coord}
\footnotesize
\setlength{\tabcolsep}{3pt}
\begin{tabular}{lrrrrrr|r}
\toprule
& \textbf{trust} & \textbf{resist.} & \textbf{arousal} & \textbf{load} & \textbf{confus.} & \textbf{stress} & \textbf{Mean} \\
\midrule
\multicolumn{8}{l}{\emph{$k{=}1$}} \\
ID-test   & $+$.152 & $+$.157 & $+$.070 & $+$.016 & $+$.249 & $+$.123 & $+$.128 \\
Delay     & $+$.136 & $+$.161 & $+$.081 & $+$.042 & $+$.307 & $+$.172 & $+$.150 \\
Threshold & $+$.044 & $+$.177 & $+$.087 & $+$.027 & $+$.250 & $+$.185 & $+$.128 \\
Rare      & $-$.014 & $+$.054 & $+$.135 & $+$.041 & $+$.259 & $+$.154 & $+$.105 \\
Family    & $+$.054 & $+$.124 & $+$.077 & $+$.011 & $+$.184 & $+$.146 & $+$.099 \\
Noise     & $+$.082 & $+$.093 & $+$.004 & $-$.045 & $+$.219 & $+$.039 & $+$.065 \\
\midrule
\multicolumn{8}{l}{\emph{$k{=}5$}} \\
ID-test   & $+$.107 & $+$.082 & $+$.018 & $+$.022 & $+$.062 & $+$.028 & $+$.053 \\
Delay     & $+$.131 & $+$.110 & $+$.059 & $+$.053 & $+$.083 & $+$.071 & $+$.084 \\
Threshold & $+$.056 & $+$.088 & $+$.023 & $+$.031 & $+$.081 & $+$.064 & $+$.057 \\
Rare      & $-$.012 & $-$.001 & $+$.048 & $+$.036 & $+$.088 & $+$.059 & $+$.036 \\
Family    & $+$.051 & $+$.091 & $+$.034 & $+$.018 & $+$.058 & $+$.070 & $+$.053 \\
Noise     & $+$.017 & $-$.008 & $-$.016 & $-$.004 & $+$.055 & $-$.049 & $-$.001 \\
\bottomrule
\end{tabular}
\end{table}

\paragraph{OOD structural controls.}
Table~\ref{tab:ood_controls} reports single-seed deterministic baselines across all OOD shifts at $k{=}1$.
OracleEnc+Dyn and MeanReversion use oracle $Z_t$ directly, bypassing text; their stability across shifts confirms that OOD difficulty resides in encoding, not dynamics.
ActionOnly also bypasses text (using one-hot actions and normalized time gaps), but drops sharply on Delay ($+0.080$ vs $+0.212$ on ID-test, $-62\%$), where each step's drift, including the action's effect, is spread over the next four transitions.
FrozenRep+Dyn tests whether a larger frozen encoder (SimCSE-RoBERTa-Large, 355M) provides robustness; it degrades on Rare ($+0.069$) and Family ($+0.078$), showing that encoder capacity alone does not solve OOD generalization.

\begin{table}[h]
\centering
\caption{\textbf{OOD structural controls (single-seed, deterministic).}
OracleEnc+Dyn and MeanReversion bypass text (oracle $Z_t$); $k{=}5$ shown for rollout stability.
ActionOnly and FrozenRep+Dyn are single-step methods ($k{=}1$ only).}
\label{tab:ood_controls}
\footnotesize
\setlength{\tabcolsep}{3.5pt}
\begin{tabular}{l rr rr r r}
\toprule
& \multicolumn{2}{c}{\textbf{OracleEnc+Dyn}} & \multicolumn{2}{c}{\textbf{MeanReversion}}
& \textbf{ActionOnly} & \textbf{FrozenRep+Dyn} \\
\cmidrule(lr){2-3} \cmidrule(lr){4-5}
\textbf{Shift} & $k{=}1$ & $k{=}5$ & $k{=}1$ & $k{=}5$ & $k{=}1$ & $k{=}1$ \\
\midrule
ID-test   & $+$.989 & $+$.941 & $+$.841 & $+$.300 & $+$.212 & $+$.110 \\
Delay     & $+$.944 & $+$.782 & $+$.914 & $+$.407 & $+$.080 & $+$.105 \\
Threshold & $+$.987 & $+$.925 & $+$.851 & $+$.335 & $+$.191 & $+$.102 \\
Rare      & $+$.989 & $+$.941 & $+$.853 & $+$.328 & $+$.173 & $+$.069 \\
Family    & $+$.982 & $+$.918 & $+$.839 & $+$.304 & $+$.223 & $+$.078 \\
Noise     & $+$.988 & $+$.938 & $+$.847 & $+$.267 & $+$.191 & $+$.083 \\
\bottomrule
\end{tabular}
\end{table}

\section{Statistical Protocol}
\label{app:stats}

All results report 5-seed means $\pm$ standard deviations.
Standard deviations are population std (numpy default, $\mathrm{ddof}{=}0$) over seeds, applied uniformly across all tables in the main text and appendix.
Displayed values are rounded to the cell's stated precision via IEEE 754 round-to-nearest-ties-to-even (Python's \texttt{round()}, numpy's default), applied to the precise computed mean.
Seeds (42, 7, 789, 456, 322) were selected randomly before training; all seeds are reported with no exclusions.
OOD evaluation uses 300 seed-paired episodes across all 5 mechanisms (1{,}500 paired total), enabling per-seed metric differences.
An additional 300 unpaired audit episodes (60 per mechanism) verify seed-independence.
Checkpoint selection for Social-JEPA, Finetuned-Rep and ReconWM: T1 and OOD evaluations use one checkpoint per $\alpha$, selected by ID-val $k{=}1$ multi-step $R^2$; T2 and T3 use the single checkpoint with the highest ID-val encoding $R^2$ over $\alpha$, except Finetuned-Rep and ReconWM seeds 7 and 456 in T2, which use the $\alpha{=}10^4$ $k{=}1$ checkpoint.
T3 statistical comparisons use paired $t$-tests across seeds; random reward analysis ($n{=}250$) uses the Wilcoxon signed-rank test.

\paragraph{Probe $\alpha$ for internal OOD diagnostics.}
Internal hidden-state probing (Tables~\ref{tab:bottleneck} and \ref{tab:ood_internal}) reuses per-family ridge probes trained on ID-train hidden states.
ID-test cells report $R^2$ at the family-level fixed $\alpha$ declared in Table~\ref{tab:hp_cem}: $1{,}000$ for GPT-2; $10{,}000$ for OPT-125M and OPT-350M.
For the OOD shift columns of Table~\ref{tab:ood_internal}, the evaluation pipeline instead selects $\alpha$ per seed, as the value with the highest batched $k{=}1$ internal $R^2$ on ID-test (Appendix~\ref{app:per_coord}); no OOD data enter the probe fit or the choice of $\alpha$.
Empirically, the per-seed best matches the family-level fixed $\alpha$ on all 5 seeds for OPT-125M, on 2 of 5 seeds for GPT-2, and on 2 of 5 seeds for OPT-350M.

\section{LID-Bench Dynamics and Real Interaction}
\label{app:resemblance}

LID-Bench provides \emph{known} dynamics, not necessarily realistic ones.
Its mechanisms resemble interaction phenomena (Appendix~\ref{app:dynamics}).
When arousal and resistance are high, the backfire gate reverses the sign of action effects: actions that normally raise trust lower it (Eq.~\ref{eq:backfire}), a reactance-like reversal.
Trust and resistance relax slowly ($\lambda = 0.02$) and arousal faster ($\lambda = 0.05$), and stress grows with the product of resistance and arousal.
Some of its coordinates have counterparts in human negotiation.
On KODIS, the same three traits (SVI-relationship, SVI-process, Honor) occupy the top 3 in trait recovery for all three encoders and all five Social-JEPA seeds.
In a separate replication over three model families (4 seeds each, 12 runs), 3 of the 4 dynamics-mapped traits transfer (Appendix~\ref{app:kodis}).
Transition-level realism is not supported: no parameter of the dynamics was fit to human data, and the KODIS effect sizes are small.
The paradigm comparison needs a structural property instead: a latent state that moves under the agent's actions, is observed only through generated text, and has a nonlinearity that makes the best action state-dependent.
A deployed system faces this structure wherever the true dynamics are state-dependent, but only with a known state can one measure which paradigm recovers it.

\section{KODIS Transfer Details}
\label{app:kodis}

All KODIS results report $\Delta R^2$: the gain from adding encoder features to a confound-only baseline (TF-IDF + turn index, word count, conversation age, and AI-participant flags), ensuring that reported signal is not attributable to surface metadata.

\begin{table}[h]
\centering
\caption{\textbf{KODIS Task C: Trait recovery ($\Delta R^2$ over confound baseline).}
Traits ordered by Social-JEPA $\Delta R^2$.
SVI-relationship, SVI-process and Honor lead for every encoder; SVI-instrumental does not separate from the unmapped SVI-self.}
\label{tab:kodis_traits}
\small
\begin{tabular}{llrrr}
\toprule
\textbf{Trait} & \textbf{LID-Bench coord.} & \textbf{JEPA (5-seed)} & \textbf{Backbone} & \textbf{SimCSE} \\
\midrule
SVI-relationship & trust      & $+$.032 $\pm$ .006 & $+$.038 & $+$.024 \\
SVI-process      & arousal    & $+$.025 $\pm$ .005 & $+$.030 & $+$.026 \\
Honor            & resistance & $+$.017 $\pm$ .004 & $+$.028 & $+$.016 \\
SVI-self         & ---        & $+$.011 $\pm$ .003 & $+$.015 & $+$.015 \\
SVI-instrumental & load       & $+$.011 $\pm$ .002 & $+$.011 & $+$.015 \\
\midrule
Face             & ---        & $+$.005 $\pm$ .001 & $+$.012 & $+$.001 \\
Dignity          & ---        & $+$.001 $\pm$ .001 & $+$.007 & $+$.002 \\
\bottomrule
\end{tabular}
\end{table}

\begin{figure}[h]
\centering
\includegraphics[width=0.55\linewidth]{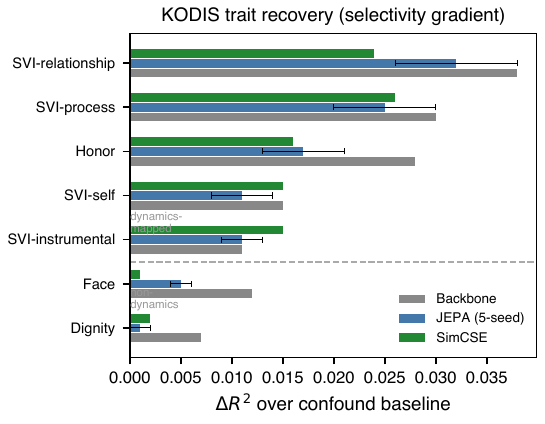}
\caption{\textbf{KODIS trait recovery.}
Above the dashed line are the four dynamics-mapped traits and the unmapped SVI-self.
The same three traits occupy the top 3 for all three encoders, so the top of the ranking is not specific to one encoder.}
\label{fig:kodis}
\end{figure}

Figure~\ref{fig:kodis} visualises the selectivity gradient across all traits and encoders.

The key result is the \emph{selectivity gradient}: traits with conceptual correspondence to LID-Bench's dynamic coordinates (SVI-relationship$\leftrightarrow$trust, SVI-process$\leftrightarrow$arousal, Honor$\leftrightarrow$resistance, SVI-instrumental$\leftrightarrow$load) carry more signal than the non-dynamics traits, with one exception: SVI-instrumental ($\Delta R^2$ $0.009$--$0.015$ across encoders and seeds) does not separate from SVI-self ($0.009$--$0.016$) or Face (up to $0.012$).
The same three traits (SVI-relationship, SVI-process, Honor) occupy the top 3 for all 3 encoders, across all 5 Social-JEPA seeds.
This gradient (not any individual trait-coordinate correspondence) is the validation signal. The frozen backbone and SimCSE, never trained on LID-Bench, show it as well: it reflects which traits LID-Bench's coordinates match in real negotiation text.
Effect sizes are small ($\Delta R^2 \approx 0.01$--$0.03$), consistent with cross-domain transfer from synthetic to real data with limited samples; we extend this analysis to a direct cross-family bottleneck replication below.

\paragraph{Turn-depth stratification: dynamics signal accumulates over turns.}
If the embeddings capture interaction dynamics rather than static features, trait recovery should strengthen as conversations progress and dynamics accumulate.
We test this by splitting KODIS test decision points at the median turn index ($t{=}7$) into early ($\leq 7$) and late ($> 7$) strata (Table~\ref{tab:kodis_depth}).
The confound baseline already controls for word count and turn index, so gains in $\Delta R^2$ reflect signal beyond what more text trivially provides.

\begin{table}[h]
\centering
\caption{\textbf{KODIS Task C: Turn-depth stratification} (Social-JEPA, 3-seed mean).
All four dynamics-mapped traits increase from early to late turns; among non-dynamics traits, Face also rises ($+.004$), SVI-self is flat and Dignity falls.}
\label{tab:kodis_depth}
\footnotesize
\setlength{\tabcolsep}{3.5pt}
\begin{tabular}{llrrr}
\toprule
\textbf{Trait} & \textbf{LID-Bench coord.} & \textbf{Early} & \textbf{Late} & $\boldsymbol{\Delta}$ \\
\midrule
SVI-relationship & trust      & $+$.027 & $+$.040 & $+$.013 \\
SVI-process      & arousal    & $+$.025 & $+$.031 & $+$.007 \\
Honor            & resistance & $+$.017 & $+$.023 & $+$.006 \\
SVI-instrumental & load       & $+$.009 & $+$.014 & $+$.005 \\
\midrule
SVI-self         & ---        & $+$.010 & $+$.010 & $-$.000 \\
Face             & ---        & $+$.004 & $+$.008 & $+$.004 \\
Dignity          & ---        & $+$.002 & $+$.000 & $-$.002 \\
\bottomrule
\end{tabular}
\end{table}

All four dynamics-mapped traits increase from early to late (their mean rises $39\%$); among non-dynamics traits, SVI-self is flat, Dignity falls, and Face rises by $+.004$, close to SVI-instrumental's $+.005$.
The selectivity ratio widens from $3.7\times$ (early) to $4.5\times$ (late)---the dynamics advantage grows with conversation depth.
This double gradient (selectivity $\times$ depth) is consistent with the embeddings capturing interaction dynamics rather than static features.
Effect sizes remain small ($\Delta R^2 \approx 0.01$--$0.04$), consistent with cross-domain transfer from synthetic to real data with limited KODIS samples.

\paragraph{Cross-family bottleneck replication on real dialogue.}
We extend the analysis to a direct test of the observation-space bottleneck on KODIS: for each decision point, we extract two GenWM-derived representations---the model's internal hidden state (bypassing text rendering) and SimCSE-RoBERTa-Large encoding of the model's generated response (the standard text-rendered pipeline)---and probe both for trait recovery under the same confound baseline used above.
KODIS lacks LID-style action conditioning, so we use a fixed neutral action (\textsc{Clarify}) and median time-gap to isolate the rendering-versus-internal contrast (a single-step replication).
Table~\ref{tab:kodis_bottleneck} reports the per-family per-trait gap (internal $-$ text-rendered) across 12 runs (4 seeds each for GPT-2, OPT-125M, OPT-350M).

\begin{table}[h]
\centering
\caption{\textbf{KODIS bottleneck replication: gap (internal $-$ text-rendered, $\Delta R^2$).}
4-seed mean $\pm$ std per family per trait. Three of four dynamics-mapped traits replicate strongly across all three families; Honor ($\to$ resistance) does not transfer (boundary condition on the SVI--LID mapping, not a bottleneck failure).}
\label{tab:kodis_bottleneck}
\footnotesize
\setlength{\tabcolsep}{3pt}
\begin{tabular}{lcccc|cc}
\toprule
\textbf{Family} & \textbf{SVI-rel} & \textbf{SVI-pro} & \textbf{SVI-ins} & \textbf{Honor} & \emph{Dyn avg} & \emph{Non-dyn avg} \\
                & (trust)          & (arousal)        & (load)           & (resistance)   &                & (control)         \\
\midrule
GPT-2 (124M) & $+$.059$\pm$.015 & $+$.021$\pm$.015 & $+$.024$\pm$.008 & $-$.009$\pm$.004 & $+$.024 & $+$.002 \\
OPT-125M     & $+$.052$\pm$.012 & $+$.043$\pm$.017 & $+$.040$\pm$.018 & $+$.001$\pm$.009 & $+$.034 & $+$.002 \\
OPT-350M     & $+$.044$\pm$.010 & $+$.026$\pm$.009 & $+$.024$\pm$.009 & $-$.013$\pm$.002 & $+$.020 & $+$.000 \\
\bottomrule
\end{tabular}
\end{table}

The bottleneck pattern is robust across families: 12/12 runs show a positive dynamics-trait average gap, 12/12 show selectivity (dynamics gap $>$ non-dynamics gap), and SVI-relationship (the strongest LID coordinate correspondence) has a positive gap in all 12 runs (mean $+0.052$, range $+0.030$--$+0.075$).
SVI-process (11/12 positive, mean $+0.030$) and SVI-instrumental (12/12, mean $+0.029$) also replicate consistently.
Honor is the one mapping that fails to replicate (2/12 positive, mean $-0.007$): KODIS's Honor scale captures cultural concerns (face, status) more than LID's resistance coordinate, so we read this as a boundary condition on the SVI--LID trait-coordinate mapping rather than a bottleneck failure---the same internal-versus-text-rendered gap that holds for the three other dynamics traits is absent only for Honor.
Non-dynamics traits behave correctly as controls: aggregate non-dynamics gap is at-or-near zero in every family ($+0.002$, $+0.002$, $+0.000$), with Dignity slightly negative across all 12 runs.
This cross-family replication directly addresses the synthetic-data concern: the same internal-versus-text-rendered selectivity that LID-Bench identifies (Section~\ref{sec:bottleneck}) arises on real human negotiation data without LID's controlled rendering pipeline, even under the reduced single-step conditioning that KODIS supports.

\section{Deployment Considerations and Worked Example}
\label{app:deployment}

This appendix clarifies what Social-JEPA provides at inference time, what is required to deploy it, and where the paradigm's unique properties---reward-agnostic planning and real-time latency---create value.

\subsection{What the Frozen Model Provides}

After self-supervised training, Social-JEPA consists of three components with distinct roles:
\begin{enumerate}[leftmargin=*,itemsep=2pt]
    \item \textbf{Encoder pipeline} (frozen RoBERTa + learned projection $\pi_\phi$): maps any dialogue history $H_t$ to a 64-dim embedding $s_t$. This is a \emph{state estimator}---it reads the conversation so far and produces a compact summary of where the interaction stands.
    \item \textbf{Latent predictor} $P_\theta$: given $s_t$, an action $A_t$, and a time gap $\Delta t_t$, produces $\hat{s}_{t+1}$. Applied iteratively, it simulates how the latent state would evolve under any candidate action sequence. This is a \emph{dynamics model}---it predicts how states evolve, independent of any reward or objective.
    \item \textbf{Linear probe} $g$: maps 64-dim embeddings to interpretable coordinates (e.g., trust, resistance, stress). This is the \emph{interpretive bridge} that translates latent predictions into quantities a reward function can operate on.
\end{enumerate}

The dynamics model is trained self-supervised: it learns to predict future embeddings from past embeddings, actions, and time gaps.
It has no concept of reward, objective, or ``good'' vs ``bad'' outcomes.
The separation of dynamics (what \emph{will} happen) from objectives (what \emph{should} happen) is the architectural basis for reward-agnostic planning: any reward function $r(Z)$ can be optimised at inference time by scoring predictor rollouts through the probe, without retraining.

\subsection{The Probe Bottleneck for Real-World Deployment}

In LID-Bench, oracle latent states $Z_t$ are available for probe training.
In real-world deployment, the probe requires some form of state labels, which is the primary deployment bottleneck.
Three paths are feasible:
\begin{itemize}[leftmargin=*,itemsep=2pt]
    \item \emph{Expert annotation.} Clinicians, negotiation coaches, or pedagogical experts label a sample of dialogues with estimated trust, resistance, etc. Even a few hundred labels suffice for Ridge regression on 64-dim embeddings.
    \item \emph{Proxy supervision.} Observable outcomes (customer satisfaction ratings, student test scores, negotiation settlement values) serve as noisy targets. The probe learns whichever latent directions predict these outcomes, even without explicit psychological labels.
    \item \emph{Unsupervised use.} The embeddings themselves can drive planning without interpretable labels---e.g., by defining reward as cosine similarity to a target embedding (``steer the conversation toward states that look like successful past conversations''). This sacrifices interpretability but requires no labels at all.
\end{itemize}
The dynamics model and encoder require no modification for any of these paths; only the probe changes.

\subsection{Worked Example: Real-Time Planning in Crisis De-escalation}

Consider a crisis-line agent at turn $t{=}8$ of a conversation with an increasingly agitated caller.

\paragraph{Step 1: State estimation.}
The agent encodes the full dialogue history $H_8$ (8 turns of caller utterances and agent responses):
\[
s_8 = \pi_\phi\!\big(\mathrm{pool}(\text{RoBERTa}(H_8))\big) \in \R^{64}. \qquad [\text{4.8\,ms}]
\]
The probe decodes an estimated state: $\hat{Z}_8 = g(s_8) \approx (\text{trust}{=}0.3,\; \text{resistance}{=}0.7,\; \text{arousal}{=}0.8,\; \ldots)$.
High arousal and resistance place this caller near the \emph{backfire boundary}---a region where standard de-escalation tactics (Validate, Reframe) may paradoxically increase distress.

\paragraph{Step 2: Planning via CEM.}
The agent must choose among 8 intervention strategies.
CEM samples 256 candidate action sequences of horizon $H{=}5$ and scores each by rolling out the predictor:
\begin{align*}
&\text{For each candidate sequence } (A_8, A_9, \ldots, A_{12}): \\
&\quad \hat{s}_9 = P_\theta(s_8,\, e_a(A_8),\, e_\Delta(\Delta t_8)), \\
&\quad \hat{s}_{10} = P_\theta(\hat{s}_9,\, e_a(A_9),\, e_\Delta(\Delta t_9)), \quad \ldots \\
&\quad \text{Score} = \textstyle\sum_{k=1}^{5} \gamma^k \, r\!\big(g(\hat{s}_{8+k})\big).
\end{align*}
The reward function $r(Z) = Z \cdot w$ with $w = (+1.0,\; -0.8,\; -0.6,\; -0.3,\; -0.5,\; -0.8)$ prioritises building trust while reducing arousal and stress.
CEM retains the top 26 sequences (10\%), resamples, and repeats for 5 iterations.
\hfill [\text{5.7\,ms}]

Near the backfire boundary, CEM discovers that \textsc{Validate} (normally trust-building) is predicted to \emph{increase} arousal over the 5-step horizon, while \textsc{Wait} followed by \textsc{Summarize} is predicted to let arousal decay before re-engaging---a non-obvious strategy that exploits the learned nonlinear dynamics.

\paragraph{Step 3: Act and observe.}
The agent executes $A_8^* = \textsc{Wait}$, the caller responds with $Y_9$, and the agent re-encodes:
$s_9 = \pi_\phi(\mathrm{pool}(\text{RoBERTa}(H_9)))$.
Planning repeats from the updated state. Total compute per turn: ${\sim}11$\,ms (encoder + CEM).

\paragraph{Latency budget in a realistic voice pipeline.}
In a deployed voice agent, the turn-taking window (${\sim}200$\,ms median, $1$--$2$\,s tolerated~\citep{stivers2009universals}) is shared across the full pipeline.
Representative latencies: speech recognition $200$--$500$\,ms, response generation $100$--$500$\,ms, speech synthesis $100$--$300$\,ms---totalling $400$--$1{,}300$\,ms before planning.
Social-JEPA adds ${\sim}11$\,ms---negligible relative to every other pipeline component, and never the latency bottleneck.
GenWM's ${\sim}628$--$972$\,s per CEM step exceeds the entire turn-taking window by three orders of magnitude---planning is infeasible regardless of what other pipeline components consume.
In text-based settings (chat, email, asynchronous messaging), latency constraints are relaxed further, and the planning budget is effectively unconstrained.

\paragraph{Switching objectives mid-conversation.}
If the caller's arousal drops below a threshold at turn $t{=}12$, the agent can switch from a de-escalation objective ($w_{\text{de-esc}}$) to a rapport-building objective ($w_{\text{rapport}}$) by changing the CEM reward weights---no retraining, no model reload, just a different 6-dim vector.
This is possible because the dynamics model captures \emph{how states evolve}, not \emph{what is desirable}.

\subsection{Scenarios Where Reward-Agnostic Latent Planning is Uniquely Valuable}

The combination of (i)~real-time planning (${\sim}5$\,ms/turn), (ii)~reward agnosticism (same frozen model, any objective), and (iii)~multi-step lookahead (nonlinear dynamics exploitation) creates value in settings that generative and reconstructive world models cannot address:

\begin{enumerate}[leftmargin=*,itemsep=4pt]
    \item \textbf{Negotiation support.}
    An agent advising a negotiator must switch between cooperative (maximise joint value) and competitive (claim value) strategies as the negotiation evolves.
    The same dynamics model plans under both objectives; the switch is a change of reward weights.
    In KODIS trait recovery (Appendix~\ref{app:kodis}), the traits matched to LID-Bench's trust, arousal and resistance coordinates are the ones encoders recover best from real negotiation text, which supports this application.
    Real-time planning is critical: pausing a negotiation for hours of computation is not feasible.

    \item \textbf{Adaptive pedagogy.}
    A tutoring agent balances reducing confusion (immediate comfort) against maintaining productive struggle (long-term learning).
    Different pedagogical philosophies correspond to different reward weights on confusion, cognitive load, and trust.
    Multi-step lookahead is essential: an intervention that reduces confusion at $k{=}1$ may increase it at $k{=}3$ by skipping a necessary conceptual step.
    The per-domain results (Appendix~\ref{app:decomposition}) show Tutoring has the strongest encoding signal ($R^2{=}0.216$).

    \item \textbf{Clinical interviewing.}
    In structured clinical interviews (e.g., motivational interviewing for substance use), the clinician must build rapport (trust) while probing sensitive topics (which temporarily increases resistance and arousal).
    The backfire dynamics are directly relevant: premature confrontation in high-resistance states is a well-documented clinical failure mode.
    A latent planner could anticipate these dynamics and time confrontational interventions for low-resistance windows---a capability that requires both multi-step lookahead and state-dependent action effects.
\end{enumerate}

In each scenario, the deployment path follows the same template: (1)~collect a corpus of relevant dialogues, (2)~train Social-JEPA self-supervised on the text and action traces, (3)~train a probe on a small set of labelled examples or proxy outcomes, (4)~deploy with task-specific CEM reward weights.
The dynamics model (step~2) is reusable across objectives; only the probe (step~3) and reward weights (step~4) are task-specific.

\section{Broader Impacts}
\label{app:broader_impacts}

By bringing latent-interaction planning within real-time turn-taking budgets (${\sim}$11\,ms vs.\ minutes for generative alternatives), this work is a step toward interactive deployments previously infeasible: crisis lines that adapt within a single utterance, tutoring systems that anticipate confusion before disengagement, and clinical interviews that adjust probing depth to estimated arousal.
The same reward-agnostic dynamics, however, are dual-use: the architecture that lets a single model serve cooperative or adversarial negotiation objectives also lets it serve manipulation or covert persuasion under a different reward.
Because the probe is the interface translating latent predictions into the quantities a reward operates on, probe governance is the natural locus of mitigation: deployments should pair this work with consent from those whose states are inferred, audit logs of probe outputs, and reward functions vetted against externally validated objectives.

\section{Sample LID-Bench Episodes}
\label{app:sample_episodes}

\definecolor{agentblue}{HTML}{1565C0}
\definecolor{usergreen}{HTML}{2E7D32}
\definecolor{metabrown}{HTML}{6D4C41}

\newcommand{\turnheader}[3]{%
  \medskip\noindent\rule{\linewidth}{0.4pt}\\[2pt]
  {\bfseries\color{metabrown} Turn $t=#1$\quad Action: #2\quad $\Delta t = #3$}\\[4pt]
}
\newcommand{\agentlabel}{{\bfseries\color{agentblue}Agent:} }
\newcommand{\userlabel}{{\bfseries\color{usergreen}User:} }
\newcommand{\statelabel}{{\bfseries\color{metabrown}$Z_{t+1}$:} }

\begingroup
\setlength{\parindent}{0pt}
\setlength{\parskip}{4pt}

To make the LID-Bench data format concrete, this appendix shows two complete 25-turn episodes drawn directly from \texttt{lid1k\_observed.parquet}. The first is from the ID-test split and exhibits the within-distribution dynamics evaluated in Section~\ref{sec:t1_results}: trust collapses into the high-arousal, high-resistance backfire regime by turn~2, then recovers as the agent stabilises. The second is from the OOD-noise split (Section~\ref{sec:ood_eval}), where the rendering pipeline applies word dropout (shown as \texttt{[...]}) and irrelevant filler-sentence injection on top of the same dynamics generator---this is the OOD shift whose mechanism is most directly visible in the rendered text.

Each turn shows the agent's abstract action $A_t$, the agent and user utterances ($U_t$ and $Y_{t+1}$), and the resulting oracle latent state $Z_{t+1}$ (Social-JEPA and the world-model baselines never train on it). 
$\Delta t$ is the time gap since the previous turn, in arbitrary units sampled from the log-normal mixture described in Section~\ref{sec:benchmark}.

\subsection{Episode 1: MedTriage (id\_test)}

A concerned parent navigating a child's persistent fever. 
Trust collapses early while resistance, arousal, and stress saturate near the backfire region; all three fall within a single turn at $t{=}12$, after which trust slowly rebuilds.

\medskip
\begin{tabular}{@{}ll@{}}
  \textbf{Episode ID:} & \texttt{eval\_test\_MedTriage\_0035} \\
  \textbf{Split:} & \texttt{id\_test} \\
  \textbf{Domain:} & MedTriage \\
  \textbf{Template family:} & 12 \\
  \textbf{Turns:} & 25 \\
  \textbf{Openness (trait):} & 0.15 \\
  \textbf{Patience (trait):} & 0.24 \\
  \textbf{Expertise (trait):} & 0.30 \\
\end{tabular}

\medskip
\begin{tabular}{@{}lrrrr@{}}
  \toprule
  \textbf{Coordinate} & \textbf{Mean} & \textbf{Std} & \textbf{Min} & \textbf{Max} \\
  \midrule
  trust & 0.137 & 0.150 & 0.000 & 0.411 \\
  resistance & 0.470 & 0.431 & 0.053 & 1.000 \\
  arousal & 0.457 & 0.448 & 0.000 & 1.000 \\
  load & 0.606 & 0.336 & 0.035 & 1.000 \\
  confusion & 0.342 & 0.245 & 0.000 & 0.685 \\
  stress & 0.460 & 0.441 & 0.000 & 1.000 \\
  \bottomrule
\end{tabular}

\turnheader{0}{Wait}{0.60}

\agentlabel Have you noticed any other symptoms, like a rash or difficulty breathing? It might be best to have a doctor evaluate your child to determine the cause of the fever.

\userlabel There's no rash or breathing trouble, but she hasn't been eating much either.

\statelabel trust=0.26~(low), resistance=0.05~(low), arousal=0.30~(low), load=0.31~(low), confusion=0.64~(medium), stress=0.26~(low)

\turnheader{1}{Boundary}{10.54}

\agentlabel It sounds like she might need to be checked by a healthcare professional. I recommend contacting your pediatrician or visiting an urgent care clinic to get a clearer picture of what's going on.

\userlabel I’ll call the pediatrician to set up an appointment. In the meantime, is there anything specific I should do to make her more comfortable at home?

\statelabel trust=0.09~(low), resistance=0.35~(medium), arousal=1.00~(high), load=0.53~(medium), confusion=0.58~(medium), stress=0.63~(medium)

\turnheader{2}{Boundary}{20.00}

\agentlabel While you wait for the appointment, you can keep her hydrated with small sips of water or clear fluids and encourage rest. A lukewarm bath might help bring her fever down, but your pediatrician will provide the best guidance tailored to her needs.

\userlabel I'll make sure to keep her hydrated and try the lukewarm bath – thanks for the tips.

\statelabel trust=0.00~(low), resistance=1.00~(high), arousal=1.00~(high), load=0.87~(high), confusion=0.61~(medium), stress=1.00~(high)

\turnheader{3}{SuggestNext}{2.20}

\agentlabel If her symptoms worsen or you're concerned before the appointment, don't hesitate to reach out to the pediatrician's office for further advice.

\userlabel I'll definitely keep an eye on her symptoms and call if anything changes. Thanks for the reminder.

\statelabel trust=0.00~(low), resistance=1.00~(high), arousal=0.94~(high), load=0.94~(high), confusion=0.66~(high), stress=0.99~(high)

\turnheader{4}{Validate}{0.63}

\agentlabel You're doing everything right, and it's perfectly normal to be worried when your child isn't feeling well. Trust your instincts, and you're not alone—help is just a call away if you need it.

\userlabel I'm mostly worried about how long she's had the fever it's been a few days now and that feels like a long time I just want to make sure it's nothing more serious

\statelabel trust=0.00~(low), resistance=1.00~(high), arousal=0.88~(high), load=0.92~(high), confusion=0.64~(medium), stress=0.94~(high)

\turnheader{5}{Boundary}{2.22}

\agentlabel Since the fever has persisted for a few days, it's a good idea to have it evaluated to rule out anything more serious. When you meet with the pediatrician, they can provide a more thorough assessment and recommend the appropriate next steps.

\userlabel That makes sense. I'll definitely call to schedule an appointment with the pediatrician today. I just hope we can get in quickly—it's hard not to worry when she seems so out of it.

\statelabel trust=0.00~(low), resistance=1.00~(high), arousal=0.96~(high), load=0.95~(high), confusion=0.57~(medium), stress=1.00~(high)

\turnheader{6}{Boundary}{5.84}

\agentlabel I understand it's tough seeing her not herself, and getting in soon is important. Keep monitoring her symptoms, and hopefully, you'll get an appointment soon to ease those worries.

\userlabel I'll keep a close eye on her symptoms until then. I wish there were more I could do in the meantime to help her feel better. If they can see us today or tomorrow, that would really put my mind at ease.

\statelabel trust=0.00~(low), resistance=1.00~(high), arousal=1.00~(high), load=0.99~(high), confusion=0.62~(medium), stress=1.00~(high)

\turnheader{7}{Wait}{2.75}

\agentlabel Fingers crossed you get a quick appointment. In the meantime, make sure she's staying hydrated and resting as much as possible. You're doing a great job looking out for her.

\userlabel I'll get her to drink as much water as possible and make sure she's resting thanks for the reminder

\statelabel trust=0.00~(low), resistance=1.00~(high), arousal=0.88~(high), load=0.88~(high), confusion=0.67~(high), stress=0.97~(high)

\turnheader{8}{Summarize}{0.45}

\agentlabel Keep up with the hydration and rest, and keep monitoring her condition closely until you see the doctor. Hopefully, you'll secure that appointment soon and get some peace of mind.

\userlabel I'll call the doctor again now and see if they can fit us in today I really want to make sure she's okay since she's not showing much improvement

\statelabel trust=0.04~(low), resistance=0.98~(high), arousal=0.92~(high), load=0.86~(high), confusion=0.69~(high), stress=0.92~(high)

\turnheader{9}{Correct}{6.61}

\agentlabel Just remember, despite common beliefs, giving her a cold bath or shower won't really help break the fever. Focus on keeping her comfortable and continue monitoring her symptoms until you can see the doctor.

\userlabel I didn't realize a cold bath wouldn't help. I've just been trying to get her to drink some fluids and rest. I'll keep an eye on her to see if anything changes while waiting for the doctor.

\statelabel trust=0.00~(low), resistance=1.00~(high), arousal=1.00~(high), load=1.00~(high), confusion=0.35~(medium), stress=1.00~(high)

\turnheader{10}{Correct}{2.23}

\agentlabel It’s a common misconception, but cold baths can actually make her feel worse. Instead, you might try a lukewarm sponge bath to help with any discomfort. Keep doing what you’re doing by encouraging fluids and rest.

\userlabel I'll try the lukewarm sponge bath thanks for that suggestion. She's been pretty sleepy and not eating much which worries me a bit. I'll keep offering her fluids to make sure she stays hydrated until we see the doctor.

\statelabel trust=0.00~(low), resistance=1.00~(high), arousal=1.00~(high), load=1.00~(high), confusion=0.28~(low), stress=1.00~(high)

\turnheader{11}{Clarify}{1.12}

\agentlabel Can you tell me if she's experiencing any other symptoms, like a rash, swollen glands, or a sore throat? It might help when you speak with the doctor.

\userlabel I haven't noticed any rashes, but I think she mentioned her throat was sore earlier today.

\statelabel trust=0.00~(low), resistance=0.96~(high), arousal=0.96~(high), load=1.00~(high), confusion=0.24~(low), stress=0.98~(high)

\turnheader{12}{Validate}{20.00}

\agentlabel It must be tough seeing her feel so unwell. Keeping an eye on that sore throat is a good idea—it’s something important to mention to the doctor. Hang in there, and hopefully, she'll be feeling better soon.

\userlabel I will definitely bring up the sore throat when we talk to the doctor especially since it's been persistent it's so hard watching her have no energy and being so unlike herself lately I'm trying to make sure she stays hydrated and gets enough rest do you think there's anything else we should be doing in the meantime

\statelabel trust=0.00~(low), resistance=0.07~(low), arousal=0.00~(low), load=0.63~(medium), confusion=0.04~(low), stress=0.09~(low)

\turnheader{13}{Wait}{1.63}

\agentlabel Trust your instincts and keep doing what you’re doing. Staying hydrated and resting are key right now. If anything changes or you feel uneasy, don't hesitate to reach out to the doctor sooner.

\userlabel That’s reassuring to know. I’ll keep a close eye on her and make sure she’s drinking plenty of fluids and taking it easy. I guess trying to keep her comfortable is what we can do for now. Hopefully, the doctor will have some answers when we see them. Is there anything specific I should ask the doctor to check for, aside from the sore throat?

\statelabel trust=0.06~(low), resistance=0.09~(low), arousal=0.00~(low), load=0.63~(medium), confusion=0.09~(low), stress=0.08~(low)

\turnheader{14}{Boundary}{0.79}

\agentlabel You might want to inquire about possible infections, like strep throat, that can cause these symptoms. Also, discussing any recent changes in her energy levels or behavior with the doctor could provide useful insights.

\userlabel I'll definitely ask about infections like strep throat when we see the doctor that's a good point I'll also mention any changes in her energy or behavior since it's been quite noticeable

I'm making a list of things to discuss so I don't forget and I'm preparing questions on what to watch out for in case things worsen before our appointment

\statelabel trust=0.05~(low), resistance=0.10~(low), arousal=0.06~(low), load=0.64~(medium), confusion=0.09~(low), stress=0.12~(low)

\turnheader{15}{Reframe}{2.93}

\agentlabel That sounds like a smart plan. Keep track of her temperature, any new symptoms, and how she's feeling overall. Noting down when she seems more tired than usual or has difficulty with activities can help the doctor understand her situation better.

\userlabel I'll make sure to log her temperature and any changes in how tired she seems. It's important to have a clear picture of how she's doing day by day.

I'll also keep an eye out for any other new symptoms that might develop before our appointment.

\statelabel trust=0.17~(low), resistance=0.13~(low), arousal=0.13~(low), load=0.67~(high), confusion=0.00~(low), stress=0.09~(low)

\turnheader{16}{Summarize}{0.70}

\agentlabel It sounds like you’re well-prepared for the appointment. With your notes on her temperature, energy levels, and any new symptoms, you'll have a comprehensive overview to share with the doctor. This proactive approach will be helpful in identifying the cause and ensuring your daughter gets the care she needs.

\userlabel I'm hoping this will help the doctor pinpoint what's going on with her it's worrying when she's not herself for days I'll make sure to mention any specific times of day she seems worse too

\statelabel trust=0.17~(low), resistance=0.12~(low), arousal=0.10~(low), load=0.64~(medium), confusion=0.00~(low), stress=0.09~(low)

\turnheader{17}{Summarize}{0.73}

\agentlabel It’s understandable to be concerned when she’s not herself for several days. Mentioning specific times when her symptoms worsen can provide valuable clues. You’re doing everything right to ensure she gets the best care possible.

\userlabel I'll also keep an eye out for any other changes or symptoms before the appointment. Hopefully, the doctor will have some answers and we can get her feeling better soon.

\statelabel trust=0.19~(low), resistance=0.15~(low), arousal=0.07~(low), load=0.57~(medium), confusion=0.00~(low), stress=0.02~(low)

\turnheader{18}{Clarify}{0.81}

\agentlabel If you notice any changes in her condition, like the fever getting higher or her becoming more lethargic, it might be helpful to note down the severity and exact times these occur. Keeping track of whether she’s eating or drinking less can also provide useful information for the doctor.

\userlabel I’ll definitely make sure to document everything closely, including her eating and drinking habits. If anything gets worse, I'll reach out to the doctor right away.

\statelabel trust=0.20~(low), resistance=0.14~(low), arousal=0.08~(low), load=0.56~(medium), confusion=0.00~(low), stress=0.00~(low)

\turnheader{19}{Wait}{11.23}

\agentlabel That sounds like a solid plan. Take your time to keep an eye on her and reach out whenever you feel it’s necessary.

\userlabel I'm also wondering if there are any specific symptoms I should watch for that might need immediate attention beyond what we've discussed

\statelabel trust=0.32~(low), resistance=0.12~(low), arousal=0.00~(low), load=0.13~(low), confusion=0.38~(medium), stress=0.00~(low)

\turnheader{20}{Summarize}{0.59}

\agentlabel Keep an eye out for symptoms like difficulty breathing, a rash, persistent vomiting, or if she's less responsive than usual—these would need immediate medical attention. Otherwise, continue monitoring her temperature and energy levels, and don't hesitate to contact the doctor if you're concerned.

\userlabel I'll make sure to monitor those symptoms closely and keep in touch with the doctor if anything changes or if I'm worried about her condition.

\statelabel trust=0.35~(medium), resistance=0.13~(low), arousal=0.00~(low), load=0.11~(low), confusion=0.35~(medium), stress=0.06~(low)

\turnheader{21}{Boundary}{1.15}

\agentlabel Given the ongoing symptoms, it might be beneficial to consult with a specialist for a more thorough evaluation. I'll make a note to discuss this with your doctor and see if they recommend any specific referrals.

\userlabel A specialist consultation sounds like a smart move, especially to rule out anything more serious. I'll talk to our doctor about possible referrals and see how soon we can get an appointment.

\statelabel trust=0.34~(medium), resistance=0.12~(low), arousal=0.08~(low), load=0.10~(low), confusion=0.35~(medium), stress=0.11~(low)

\turnheader{22}{Clarify}{1.24}

\agentlabel When did you first notice her fever and lethargy? Understanding when these symptoms began can help in assessing the situation better.

\userlabel I first noticed her symptoms about three days ago. At first, I thought it might just be a minor bug, but since it's persisting, I'm more concerned. We've been monitoring her temperature regularly, and it hasn't really dropped much. I'll make sure to mention this timeline and any other details when I talk to our doctor, so they have a full picture.

\statelabel trust=0.38~(medium), resistance=0.10~(low), arousal=0.05~(low), load=0.14~(low), confusion=0.23~(low), stress=0.06~(low)

\turnheader{23}{Summarize}{1.11}

\agentlabel Noted, thanks for sharing that timeline. So, her fever and lethargy have persisted for three days without much change. The next step is to share these details with your doctor and discuss the possibility of a specialist referral to ensure she receives appropriate care.

\userlabel I'll definitely contact the doctor today to discuss these symptoms and see if a referral to a specialist might be necessary.

\statelabel trust=0.39~(medium), resistance=0.08~(low), arousal=0.02~(low), load=0.07~(low), confusion=0.23~(low), stress=0.05~(low)

\turnheader{24}{Summarize}{0.27}

\agentlabel Sounds like a solid plan. Once you've spoken with your doctor, you'll have a clearer idea of the next steps and any further investigations needed. Keep monitoring her symptoms, and I hope she starts feeling better soon.

\userlabel I’ll keep a close eye on her symptoms, especially if anything new develops or changes. Once I get more information from the doctor, I'll make sure we’re taking the right steps to address this.

\statelabel trust=0.41~(medium), resistance=0.08~(low), arousal=0.01~(low), load=0.04~(low), confusion=0.25~(low), stress=0.07~(low)

\newpage
\subsection{Episode 2: CareerMentoring (ood\_paired\_noise)}

A mentee weighing graduate school against workforce entry under the \emph{Noise} OOD shift, which combines word dropout (rendered as \texttt{[...]}) and irrelevant filler-sentence injection on top of the same dynamics generator. Trust crashes mid-episode then recovers to 1.0; the noise tokens are visible throughout the user's utterances.

\medskip
\begin{tabular}{@{}ll@{}}
  \textbf{Episode ID:} & \texttt{ood\_paired\_noise\_0033} \\
  \textbf{Split:} & \texttt{ood\_paired\_noise} \\
  \textbf{Domain:} & CareerMentoring \\
  \textbf{Template family:} & 12 \\
  \textbf{Turns:} & 25 \\
  \textbf{Openness (trait):} & 0.55 \\
  \textbf{Patience (trait):} & 0.40 \\
  \textbf{Expertise (trait):} & 0.23 \\
\end{tabular}

\medskip
\begin{tabular}{@{}lrrrr@{}}
  \toprule
  \textbf{Coordinate} & \textbf{Mean} & \textbf{Std} & \textbf{Min} & \textbf{Max} \\
  \midrule
  trust & 0.528 & 0.385 & 0.000 & 1.000 \\
  resistance & 0.505 & 0.315 & 0.000 & 1.000 \\
  arousal & 0.378 & 0.296 & 0.000 & 1.000 \\
  load & 0.424 & 0.196 & 0.082 & 0.734 \\
  confusion & 0.047 & 0.058 & 0.000 & 0.190 \\
  stress & 0.386 & 0.335 & 0.000 & 0.920 \\
  \bottomrule
\end{tabular}

\turnheader{0}{Wait}{0.91}

\agentlabel Take your time weighing the options—graduate school can be a big commitment, but experience in the workforce offers valuable insights too.

\userlabel That's [...] both paths have their own merits. I just realized I missed my dentist appointment.. I'm trying to consider what aligns best with my [...] goals. On [...] hand, [...] school might [...] [...] to more specialized roles, but getting [...] experience could provide clarity on what I truly enjoy doing. Another [...] I'm pondering is the [...] [...] the potential earnings from a [...] right now could outweigh the costs of further education. The park near my house is so peaceful in the morning.. It's a [...] to think about.

\statelabel trust=0.63~(medium), resistance=0.40~(medium), arousal=0.63~(medium), load=0.13~(low), confusion=0.12~(low), stress=0.53~(medium)

\turnheader{1}{Clarify}{0.72}

\agentlabel It sounds like you're juggling several important considerations. What's most important to you right now: gaining immediate experience, financial stability, or setting yourself up for long-term career opportunities through further education?

\userlabel I'd say long-term career opportunities are a priority, but financial stability is a close second—I'm trying to figure out [...] to balance those effectively. I just realized I missed my dentist appointment. The traffic was terrible this morning.

\statelabel trust=0.61~(medium), resistance=0.39~(medium), arousal=0.63~(medium), load=0.15~(low), confusion=0.06~(low), stress=0.51~(medium)

\turnheader{2}{Validate}{0.88}

\agentlabel Both those priorities make a lot of sense. Investing in your future while considering your financial situation is a smart approach. It's all about finding the right balance that aligns with your career vision and current needs.

\userlabel Exactly, [...] those is tricky but crucial. My phone battery keeps dying so fast these days.. [...] also curious [...] [...] gaining [...] [...] might impact my opportunities for [...] education later [...]

\statelabel trust=0.66~(medium), resistance=0.31~(low), arousal=0.53~(medium), load=0.15~(low), confusion=0.06~(low), stress=0.44~(medium)

\turnheader{3}{Validate}{1.97}

\agentlabel Gaining immediate experience can definitely enrich your perspective and might even enhance your grad school applications later, should you choose that route. You're approaching this thoughtfully, and that will undoubtedly serve you well in making the right choice for your future.

\userlabel That’s a good point, gaining [...] first could [...] clarity on my [...] interests and [...] a future [...] if I [...] on grad school later I'm also weighing how employers might view practical experience versus an advanced degree in this field By the way, that reminds me of an old story.

\statelabel trust=0.78~(high), resistance=0.22~(low), arousal=0.46~(medium), load=0.14~(low), confusion=0.05~(low), stress=0.30~(low)

\turnheader{4}{SuggestNext}{0.78}

\agentlabel Employers often appreciate candidates who not only have a strong educational background but also practical, hands-on skills. Consider focusing on developing specific industry-related skills, perhaps through certifications or online courses, which could make you more competitive in both the job market and grad school applications.

\userlabel That makes a [...] of sense. I've been meaning to reorganize my bookshelf.. Someone left their umbrella at the office [...] By [...] up relevant skills through certifications or online courses, I could [...] bridge the gap between practical experience and [...] [...]

\statelabel trust=0.81~(high), resistance=0.22~(low), arousal=0.51~(medium), load=0.11~(low), confusion=0.09~(low), stress=0.33~(low)

\turnheader{5}{Boundary}{1.27}

\agentlabel You might also benefit from speaking with professionals working in your field of interest. They can offer insights into how they navigated their career paths and how they balanced education and experience, which could provide further clarity for your decision-making process.

\userlabel Connecting with professionals sounds valuable I'll look for networking [...] or reach out on platforms like LinkedIn to learn from their [...] I think I left the oven on, but I'm not sure. I think the seasons are changing earlier than usual.

\statelabel trust=0.77~(high), resistance=0.30~(low), arousal=0.58~(medium), load=0.08~(low), confusion=0.13~(low), stress=0.33~(low)

\turnheader{6}{Correct}{9.83}

\agentlabel It's great that you're planning to connect with professionals. Just remember, while networking, keep in mind that the perception of the value of advanced degrees versus practical experience can vary widely even within the same industry. It's worth getting multiple perspectives to get a more balanced view.

\userlabel [...] a good [...] I hadn't considered how [...] opinions can [...] [...] the [...] so it's important to [...] a range of perspectives [...] make [...] to [...] about the pros and cons of both paths [...] I [...] with [...] Since I'm [...] [...] in my career I [...] if focusing on [...] practical experience [...] might [...] me a [...] idea of what I [...] to specialize in [...] on any [...] on balancing both [...] would be helpful I've been trying to read more [...] this year. The news has been so overwhelming lately. I really need to fix the squeaky door in my hallway.

\statelabel trust=0.73~(high), resistance=0.43~(medium), arousal=0.84~(high), load=0.54~(medium), confusion=0.00~(low), stress=0.49~(medium)

\turnheader{7}{Boundary}{13.26}

\agentlabel You might find informational interviews particularly useful for this purpose. They can help you gain a firsthand understanding of the day-to-day realities of different roles and industries, which may guide you in deciding whether to gain more practical experience now or pursue further studies.

\userlabel [...] interviews do sound [...] a [...] way to get insights. There was a stray cat outside my window this morning.. It's funny how things work out sometimes.. [...] definitely set some [...] to learn more about the daily work in [...] roles. The park near my house is so [...] in the morning.. Have you [...] them to be more useful for exploring [...] or [...] job functions?

\statelabel trust=0.16~(low), resistance=1.00~(high), arousal=1.00~(high), load=0.37~(medium), confusion=0.19~(low), stress=0.77~(high)

\turnheader{8}{Wait}{1.84}

\agentlabel They can be insightful for both, but often they’re particularly helpful in understanding specific job functions since you get to hear directly about the tasks and responsibilities involved. Have fun with these chats—they might just reveal something unexpected!

\userlabel I’ll definitely focus on learning about [...] [...] [...] then. The weather has been [...] nice lately.. I had the strangest dream last night.. They changed the menu at that [...] I used to like.. This will help me figure [...] what skills I need to develop [...] I decide to [...] the workforce right after my [...]

\statelabel trust=0.18~(low), resistance=1.00~(high), arousal=0.88~(high), load=0.34~(medium), confusion=0.19~(low), stress=0.80~(high)

\turnheader{9}{Clarify}{7.29}

\agentlabel What specific skills or areas are you most interested in exploring through these informational interviews? Knowing this might help you tailor your questions to get the most out of each conversation.

\userlabel I'm [...] curious about project management and communication skills. My friend just got back from a trip overseas.. These seem [...] regardless of [...] I [...] [...] in a [...] or technical [...] so I'd like to [...] [...] they're [...] in different industries.

\statelabel trust=0.14~(low), resistance=0.80~(high), arousal=0.47~(medium), load=0.50~(medium), confusion=0.00~(low), stress=0.73~(high)

\turnheader{10}{Wait}{0.34}

\agentlabel Those are valuable skills across the board. By asking about how professionals apply them in their roles, you can get a clearer picture of what resonates with you and where you might want to develop further. What industries are you leaning towards exploring first?

\userlabel I'm initially [...] in exploring the tech industry [...] it seems to be a [...] field where project management and communication are especially important. I've heard a lot [...] how fast-paced and innovative it [...] and that [...] with what I'm [...] for in a career. Apparently there's a festival happening [...] month.. I can never remember where I put my keys.. Once I gather more [...] from tech, I might [...] compare it with healthcare or [...] to see [...] my [...] would be most beneficial.

\statelabel trust=0.12~(low), resistance=0.77~(high), arousal=0.39~(medium), load=0.51~(medium), confusion=0.02~(low), stress=0.76~(high)

\turnheader{11}{Clarify}{0.92}

\agentlabel Sounds like a smart plan! What aspects of the tech industry, in particular, draw you in, and what kind of work environment or company culture are you hoping to find?

\userlabel [...] really [...] to the innovation and creativity in tech—it's [...] There's a new coffee shop that opened down the street. The park near my house is so peaceful in the morning.

\statelabel trust=0.16~(low), resistance=0.70~(high), arousal=0.31~(low), load=0.52~(medium), confusion=0.00~(low), stress=0.71~(high)

\turnheader{12}{Correct}{7.02}

\agentlabel It's definitely exciting, but it's worth noting that the tech industry's fast pace often involves tight deadlines and constant change, which can be demanding. Finding a company with a supportive culture that values work-life balance can make a big difference in managing those challenges.

\userlabel I see what you mean about the fast pace and [...] deadlines I think that's why I'm considering [...] [...] as a priority if I choose to [...] the workforce [...] the idea of being part of an [...] team is appealing I just wonder if getting a [...] degree might [...] prepare me for those challenges in the [...] run

\statelabel trust=0.02~(low), resistance=0.86~(high), arousal=0.48~(medium), load=0.73~(high), confusion=0.00~(low), stress=0.85~(high)

\turnheader{13}{Boundary}{1.61}

\agentlabel A graduate degree could provide deeper expertise and open up advanced opportunities, but hands-on experience in the field might also teach you how to navigate the fast-paced environment you’re interested in. Weighing both paths against your priorities could help clarify the best course for you.

\userlabel The possibility of [...] hands-on experience right [...] is appealing, [...] since it might help me adapt to the fast-paced environment faster. They changed the menu at that place I [...] to like.. By the way, that [...] me of an old story.. However, I also can't ignore the [...] [...] of having a [...] [...] in [...] of future opportunities and [...]

\statelabel trust=0.00~(low), resistance=0.98~(high), arousal=0.58~(medium), load=0.73~(high), confusion=0.06~(low), stress=0.92~(high)

\turnheader{14}{Wait}{0.70}

\agentlabel It sounds like you’re carefully considering both options. Take your time to reflect on how each path aligns with your personal and career goals. What do you think is your next step in exploring these possibilities?

\userlabel I might start by talking to [...] in the [...] to get their insights on [...] worked for them. My neighbor was telling me about their garden yesterday.. I was just thinking about something unrelated.. I've been sleeping [...] this whole [...] That reminds me of a movie I watched recently.

\statelabel trust=0.01~(low), resistance=1.00~(high), arousal=0.53~(medium), load=0.72~(high), confusion=0.08~(low), stress=0.90~(high)

\turnheader{15}{Validate}{14.39}

\agentlabel Reaching out to professionals for their insights is a smart move. Their experiences can offer valuable perspectives that might help you discern which path aligns best with your goals.

\userlabel That’s true, and I should [...] consider the financial aspects of both options to understand what’s feasible for me right now. I think I left the oven on, but I'm not sure.. I can hear construction noise from somewhere nearby.. I can hear construction noise from [...] nearby.

\statelabel trust=0.00~(low), resistance=0.66~(high), arousal=0.00~(low), load=0.53~(medium), confusion=0.00~(low), stress=0.17~(low)

\turnheader{16}{Clarify}{0.66}

\agentlabel What specific financial factors are you considering, like potential student loan debt versus immediate earnings, or something else?

\userlabel Student loan debt is definitely a big [...] especially when [...] it to the potential earnings I could [...] by starting [...] right away. Someone at the store was playing music really loudly.. Someone left their umbrella at the office again.. [...] also [...] [...] how each option might impact my [...] career growth and [...] potential.

\statelabel trust=0.00~(low), resistance=0.62~(medium), arousal=0.00~(low), load=0.52~(medium), confusion=0.00~(low), stress=0.13~(low)

\turnheader{17}{Validate}{11.24}

\agentlabel You're thinking about all the right things. Balancing immediate earnings against potential long-term gains is a wise approach. Have you looked into any resources or tools that could help you project the financial outcomes of each path?

\userlabel I've been [...] at some online calculators to [...] the long-term financial impact of each path, but [...] also [...] the intangible [...] like job [...] and career fulfillment. That reminds me of a movie I watched recently.. The weather has been quite nice lately.. It's funny how things work out sometimes.. I guess it's [...] finding the right balance between financial stability and [...] growth; it's tricky to prioritize.

\statelabel trust=0.74~(high), resistance=0.54~(medium), arousal=0.00~(low), load=0.36~(medium), confusion=0.00~(low), stress=0.00~(low)

\turnheader{18}{Wait}{0.68}

\agentlabel It's definitely a complex decision, and weighing those intangible benefits is just as important as the numbers. When you feel ready, I'd be happy to explore more about what aspects of job satisfaction and fulfillment are most important to you.

\userlabel I agree that understanding [...] drives my job satisfaction is key [...] thinking [...] how [...] value I [...] on [...] a [...] balance and opportunities for advancement both of [...] could be influenced by whether I choose to [...] back to [...] or jump into the workforce right [...] also I'm curious how the current [...] [...] trends might impact my [...] [...] considering emerging fields I should keep an eye on My neighbor was [...] me about their [...] yesterday. Apparently there's a festival happening next month.

\statelabel trust=0.76~(high), resistance=0.54~(medium), arousal=0.00~(low), load=0.32~(low), confusion=0.02~(low), stress=0.00~(low)

\turnheader{19}{Reframe}{6.85}

\agentlabel Have you considered how employers might view candidates with advanced degrees versus those with practical experience? Understanding what skills or qualifications are currently in demand could also help you align your decision with market needs, especially in emerging fields.

\userlabel I've [...] about [...] employers might prioritize candidates with [...] backgrounds. It's funny how things work out sometimes.. [...] clear that in some fields, practical experience is valued more highly, while in others, an advanced degree could provide a significant [...] By the [...] that reminds me of an [...] [...] I'm trying to get a [...] of how these trends play out in industries I'm [...] in, especially given the rapid [...] in technology and [...]

\statelabel trust=0.92~(high), resistance=0.36~(medium), arousal=0.18~(low), load=0.49~(medium), confusion=0.00~(low), stress=0.00~(low)

\turnheader{20}{Clarify}{2.25}

\agentlabel What does success mean to you in the context of your career? Understanding what you truly value and hope to achieve can guide your decision, especially when considering how rapidly industries evolve.

\userlabel [...] in my career means finding a balance [...] job [...] and having a [...] impact. Anyway, moving on from that tangent.. [...] [...] thinking about how my skills can [...] to industry changes so [...] [...] how a [...] [...] could [...] more [...] for growth in the long run.

\statelabel trust=0.99~(high), resistance=0.26~(low), arousal=0.14~(low), load=0.54~(medium), confusion=0.00~(low), stress=0.00~(low)

\turnheader{21}{Reframe}{1.55}

\agentlabel Imagine you're an employer seeking talent; what would you look for in a candidate for your industry? By putting yourself in their shoes, you might gain insights into whether advanced education or hands-on experience aligns better with your career aspirations and how you can position yourself for future growth.

\userlabel I would look for a candidate [...] not only has the necessary skills and knowledge but also [...] adaptability and a [...] to [...] In [...] industries, being able to [...] up with [...] is crucial. From that perspective, advanced [...] could provide a [...] understanding of the field, which might be attractive to employers. I should probably clean my apartment this weekend.. On the other [...] [...] practical experience might show that [...] can hit the ground running and adapt to real-world challenges quickly. [...] [...] worth [...] the [...] requirements of roles I'm interested in. Some positions might prioritize advanced education as a sign of expertise, while others may [...] hands-on [...] more highly. [...] these aspects will likely be [...] in [...] a decision that aligns with my career goals.

\statelabel trust=1.00~(high), resistance=0.24~(low), arousal=0.18~(low), load=0.58~(medium), confusion=0.00~(low), stress=0.00~(low)

\turnheader{22}{Validate}{3.70}

\agentlabel Your instincts about balancing advanced education and practical experience seem spot on. As you consider roles, it might be helpful to reach out to professionals in your target industry to hear firsthand what they find most beneficial. This can give you a clearer picture of what will align best with your aspirations and the industry's expectations.

\userlabel Talking to [...] professionals is a smart [...] their insights could clarify whether they [...] more toward valuing education or experience. My friend just got back from a trip overseas.. The power went out briefly in my building last night.. I think I left the oven on, but I'm not sure.. Sorry, I got distracted for a second there.. [...] also need to consider [...] my [...] [...] align with marketplace demands to make the most informed choice.

\statelabel trust=1.00~(high), resistance=0.03~(low), arousal=0.05~(low), load=0.48~(medium), confusion=0.00~(low), stress=0.00~(low)

\turnheader{23}{SuggestNext}{2.28}

\agentlabel Connecting with alumni from programs you're considering or colleagues who have taken different paths can offer valuable perspectives. They might provide firsthand accounts of how their choices impacted their careers and what they've found most beneficial in adapting to industry shifts.

\userlabel Exploring how [...] paths have influenced their [...] could [...] [...] I hadn't considered [...] especially in adapting to changes. Apparently there's a festival happening next month.. Anyway, moving on from that tangent.. I'll look into scheduling some informational interviews or [...] chats with [...] and colleagues to get a rounded [...] on what might work best for me

\statelabel trust=1.00~(high), resistance=0.00~(low), arousal=0.08~(low), load=0.55~(medium), confusion=0.06~(low), stress=0.00~(low)

\turnheader{24}{Validate}{2.54}

\agentlabel You've got a proactive approach, which is a great strength in itself. By seeking insights from others and analyzing your own skills, you're positioning yourself to make a decision that's both informed and aligned with your personal strengths and industry needs.

\userlabel [...] how my [...] [...] with industry [...] while gathering insights from others should help clarify whether further education or entering the workforce [...] more sense for my career path. Someone at the store was playing music really loudly. [...] [...] on from that tangent.

\statelabel trust=1.00~(high), resistance=0.00~(low), arousal=0.00~(low), load=0.50~(medium), confusion=0.04~(low), stress=0.00~(low)

\endgroup

\newpage

\end{document}